\documentclass{article} %
\usepackage{iclr2027_conference,times}

\usepackage{amsmath,amsfonts,bm}

\def\eqref#1{equation~\ref{#1}}

\def\1{\bm{1}}

\DeclareMathAlphabet{\mathsfit}{\encodingdefault}{\sfdefault}{m}{sl}
\SetMathAlphabet{\mathsfit}{bold}{\encodingdefault}{\sfdefault}{bx}{n}

\def\sB{{\mathbb{B}}}
\def\sC{{\mathbb{C}}}

\newcommand{\KL}{D_{\mathrm{KL}}}

\usepackage{booktabs}
\usepackage{multirow}
\usepackage{array}
\usepackage{microtype}
\usepackage{hyperref}
\usepackage{microtype}
\usepackage{hyperref}
\usepackage{wrapfig}
\usepackage{needspace}
\usepackage{url}
\usepackage[utf8]{inputenc}
\usepackage{booktabs}
\usepackage{graphicx}
\usepackage{subcaption}
\usepackage{float}
\usepackage{placeins}
\usepackage{xspace}
\usepackage{titlesec}
\usepackage{amsmath}
\usepackage{algorithm}
\usepackage[noend]{algpseudocode}
\usepackage{pifont}

\usepackage[most]{tcolorbox}
\usepackage{colortbl}
\usepackage{enumitem}
\usepackage{tikz}
\usetikzlibrary{intersections}
\usetikzlibrary{arrows.meta}
\usepackage{pgfplots}
\usepackage{pgfplotstable}
\pgfplotsset{compat=1.7}
\pgfplotsset{
    percent y/.style 2 args={
        extra description/.code={%
            \node[anchor=south east, font=\scriptsize, inner sep=0pt,
                  xshift=-#1, yshift=#2] at (rel axis cs:0,1) {(\%)};
        },
    },
}
\usepgfplotslibrary{groupplots}
\usepgfplotslibrary{fillbetween}
\usetikzlibrary{matrix}
\usetikzlibrary{positioning}
\usepackage{fnpct}
\definecolor{darkblue}{rgb}{0, 0, 0.58}

\definecolor{paretomlp}{RGB}{31,119,180}   %
\definecolor{paretoconf}{RGB}{44,160,44}    %
\definecolor{paretonotrain}{RGB}{148,103,189} %
\definecolor{paretovanilla}{RGB}{140,86,75} %
\providecommand{\paretoColorOurs}{orange}
\providecommand{\paretoColorMLP}{paretomlp}
\providecommand{\paretoColorConf}{paretoconf}
\providecommand{\paretoColorNoTrain}{paretonotrain}
\providecommand{\paretoColorVanilla}{paretovanilla}
\providecommand{\paretoNoTrainLineWidth}{0.9pt}
\providecommand{\paretoBaselineOpacity}{0.55}
\providecommand{\paretoAblationLegendIndent}{6pt}

\newcommand{\smallLM}{student\xspace}
\newcommand{\bigLM}{teacher\xspace}
\newcommand{\agrAbbr}{\mbox{Agr.}}
\newcommand{\agreeRate}{agreement rate\xspace}
\newcommand{\systemAgr}{system agreement\xspace}
\newcommand{\studentAgr}{student agreement\xspace}
\newcommand{\SystemAgr}{System Agreement\xspace}
\newcommand{\StudentAgr}{Student Agreement\xspace}
\newcommand{\costmetric}{{\mathrm{TC}}}

\newcommand{\mlp}{MLP\xspace}
\newcommand{\notrain}{w/o~distill\xspace}
\newcommand{\vanillaLinUCB}{w/ Vanilla LinUCB\xspace}
\newcommand{\router}{router\xspace}
\newcommand{\Router}{Router\xspace}
\newcommand{\gsm}{GSM\xspace}
\newcommand{\CallBig}{\textsc{T-call}\xspace}
\newcommand{\NoCallBig}{\textsc{No-T-call}\xspace}

\newcommand{\ourSystem}{\textsc{Evolving Cascade}\xspace}

\newif\ifshownotes
\shownotestrue

\newcommand{\itemhead}[1]{\textbf{#1}\hspace{0.5em}}

\newcommand{\xxcomment}[4]{\textcolor{#1}{[$^{\textsc{#2}}_{\textsc{#3}}$ #4]}}
\ifshownotes
  \newcommand{\yh}[1]{\xxcomment{blue}{Y}{H}{#1}}
  \newcommand{\ya}[1]{\xxcomment{red}{Y}{A}{#1}}
\else
  \newcommand{\yh}[1]{}
  \newcommand{\ya}[1]{}
\fi

\ifshownotes
  \usepackage[textsize=scriptsize]{todonotes}
\else
  \usepackage[disable]{todonotes}
\fi
\NewCommandCopy{\todooriginal}{\todo}
\renewcommand{\todo}[2][]{\todooriginal[#1]{TODO: #2}}

\newcommand{\aautoref}[1]{\hyperref[#1]{Appendix~\ref*{#1}}}

\ifshownotes
  \GenericWarning{}{PAPER: annotations are ON (\string\todo, \string\yh,
    \string\ya) -- set \string\shownotesfalse\space before submitting}
\fi

\usepackage{hyperref}
\usepackage{url}

\title{Trading Off Autonomy and Learning \\ with Adaptive LLM Cascades}

\author{Yilun Hua and Yoav Artzi \\
Department of Computer Science and Cornell Tech \\
Cornell University \\
\texttt{yilunhua@cs.cornell.edu, yoavartzi@cornell.edu}%
}

\iclrfinalcopy %
\begin{document}

\maketitle
\lhead{Preprint}

\begin{abstract}
We present an adaptive system where two models, a large teacher and a small student, form a cascade in an online deployment scenario. 
As the queries stream in, a \router decides whether the teacher model is needed for each query. 
We continually update the router and distill from the stronger, larger model to the smaller student, whenever the larger model is queried. This creates a non-stationary system, with both the router and the student constantly adapting. 
The process trades off the overall performance of the system and the autonomy of the small model, which reflects the privacy of the computation. 
We treat routing as a contextual bandit problem, and experiment with several non-stationary data stream distributions.
Experiments demonstrate the effectiveness of our method, and show that competing incentives can be balanced to significantly advance the Pareto efficiency of LLM serving, even without access to the teacher's logits (i.e., with API models).

\end{abstract}

\section{Introduction}\label{sec:intro}
Local deployment of large language models (LLMs) is often resource-constrained, creating a steep performance trade-off compared to cloud deployments, the currently common avenue for LLM use. 
However, different users require different capabilities, and individual users rarely, if at all, require the full spectrum of capabilities of frontier models.
A local, resource-constrained deployment can serve either an individual or many members of a privacy-focused organization, adapting to the users' query traffic and keeping local an increasing fraction of queries.
Such a specialized model, as it excels in a narrower set of capabilities, could be significantly smaller and resource efficient. 
However, the exact boundaries of this specialization vary greatly between users and over time, and are challenging to specify in advance. 
We propose to learn adaptive routing to balance performance and autonomy, while continually distilling a cloud model into an increasingly specialized small, local model.
\begin{figure}[!b]
  \centering
  \includegraphics[width=0.82\linewidth, clip]{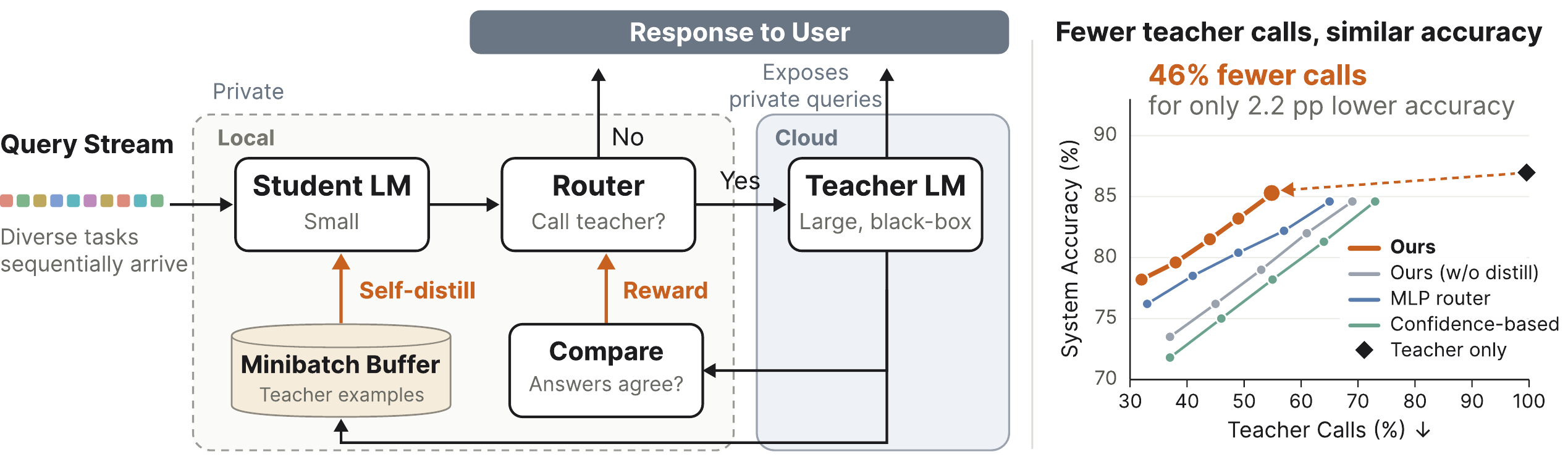}
  \caption{Overview of \ourSystem. Our system adapts continually to route between the small and large models, significantly reducing large model calls while retaining its performance.}
  \label{fig:overview}
\end{figure}

Our system, \ourSystem, sequentially handles a stream of queries, deciding whether to route to the stronger model for each query, similar to an LLM cascade~\citep{chen2023frugalgpt}.
In contrast to static cascades, our system tightly integrates continual adaptation (\autoref{fig:overview}).
We formulate routing as a contextual bandit problem, and develop a continually evolving \router based on LinUCB~\citep{Li2021contextualbanditapproach}.
Concurrently, the small model adapts through student learning, using a self-distillation technique that directly distills from a black-box cloud model.
As \autoref{fig:overview} shows, each teacher call answers the current query and provides a demonstration for distillation, while the \router adapts as the student's capabilities change.
We design our system to handle the unique challenges of an evolving LLM cascade: adapting the \router to a changing student, learning from feedback that arrives only when the teacher is called, and controlling the performance--autonomy trade-off.

We develop a suite of evaluation settings that simulate challenges of real-life query traffic that the existing LLM cascade literature does not study~\citep{jung2024trustescalatellmjudges, nie2024onlinecascadelearningefficient, wu2026deferrallearningonlineincontext}.
Our evaluation data streams include queries of various difficulty levels and distribution shifts that simulate diversity and non-stationary data streams~\citep{wang2026rlmeetsadaptivespeculative}.
We vary the degree of non-stationarity across three types of streams: a stationary mixture of six tasks, abrupt swaps between easy and hard tasks, and incremental introduction of new tasks.
These data streams together reveal issues with existing cascade systems, which our approach addresses.

Across the evaluation settings, our system dominates the Pareto frontiers of existing cascade baselines, saving up to 46\% of cloud model calls with only a 2.2-percentage-point accuracy gap relative to the cloud model (Gemini~3.1 Pro) (\autoref{fig:overview}).
Our code is available at \url{https://github.com/lil-lab/adaptive_cascade.git}.

   \section{Related Work}\label{sec:relatedwork}

\paragraph{Online LLM Cascades}
LLM cascades answer queries with a small model first and route to a stronger model when needed~\citep{chen2023frugalgpt, jung2024trustescalatellmjudges}.
The router, typically a trained classifier or a threshold on the small model's confidence, is developed before deployment. Both the model and router then stay fixed.
Online cascades that update both components remain underexplored.
\citet{nie2024onlinecascadelearningefficient} build an online cascade only for single-task classification with a small label space.
\citet{wu2026deferrallearningonlineincontext} use a confidence-based rule~\citep{jung2024trustescalatellmjudges} calibrated on a static development set. Every evaluation focuses on a single task type, where the model accumulates strategies specific to that type and accesses them via in-context learning.
We instead develop a contextual-bandit \router that adapts alongside a continually improving small model on a diverse data stream with distribution shifts.
\citet{wei2025learningroutellmsbandit} also study contextual bandit routing, but keep the LLMs fixed, train offline on static logs, and assume every routing decision receives a reward during training. In our setting, a reward is observed only if the large model is called.

\paragraph{Privacy Exposure from External API Calls} 
User queries can contain sensitive information, creating privacy risks when sent to cloud model providers~\citep{lin2023pushing6gedge}. LLM privacy research has proposed local handling when possible and masking sensitive information for necessary external calls as complementary ways to reduce exposure~\citep{zhang2025privacypreservedcascade}.
Our approach strengthens the first by identifying queries within the local model's capacity and continually expanding its capacity to reduce external exposure. Deployments can combine our approach with prompt-sanitization techniques~\citep{kan2023protectinguserprivacyremote,Chong_2025} to reduce the privacy risk of remaining cloud calls.

\paragraph{Similarity Phenomenon and Model Specialization}
Real-world LLM traffic contains queries requiring similar skills, such as table analysis or arithmetic reasoning~\citep{belcak2025smalllanguagemodelsfuture, wu2026deferrallearningonlineincontext}.
This repetition favors small, specialized models~\citep{belcak2025smalllanguagemodelsfuture}, especially local ones serving an individual or a group.
LLM traffic also exhibits temporal locality: specific task types dominate certain time windows~\citep{wang2026rlmeetsadaptivespeculative}.
Our evaluation suite captures both properties.

\paragraph{Self-Distillation for Continual Learning}
Fine-tuning on new tasks can cause catastrophic forgetting~\citep{huang2024selfsynthesizedrehearsal, yang2024selfdistillationbridges}.
Self-distillation mitigates this by training a model to match its own distribution conditioned on high-quality demonstrations (the self-teacher)~\citep{yang2024selfdistillationbridges, shenfeld2026selfdistillationenablescontinuallearning}.
\citet{shenfeld2026selfdistillationenablescontinuallearning} show that a model can learn new tasks without forgetting when the tasks are divided into clear stages and a conventional learning rate schedule can be defined in advance.
We study whether this transfers to long, diverse data streams with distribution shifts, where the cascade does not know when the data stream will end or shift distributions.

\section{Method}\label{sec:method}
\begin{figure}[!t]
  \centering
  \includegraphics[width=\linewidth]{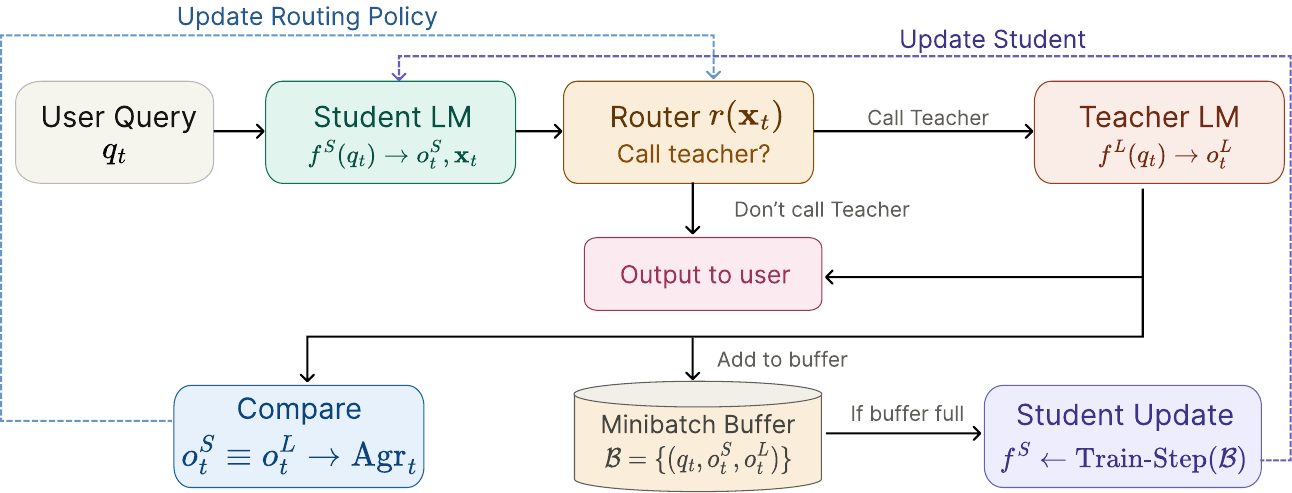}
  \caption{Illustration of \ourSystem.}
  \label{fig:detailed-cascade}
\end{figure}

\ourSystem transforms LLM cascades with two components
that adapt online: a student that adapts continually through distillation, and a \router that evolves as the student's capacity expands. All learning happens online with no separate training and deployment phases.

\subsection{The \ourSystem Framework}\label{sec:framework}
\autoref{fig:detailed-cascade} illustrates our framework.
The system observes a stream of user queries ${\mathcal{Q}=\{q_t\mid t\ge 1\}}$, generating an output answer $o_t$ for each query before processing the next.
The student $f^S$ is a locally deployed small model, and the teacher $f^L$ is a strong model, potentially behind an opaque API.
Upon receiving a query $q_t$, the system first sends it to the student $f^S$, which produces the output $o_t^S$ and context vector $\mathbf{x}_t$ based on its hidden state (\aautoref{sec:context_vector}). The \router takes $\mathbf{x}_t$ and decides whether to further send $q_t$ to the stronger model $f^L$. 
We train the router as a contextual bandit policy (\autoref{sec:router_learning}), but the framework is general, potentially admitting other approaches, such as dynamically calibrating a confidence threshold. 
If the teacher is invoked, a comparator function (\autoref{sec:comparator_function}) checks if the student output agrees with the teacher output (i.e., $o_t^S \equiv o_t^L$), producing an agreement label $\mathrm{Agr}_t$ that is used to improve the \router for future queries.
Whenever the teacher is called, the system saves the query and the outputs of the student and teacher to a minibatch buffer of size $b_s$.
When the buffer is full, a student training step is triggered (\autoref{ref:method:stdeutn-distill}).

\subsection{Student Training via Distillation}\label{ref:method:stdeutn-distill}

We use self-distillation to fine-tune the student~\citep{shenfeld2026selfdistillationenablescontinuallearning}.
We construct a `self-teacher' distribution $\tilde f^S(\cdot \mid q_t, o_t^L)$ by prompting the student itself with both the query $q_t$ and the teacher output $o_t^L$ used as an in-context demonstration.
The student distribution $f^S(\cdot \mid q_t)$ is obtained by the student prompted with only the query and no demonstration.
The training objective is to match the student distribution with the self-teacher distribution by minimizing the forward KL divergence $\KL\big(\tilde f^S(\cdot \mid q_t, o_t^L) \,\|\, f^S(\cdot \mid q_t)\big)$, following the practical implementation of \citet{shenfeld2026selfdistillationenablescontinuallearning}.
This process does not require the teacher's parameters or logits, so it suits a black-box teacher.

Consistent with \citet{shenfeld2026selfdistillationenablescontinuallearning}, we use a single student rollout for distillation.
Self-distillation also supports sampling multiple student rollouts ${y \sim f^S_\theta(\cdot \mid q_t)}$ per prompt, but doing so incurs high inference costs.
We reuse the student rollout $o_t^S$ already produced when the query was served, so that learning incurs no additional inference cost compared to a static LLM cascade.

\subsection{\Router Learning}\label{sec:router_learning}
We cast \router learning as a contextual bandit problem: whether to call the teacher depends on the context. The \router is learned online from the routing decisions and their outcomes. 
We use LinUCB with reward and exploration choices that are specific to our scenario. 

The router actions (i.e., arms in the contextual bandit literature) are \NoCallBig (not calling the teacher) and \CallBig (calling the teacher).
The system measures the success of the student response through \emph{agreement} with the teacher response. Because the teacher response is only available when the teacher is called (i.e., \CallBig router action), it is only in those cases that we can reward success. We formulate our router reward accordingly.

\paragraph{Reward Formulation} The reward at timestep $t$ with $\mathrm{Agr}_t$ as the agreement between the student and teacher and the trade-off hyperparameter $\tau\in(0,1)$ is:
\[
r_t=
\begin{cases}
0 & \text{if }\NoCallBig, \\
-1 & \text{if } \CallBig \text{ and } \mathrm{Agr}_t=1, \\
(1-\tau)/\tau & \text{if } \CallBig \text{ and } \mathrm{Agr}_t=0
\end{cases}\;\;.
\]
When the \router chooses \NoCallBig, the teacher output is not observed, so the system cannot determine whether the student and teacher agree (i.e., $\mathrm{Agr}_t$ is not available). We therefore use a fixed reward of $0$. When the \router chooses \CallBig, the system observes the teacher output and determines whether the two models agree (i.e., computes $\mathrm{Agr}_t$). The reward for a teacher call upon disagreement is higher than the \NoCallBig reward (thus positive), because the teacher call prevented the system from deviating from the teacher model it aims to match. On the other hand, the reward for an unnecessary teacher call (when both models agree) is negative.
Our definition fixes the negative reward at $-1$, without loss of generality, because only the ratio between the positive and negative rewards matters. We further explain the reward formulation in \aautoref{sec:reward_formulation_details}.

The two teacher-call rewards encode the performance--autonomy trade-off through the single bounded hyperparameter $\tau\in(0,1)$. Increasing $\tau$ lowers the positive reward for overriding the student and therefore favors fewer teacher calls. Defining the positive reward as $(1-\tau)/\tau$ gives $\tau$ an interpretation similar to the risk-tolerance hyperparameter in prior cascade work~\citep{jung2024trustescalatellmjudges}. If the \router has seen similar queries enough times that it recovers the true expected reward (the asymptotic interpretation), $\tau$ is an upper bound on the probability of the student disagreeing with the teacher when the \router chooses \NoCallBig (\aautoref{append:tau_interpretation}).

\begin{algorithm}[h]
  \renewcommand{\thealgorithm}{1}
  \caption{LinUCB online learning of the \router.}
  \label{alg:linucb-cascade}
  {\small
  \begin{algorithmic}[1]
    \State \textbf{Hyperparameters:} exploration weight $\alpha>0$; regularization weight $\lambda>0$; trade-off control $\tau\in(0,1)$
    \State \textbf{Router decisions:} $\{\CallBig,\NoCallBig\}$
    \State \textbf{Initialize:} $\mathbf{A}_1\gets \lambda \mathbf{I}_d$\;;\;$\mathbf{b}_1\gets\mathbf{0}_d$
      \Comment{\textcolor{gray}{\footnotesize $\lambda\mathbf{I}_d$ is a scaled identity matrix; $\mathbf{0}_d$ is a zero vector}}
    \For{$t = 1, 2, \dots$}
      \State Student produces $o_t^S$ and context $\mathbf{x}_t\in\mathbb{R}^d$ for $q_t$
      \State $\hat{\boldsymbol{\theta}}_t\gets \mathbf{A}_t^{-1}\mathbf{b}_t$
       \Comment{\textcolor{gray}{\footnotesize Fit a ridge regression model for reward estimate}}
      \State $\hat r_t\gets \hat{\boldsymbol{\theta}}_t^\top\mathbf{x}_t$
        \Comment{\textcolor{gray}{\footnotesize Estimated reward of calling the teacher}}
      \State $u_t\gets\sqrt{\mathbf{x}_t^\top \mathbf{A}_t^{-1}\mathbf{x}_t}$
        \Comment{\textcolor{gray}{\footnotesize Uncertainty under the current context}}
      \State $\textsc{ucb}_t\gets \hat r_t+\alpha u_t$
        \Comment{\textcolor{gray}{\footnotesize Upper confidence bound on the estimated reward}}
      \If{$\textsc{ucb}_t>0$}
        \State \CallBig: call the teacher to obtain $o_t^L$; output $o_t^L$
        \State $\mathrm{Agr}_t\gets\mathbf{1}[o_t^S\equiv o_t^L]$
          \Comment{\textcolor{gray}{\footnotesize Agreement between the student and teacher}}
        \If{$\mathrm{Agr}_t=1$}
          \State $r_t\gets -1$
           \Comment{\textcolor{gray}{\footnotesize Negative reward for an unnecessary $\CallBig$}}
        \Else
          \State $r_t\gets(1-\tau)/\tau$
           \Comment{\textcolor{gray}{\footnotesize Positive reward for a useful $\CallBig$}}
        \EndIf
        \State $\mathbf{A}_{t+1}\gets \mathbf{A}_t+\mathbf{x}_t\mathbf{x}_t^\top$;  $\mathbf{b}_{t+1}\gets\mathbf{b}_t+r_t\mathbf{x}_t$
        \Comment{\textcolor{gray}{\footnotesize Update the recorded contexts and rewards}}
      \Else
        \State \NoCallBig: output the student's answer $o_t^S$ 
        \Comment{\textcolor{gray}{\footnotesize Implicitly $r_t\gets 0$}}
      \EndIf
    \EndFor
  \end{algorithmic}
  }
\end{algorithm}

\paragraph{LinUCB for Router Learning}
\autoref{alg:linucb-cascade} describes our router learning. 
The algorithm initializes a matrix $\mathbf{A}$ and a vector $\mathbf{b}$ with $\lambda \mathbf{I}_d$ and $\mathbf{0}_d$, where $d$ is the dimension of the context vector. $\mathbf{A}$ and $\mathbf{b}$ together track the observed rewards and context vectors and are updated after each teacher call.
At timestep $t$, the student produces an output $o_t^S$ and context vector $\mathbf{x}_t$. The algorithm estimates the reward of calling the teacher with a ridge regression fitted to the history of observed rewards and context vectors. The vector $\mathbf{A}_t^{-1}\mathbf{b}_t$ computes $\hat{\boldsymbol{\theta}}_t$, the fitted regression coefficients at this timestep. $\hat r_t=\hat{\boldsymbol{\theta}}_t^\top\mathbf{x}_t$ is then the estimated reward of a teacher call given the context $\mathbf{x}_t$. The $\lambda$ in line 3 is the standard regularization weight in ridge regression, a hyperparameter for us to choose.

Following LinUCB, we quantify uncertainty in the estimate as $u_t=\sqrt{\mathbf{x}_t^\top \mathbf{A}_t^{-1}\mathbf{x}_t}$. It is larger when the \router observes fewer similar contexts and decreases as it observes more. The router adds the exploration bonus $\alpha u_t$ to $\hat r_t$ to obtain the upper confidence bound $\textsc{ucb}_t$, where $\alpha$ is the hyperparameter that controls exploration. A high exploration coefficient $\alpha$ encourages the \router to call the teacher regardless of the estimated reward.

The routing decision is based on whether $\textsc{ucb}_t$ is greater than 0, because we fix the reward of \NoCallBig at 0 and do not use an exploration bonus for it (see below). When the teacher is called, the system checks if the student and teacher answers agree by sending the student answer to the teacher, or a predefined comparator function (\autoref{sec:comparator_function}), and produces the agreement label $\mathrm{Agr}_t$. The call receives a positive reward $(1-\tau)/\tau$ when the student and teacher disagree, and $-1$ when they agree. The \router then adds $\mathbf{x}_t\mathbf{x}_t^\top$ to $\mathbf{A}_t$ and $r_t\mathbf{x}_t$ to $\mathbf{b}_t$, the standard update to track observed contexts and rewards, making the $\mathbf{A}_t^{-1}\mathbf{b}_t$ in line 6 a ridge regression fitted to the data so far. When the teacher is not called, the student output is returned, the reward is implicitly $0$, and $\mathbf{A}_t$ and $\mathbf{b}_t$ remain unchanged. As the student improves on a query type, teacher calls on that type more often receive reward $-1$, which lowers their estimated reward and shifts subsequent queries towards \NoCallBig.

\paragraph{Exploration Weighting} Our algorithm is equivalent to the standard LinUCB (disjoint LinUCB)~\citep{Li2021contextualbanditapproach}, except that we use our specific reward formulation and force the exploration bonus of \NoCallBig to $0$.
The standard LinUCB maintains exploration bonuses for both actions.
Because \NoCallBig's reward is fixed and predefined, choosing \NoCallBig reveals no new information about its reward (useless exploration). The only useful exploration is choosing \CallBig when the \router has a high uncertainty about this action.
With this modification, \NoCallBig's exploration bonus and reward are both $0$, so its UCB is always $0$.
The \router's decision is therefore the simple comparison in line 10 of \autoref{alg:linucb-cascade}: call the teacher when \CallBig's UCB is positive.
This modification makes the exploration weight $\alpha$ monotonically control how much the \router engages in useful exploration (choosing \CallBig upon high uncertainty). This does not hold for standard LinUCB, and the modification gives better performance empirically.
\aautoref{sec:exploration_bonus} provides the full argument and supporting experiments.

   \section{Evaluation Suite for Evolving Cascades}\label{sec:evaluation}

Evaluating an evolving cascade requires streaming queries sequentially rather than treating them as i.i.d.\ instances.
Both the \smallLM and the \router change as queries arrive, so the system's behavior on each query depends on the earlier queries in the stream.
Because no single stream captures every failure mode, we construct streams that differ in their task datasets and distribution shifts.

\paragraph{Task Datasets}
We use six tasks spanning different difficulty levels to build the streams: \mbox{\textbf{Banking77}} (77-label classification of banking-domain queries)~\citep{casanueva2020banking77}, \textbf{CLINC150} (150-label classification of customer service queries)~\citep{larson2019clinc150}, \textbf{\gsm} (math questions from GSM-symbolic, an augmented version of GSM8K)~\citep{mirzadeh2024gsmsymbolic}, \textbf{Tablebench} (table understanding and analysis)~\citep{wu2025tablebench}, \textbf{Chemistry} (chemistry reasoning)~\citep{feng2024sciknoweval}, and \textbf{MiniCheck} (document-grounded fact-checking)~\citep{tang2024minicheck}.

The tasks differ in the initial performance gap between the \smallLM and the \bigLM and in how quickly the \smallLM closes that gap through distillation.
The \smallLM adapts fastest on the two classification tasks, and slowest on Tablebench and Chemistry. MiniCheck serves as a control: the off-the-shelf \smallLM already matches the \bigLM, so a good \router should quickly stop making teacher calls.

\paragraph{Data Streams}
We design five data streams organized into three families, \textbf{S1}--\textbf{S3}, which differ in the type and extent of distribution shift.
The suite contains one S1 stream, two S2 streams, and two S3 streams.
\autoref{fig:streams} provides an illustration, and \aautoref{sec:stream_details} details each stream's composition. We focus on one stream from each family in the main paper and report the others in the appendix.

\begin{enumerate}[leftmargin=2.16em, labelindent=0.30em, labelwidth=1.50em, labelsep=0.36em, align=left]
    \item[\textbf{S1:}] \itemhead{Balanced} A single-stage stream randomly mixing all six tasks (3{,}000 instances each unless fewer are available).

    \item[\textbf{S2:}] \itemhead{Abrupt Task Swap} A three-stage stream that tests adaptation to abrupt changes in query traffic. The first 1{,}300 instances contain only Task A, the next 1{,}300 only Task B, and the final 1{,}300 return to Task A. The two S2 streams in our evaluation suite pair \gsm with Tablebench and reverse their order: easy--hard--easy or hard--easy--hard. Tablebench is the hard task in both streams. These shifts test whether the \smallLM retains what it learned and whether the \router recognizes a returning task that the \smallLM can now handle, rather than invoking unnecessary teacher calls.
    We additionally evaluate in \aautoref{sec:banking_visualizations} two S2 variants that use Banking77 instead of \gsm as the easy task. They lead to the same conclusions.

    \item[\textbf{S3:}] \itemhead{Incremental Task Introduction} A four-stage stream that introduces new tasks while retaining tasks from earlier stages. All stages contain the same number of instances. Stage 1 is a balanced mixture of two tasks. Each later stage draws half of its queries from a newly introduced task and splits the other half equally among the tasks seen so far. The easy-first stream starts with Banking77 and \gsm; the hard-first stream starts with Chemistry and Tablebench.
\end{enumerate}

\paragraph{Metrics}
We evaluate a cascade system by its average \textbf{accuracy} and \textbf{teacher call rate} across a data stream.
Higher accuracy and fewer teacher calls are better.
Teacher call rate reflects the \smallLM's autonomy. Given two systems with the same accuracy, a better system should have its \smallLM solve more queries on its own instead of invoking the \bigLM. We focus on the teacher call rate rather than cost or latency because it is agnostic to implementation details (e.g., hardware and API pricing), and because each teacher call is a query exposed to the model provider, increasing the privacy risk.

For in-depth analysis, we also report two agreement rates. The \textbf{\systemAgr rate} measures how often the final system output agrees with the \bigLM and closely correlates with system accuracy. The \textbf{\studentAgr rate} measures how often the \smallLM output agrees with the \bigLM, regardless of the routing decision,\footnote{We obtain the \bigLM output for computing this metric even when the cascade does not call the \bigLM.} reflecting the \smallLM's ability.

Contextual bandit research typically also analyzes \emph{regret}, the difference in reward between a policy and the optimal policy that always takes the action with the highest expected reward~\citep{Li2021contextualbanditapproach}.
Regret is not well-suited to our scenario because it measures a system by a single reward, which collapses accuracy and teacher call rate, the two quantities whose trade-off we study.

   \section{Experiment Setup}\label{sec:exp_setup}
We use Qwen~2.5 Instruct (3B) as the \smallLM and Gemini~3.1 Pro as the \bigLM. \aautoref{thinking_results} reports similar results with Qwen~3 (1.7B), a thinking model, as the student.\footnote{\aautoref{sec:implementation_details} provides further details about the models, training, and baselines.}

\paragraph{Comparator Function}\label{sec:comparator_function}
The comparator determines whether the \smallLM and \bigLM answers agree (\autoref{sec:framework}).
A straightforward approach is to ask the \bigLM to both generate its own answer and compare it with the \smallLM's answer.
We optimize our experiments to save \bigLM calls, and cache the \bigLM answers to queries, because they recur across experiments.
Therefore, we do not use the \bigLM to compute agreement, but instead use the answer-extraction and comparison procedure provided by each task dataset.
This optimization does not impact the outcome of our evaluations.

\paragraph{Baselines}\label{sec:baselines}
We compare our system with three baselines: 
\itemhead{(B1) \notrain} uses our adaptive \router but keeps the \smallLM frozen (i.e., no distillation); 
\itemhead{(B2) Conf.} routes when the normalized generation probability (used as confidence) falls below a threshold~\citep{jung2024trustescalatellmjudges,wu2026deferrallearningonlineincontext}, which is calibrated during a cold-start stage of 500 instances because we do not have a development set;
and \itemhead{(B3) MLP} follows \citet{nie2024onlinecascadelearningefficient} and trains an MLP to predict whether to route to the \bigLM. The original work focuses on classification tasks, so its context vector is the class probabilities. We instead use our context vector, defined in \autoref{sec:method}.

B2 and B3 each combine a \router from related work with our distillation procedure. \aautoref{sec:exploration_bonus} ablates zeroing out \NoCallBig's exploration bonus.

\input{tables/main_combined_table}
\definecolor{dsBank}{HTML}{9A8822}   %
\definecolor{dsClinc}{HTML}{899DA4}  %
\definecolor{dsGsm}{HTML}{74A089}    %
\definecolor{dsTable}{HTML}{F8AFA8}  %
\definecolor{dsChem}{HTML}{FDDDA0}   %
\definecolor{dsMini}{HTML}{F5CDB4}   %

\begin{figure}[t]
  \centering
  \begin{tikzpicture}[
      x=1cm, y=1cm,
      rowname/.style  ={font=\scriptsize\bfseries, anchor=west},
      rowsub/.style   ={font=\scriptsize, color=black!55, anchor=north west,
                        align=left, inner sep=0pt},
      stagelab/.style ={font=\tiny, color=black!55, anchor=south},
      axlab/.style    ={font=\tiny, color=black!55, anchor=east},
      hairedge/.style ={draw=white, line width=0.2pt},
      sep/.style      ={draw=black!80, dash pattern=on 1.8pt off 1.2pt,
                        line width=0.8pt},
    ]

    \def\Wstrip{9.55}  %
    \def\Hband{0.19}   %
    \def\Rgap{0.82}    %
    \def\Lcol{-4.20}   %
    \def\StageLabelGap{0.04}

    \newcommand{\dsstrip}[4]{%
      \xdef\xcur{#2}%
      \pgfmathsetmacro{\ylo}{#1-\Hband/2}%
      \foreach \c/\w in {#3}{%
        \draw[fill=\c, #4]
              (\xcur,\ylo) rectangle ++(\w,\Hband);
        \pgfmathsetmacro{\nx}{\xcur+\w}%
        \xdef\xcur{\nx}%
      }%
    }
    \newcommand{\dslines}[3]{%
      \foreach \k in {1,...,#3}{%
        \pgfmathsetmacro{\bx}{\k*#2}%
        \draw[sep] (\bx,{#1-\Hband/2-0.14}) -- (\bx,{#1+\Hband/2+0.14});
      }%
    }
    \newcommand{\dscaps}[3]{%
      \foreach \k in {1,...,#3}{%
        \pgfmathsetmacro{\cx}{(\k-0.5)*#2}%
        \node[stagelab] at (\cx,{#1+\Hband/2+\StageLabelGap}) {Stage \k};
      }%
    }
    \newcommand{\dslabel}[3]{%
      \node[rowname] at (\Lcol,{#1+0.28})  {#2};
      \node[rowsub]  at (\Lcol,{#1+0.15})  {#3};
    }

    \pgfmathsetmacro{\yA}{0}
    \pgfmathsetmacro{\yB}{-\Rgap}
    \pgfmathsetmacro{\yC}{-2*\Rgap}

    \pgfmathsetmacro{\dsu}{\Wstrip/(10*16.6)}   %
    \pgfmathsetmacro{\wThree}{3.0*\dsu}
    \pgfmathsetmacro{\wTable}{2.7*\dsu}
    \pgfmathsetmacro{\wChem}{1.9*\dsu}
    \pgfmathsetmacro{\dscyc}{\Wstrip/10}
    \foreach \k in {0,2,4,6,8}{%
      \pgfmathsetmacro{\dsx}{\k*\dscyc}%
      \dsstrip{\yA}{\dsx}{dsBank/\wThree, dsTable/\wTable, dsGsm/\wThree,
                          dsMini/\wThree, dsClinc/\wThree, dsChem/\wChem}{hairedge}
    }
    \foreach \k in {1,3,5,7,9}{%
      \pgfmathsetmacro{\dsx}{\k*\dscyc}%
      \dsstrip{\yA}{\dsx}{dsGsm/\wThree, dsMini/\wThree, dsBank/\wThree,
                          dsChem/\wChem, dsTable/\wTable, dsClinc/\wThree}{hairedge}
    }
    \node[stagelab] at ({\Wstrip/2},{\yA+\Hband/2+\StageLabelGap}) {A single stage};
    \dslabel{\yA}{S1: Balanced}
            {All six tasks in equal proportion.\\
             The actual data are shuffled.}

    \pgfmathsetmacro{\sB}{\Wstrip/3}
    \dsstrip{\yB}{0}{dsGsm/\sB, dsTable/\sB, dsGsm/\sB}{draw=none}
    \dslines{\yB}{\sB}{2}
    \dscaps{\yB}{\sB}{3}
    \dslabel{\yB}{S2: Abrupt Task Swap}
            {Three stages. One task per stage. The\\
             first and last stage have the same task.}

    \pgfmathsetmacro{\sC}{\Wstrip/4}   %
    \pgfmathsetmacro{\hC}{\sC/2}       %
    \pgfmathsetmacro{\hCii}{\hC/2}     %
    \pgfmathsetmacro{\hCiii}{\hC/3}
    \pgfmathsetmacro{\hCiv}{\hC/4}
    \dsstrip{\yC}{0}{%
      dsBank/\hC,   dsGsm/\hC,
      dsClinc/\hC,  dsBank/\hCii,   dsGsm/\hCii,
      dsTable/\hC,  dsBank/\hCiii,  dsGsm/\hCiii,  dsClinc/\hCiii,
      dsChem/\hC,   dsBank/\hCiv,   dsGsm/\hCiv,   dsClinc/\hCiv,
      dsTable/\hCiv}{draw=none}
    \dslines{\yC}{\sC}{3}
    \dscaps{\yC}{\sC}{4}
    \dslabel{\yC-0.10}{S3: Incremental Task Introduction}
            {Each stage adds a new task as half of\\
             its queries, the rest split over the seen\\
             tasks and the data shuffled within each stage.}

    \pgfmathsetmacro{\yax}{\yC-0.68}
    \draw[-{Straight Barb[length=2.4pt,width=2.6pt]}, black!55, line width=0.5pt]
          (1.75,\yax) -- (\Wstrip,\yax);
    \node[axlab] at (1.65,\yax) {Time Step $t$};

  \end{tikzpicture}
  \caption{Illustration of the three data stream families. Each colored block denotes a
    task. The block width represents the number of task instances. Queries are shuffled within each stage (not shown).
    }
  \label{fig:streams}
\end{figure}
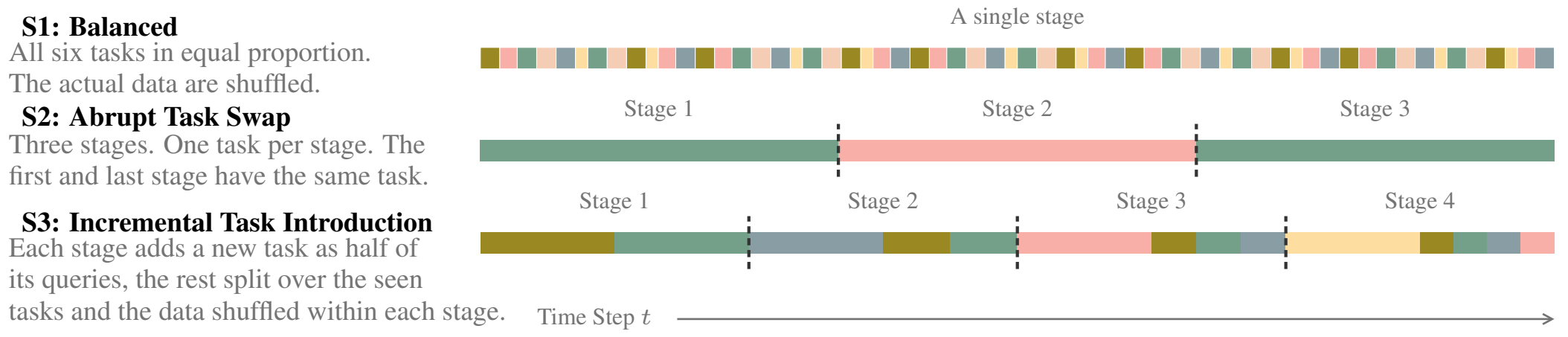

\pgfplotsset{
    discard if not/.style 2 args={
        x filter/.append code={%
            \pgfplotstablegetelem{\coordindex}{#1}\of\paretotbl
            \edef\tempa{\pgfplotsretval}%
            \ifnum\pdfstrcmp{\tempa}{#2}=0\else\def\pgfmathresult{nan}\fi
        }
    }
}

\newcommand{\paretodots}[1]{%
    \pgfplotstableread[col sep=comma,
        columns/method_prefix/.style={string type}]
        {figures/pareto_dots/#1}\paretotbl
    \addplot[only marks, mark=square*, mark size=1.5pt, color=\paretoColorMLP,
             opacity=\paretoBaselineOpacity,
             discard if not={method_prefix}{mlp_new}]
        table[x=cost_pct, y=system_acc_pct] {\paretotbl};
    \addplot[only marks, mark=triangle*, mark size=2.0pt, color=\paretoColorConf,
             opacity=\paretoBaselineOpacity,
             discard if not={method_prefix}{conf}]
        table[x=cost_pct, y=system_acc_pct] {\paretotbl};
    \addplot[only marks, mark=*, mark size=1.5pt, color=\paretoColorOurs,
             discard if not={method_prefix}{linucb_new}]
        table[x=cost_pct, y=system_acc_pct] {\paretotbl};
    \addplot[only marks, mark=x, mark size=2.0pt, color=\paretoColorNoTrain,
             mark options={line width=\paretoNoTrainLineWidth},
             discard if not={method_prefix}{ours_no_train}]
        table[x=cost_pct, y=system_acc_pct] {\paretotbl};
    \addplot[only marks, mark=diamond*, mark size=2.2pt, color=black,
             discard if not={method_prefix}{teacher_only}]
        table[x=cost_pct, y=system_acc_pct] {\paretotbl};
}

\newcommand{\paretocoordinatelabels}[4][]{%
    \node[anchor=south, xshift=-9pt, yshift=7pt, inner sep=1pt, font=\tiny,
          text=\paretoColorOurs]
        at (axis cs:#2,#3)
        {(\pgfmathprintnumber[fixed,precision=1]{#2},
          \pgfmathprintnumber[fixed,precision=1]{#3})}
        edge[-{Stealth[length=1.5pt,width=1.6pt]},
             draw=\paretoColorOurs, line width=0.4pt,
             shorten >=2.7pt] (axis cs:#2,#3);
    \node[anchor=south east, xshift=-1pt, yshift=1pt, inner sep=1pt,
          font=\tiny, text=black, #1]
        at (axis cs:100,#4)
        {(100, \pgfmathprintnumber[fixed,precision=1]{#4})};
}

\newcommand{\paretoaccuracydots}[1]{%
    \pgfplotstableread[col sep=comma,
        columns/method_prefix/.style={string type}]
        {figures/pareto_dots/#1}\paretotbl
    \addplot[only marks, mark=square*, mark size=1.5pt, color=\paretoColorMLP,
             opacity=\paretoBaselineOpacity,
             discard if not={method_prefix}{mlp_new}]
        table[x=cost_pct, y=system_acc_pct] {\paretotbl};
    \addplot[only marks, mark=triangle*, mark size=2.0pt, color=\paretoColorConf,
             opacity=\paretoBaselineOpacity,
             discard if not={method_prefix}{conf}]
        table[x=cost_pct, y=system_acc_pct] {\paretotbl};
    \addplot[only marks, mark=*, mark size=1.5pt, color=\paretoColorOurs,
             discard if not={method_prefix}{linucb_new}]
        table[x=cost_pct, y=system_acc_pct] {\paretotbl};
    \addplot[only marks, mark=x, mark size=2.0pt, color=\paretoColorNoTrain,
             mark options={line width=\paretoNoTrainLineWidth},
             discard if not={method_prefix}{ours_no_train}]
        table[x=cost_pct, y=system_acc_pct] {\paretotbl};
    \addplot[only marks, mark=diamond*, mark size=2.2pt, color=black,
             discard if not={method_prefix}{teacher_only}]
        table[x=cost_pct, y=system_acc_pct] {\paretotbl};
}

\newcommand{\paretoqwenaccuracydots}[1]{%
    \pgfplotstableread[col sep=comma,
        columns/method/.style={string type}]
        {figures/qwen3_pareto_dots/#1}\paretotbl
    \addplot[only marks, mark=square*, mark size=1.5pt, color=\paretoColorMLP,
             opacity=\paretoBaselineOpacity,
             discard if not={method}{mlp_new}]
        table[x=cost_pct, y=system_acc_pct] {\paretotbl};
    \addplot[only marks, mark=triangle*, mark size=2.0pt, color=\paretoColorConf,
             opacity=\paretoBaselineOpacity,
             discard if not={method}{conf}]
        table[x=cost_pct, y=system_acc_pct] {\paretotbl};
    \addplot[only marks, mark=*, mark size=1.5pt, color=\paretoColorOurs,
             discard if not={method}{linucb_new}]
        table[x=cost_pct, y=system_acc_pct] {\paretotbl};
    \addplot[only marks, mark=x, mark size=2.0pt, color=\paretoColorNoTrain,
             mark options={line width=\paretoNoTrainLineWidth},
             discard if not={method}{ours_no_train}]
        table[x=cost_pct, y=system_acc_pct] {\paretotbl};
    \addplot[only marks, mark=diamond*, mark size=2.2pt, color=black,
             discard if not={method}{teacher_only}]
        table[x=cost_pct, y=system_acc_pct] {\paretotbl};
}

\newcommand{\paretoablationdots}[1]{%
    \paretoaccuracydots{#1}%
    \pgfplotstableread[col sep=comma,
        columns/method_prefix/.style={string type}]
        {figures/pareto_dots/#1}\paretotbl
    \addplot[only marks, mark=pentagon*, mark size=1.8pt,
             color=\paretoColorVanilla,
             discard if not={method_prefix}{vanilla_linucb}]
        table[x=cost_pct, y=system_acc_pct] {\paretotbl};
}

\providecommand{\paretoPanelWidth}{0.280\linewidth}
\providecommand{\paretoPanelHeight}{0.285\linewidth}
\providecommand{\paretoHSep}{0.40cm}
\providecommand{\paretoLegendMarkerYOffset}{-2pt}

\providecommand{\paretoLegendStrip}{%
    \begin{tikzpicture}[baseline]
        \draw[color=\paretoColorOurs] (0,0) node[mark size=1.6pt]{\pgfuseplotmark{*}};
        \node[anchor=west, font=\scriptsize, inner sep=2pt] at (0.08,0) {Ours};
        \draw[color=\paretoColorNoTrain, line width=\paretoNoTrainLineWidth] (0,-0.36) node[mark size=2.0pt, xshift=\paretoAblationLegendIndent]{\pgfuseplotmark{x}};
        \node[anchor=west, font=\scriptsize, inner sep=2pt, xshift=\paretoAblationLegendIndent] at (0.08,-0.36) {\notrain};
        \draw[color=\paretoColorMLP, opacity=\paretoBaselineOpacity] (0,-0.72) node[mark size=1.6pt]{\pgfuseplotmark{square*}};
        \node[anchor=west, font=\scriptsize, inner sep=2pt] at (0.08,-0.72) {MLP};
        \draw[color=\paretoColorConf, opacity=\paretoBaselineOpacity] (0,-1.08) node[mark size=2.0pt]{\pgfuseplotmark{triangle*}};
        \node[anchor=west, font=\scriptsize, inner sep=2pt] at (0.08,-1.08) {Confidence-based};
        \draw[color=black] (0,-1.44) node[mark size=2.2pt]{\pgfuseplotmark{diamond*}};
        \node[anchor=west, font=\scriptsize, inner sep=2pt] at (0.08,-1.44) {Teacher only};
    \end{tikzpicture}%
}

\providecommand{\paretoLegendRow}{%
    \begin{tikzpicture}[baseline]
        \draw[color=\paretoColorOurs] (0,0) node[mark size=1.6pt]{\pgfuseplotmark{*}};
        \node[anchor=west, font=\scriptsize, inner sep=2pt] at (0.08,0) {Ours};
        \draw[color=\paretoColorNoTrain, line width=\paretoNoTrainLineWidth] (0.90,0) node[mark size=2.0pt]{\pgfuseplotmark{x}};
        \node[anchor=west, font=\scriptsize, inner sep=2pt] at (0.98,0) {\notrain};
        \draw[color=\paretoColorMLP, opacity=\paretoBaselineOpacity] (2.35,0) node[mark size=1.6pt]{\pgfuseplotmark{square*}};
        \node[anchor=west, font=\scriptsize, inner sep=2pt] at (2.43,0) {MLP};
        \draw[color=\paretoColorConf, opacity=\paretoBaselineOpacity] (3.20,0) node[mark size=2.0pt]{\pgfuseplotmark{triangle*}};
        \node[anchor=west, font=\scriptsize, inner sep=2pt] at (3.28,0) {Confidence-based};
        \draw[color=black] (5.35,0) node[mark size=2.2pt]{\pgfuseplotmark{diamond*}};
        \node[anchor=west, font=\scriptsize, inner sep=2pt] at (5.43,0) {Teacher only};
    \end{tikzpicture}%
}

\providecommand{\paretoLegendInside}{%
    \begin{tikzpicture}[baseline]
        \draw[color=\paretoColorOurs] (0,0) node[mark size=1.3pt, yshift=\paretoLegendMarkerYOffset]{\pgfuseplotmark{*}};
        \node[anchor=west, font=\tiny, inner sep=1pt] at (0.06,0) {Ours};
        \draw[color=\paretoColorNoTrain, line width=\paretoNoTrainLineWidth] (0,-0.25) node[mark size=1.6pt, xshift=\paretoAblationLegendIndent, yshift=\paretoLegendMarkerYOffset]{\pgfuseplotmark{x}};
        \node[anchor=west, font=\tiny, inner sep=1pt, xshift=\paretoAblationLegendIndent] at (0.06,-0.25) {\notrain};
        \draw[color=\paretoColorMLP, opacity=\paretoBaselineOpacity] (0,-0.50) node[mark size=1.3pt, yshift=\paretoLegendMarkerYOffset]{\pgfuseplotmark{square*}};
        \node[anchor=west, font=\tiny, inner sep=1pt] at (0.06,-0.50) {MLP};
        \draw[color=\paretoColorConf, opacity=\paretoBaselineOpacity] (0,-0.75) node[mark size=1.6pt, yshift=\paretoLegendMarkerYOffset]{\pgfuseplotmark{triangle*}};
        \node[anchor=west, font=\tiny, inner sep=1pt] at (0.06,-0.75) {Conf.};
        \draw[color=black] (0,-1.00) node[mark size=1.7pt, yshift=\paretoLegendMarkerYOffset]{\pgfuseplotmark{diamond*}};
        \node[anchor=west, font=\tiny, inner sep=1pt] at (0.06,-1.00) {T. Only};
    \end{tikzpicture}%
}

\providecommand{\paretoSweepLegend}{%
    \begin{tikzpicture}[baseline]
        \draw[color=\paretoColorOurs] (0,0) node[mark size=1.6pt]{\pgfuseplotmark{*}};
        \node[anchor=west, font=\scriptsize, inner sep=2pt] at (0.08,0) {Ours};
        \draw[color=\paretoColorNoTrain, line width=\paretoNoTrainLineWidth] (0,-0.36) node[mark size=2.0pt, xshift=\paretoAblationLegendIndent]{\pgfuseplotmark{x}};
        \node[anchor=west, font=\scriptsize, inner sep=2pt, xshift=\paretoAblationLegendIndent] at (0.08,-0.36) {\notrain};
        \draw[color=\paretoColorMLP, opacity=\paretoBaselineOpacity] (0,-0.72) node[mark size=1.6pt]{\pgfuseplotmark{square*}};
        \node[anchor=west, font=\scriptsize, inner sep=2pt] at (0.08,-0.72) {MLP};
        \draw[color=\paretoColorConf, opacity=\paretoBaselineOpacity] (0,-1.08) node[mark size=2.0pt]{\pgfuseplotmark{triangle*}};
        \node[anchor=west, font=\scriptsize, inner sep=2pt] at (0.08,-1.08) {Confidence-based};
        \draw[color=black] (0,-1.44) node[mark size=2.2pt]{\pgfuseplotmark{diamond*}};
        \node[anchor=west, font=\scriptsize, inner sep=2pt] at (0.08,-1.44) {Teacher only};
    \end{tikzpicture}%
}

\providecommand{\paretoAblationLegend}{%
    \begin{tikzpicture}[baseline]
        \draw[color=\paretoColorOurs] (0,0) node[mark size=1.6pt]{\pgfuseplotmark{*}};
        \node[anchor=west, font=\scriptsize, inner sep=2pt] at (0.08,0) {Ours};
        \draw[color=\paretoColorNoTrain, line width=\paretoNoTrainLineWidth] (0,-0.36) node[mark size=2.0pt, xshift=\paretoAblationLegendIndent]{\pgfuseplotmark{x}};
        \node[anchor=west, font=\scriptsize, inner sep=2pt, xshift=\paretoAblationLegendIndent] at (0.08,-0.36) {\notrain};
        \draw[color=\paretoColorVanilla] (0,-0.72) node[mark size=1.8pt, xshift=\paretoAblationLegendIndent]{\pgfuseplotmark{pentagon*}};
        \node[anchor=west, font=\scriptsize, inner sep=2pt, xshift=\paretoAblationLegendIndent] at (0.08,-0.72) {\vanillaLinUCB};
        \draw[color=\paretoColorMLP, opacity=\paretoBaselineOpacity] (0,-1.08) node[mark size=1.6pt]{\pgfuseplotmark{square*}};
        \node[anchor=west, font=\scriptsize, inner sep=2pt] at (0.08,-1.08) {MLP};
        \draw[color=\paretoColorConf, opacity=\paretoBaselineOpacity] (0,-1.44) node[mark size=2.0pt]{\pgfuseplotmark{triangle*}};
        \node[anchor=west, font=\scriptsize, inner sep=2pt] at (0.08,-1.44) {Confidence-based};
        \draw[color=black] (0,-1.80) node[mark size=2.2pt]{\pgfuseplotmark{diamond*}};
        \node[anchor=west, font=\scriptsize, inner sep=2pt] at (0.08,-1.80) {Teacher only};
    \end{tikzpicture}%
}

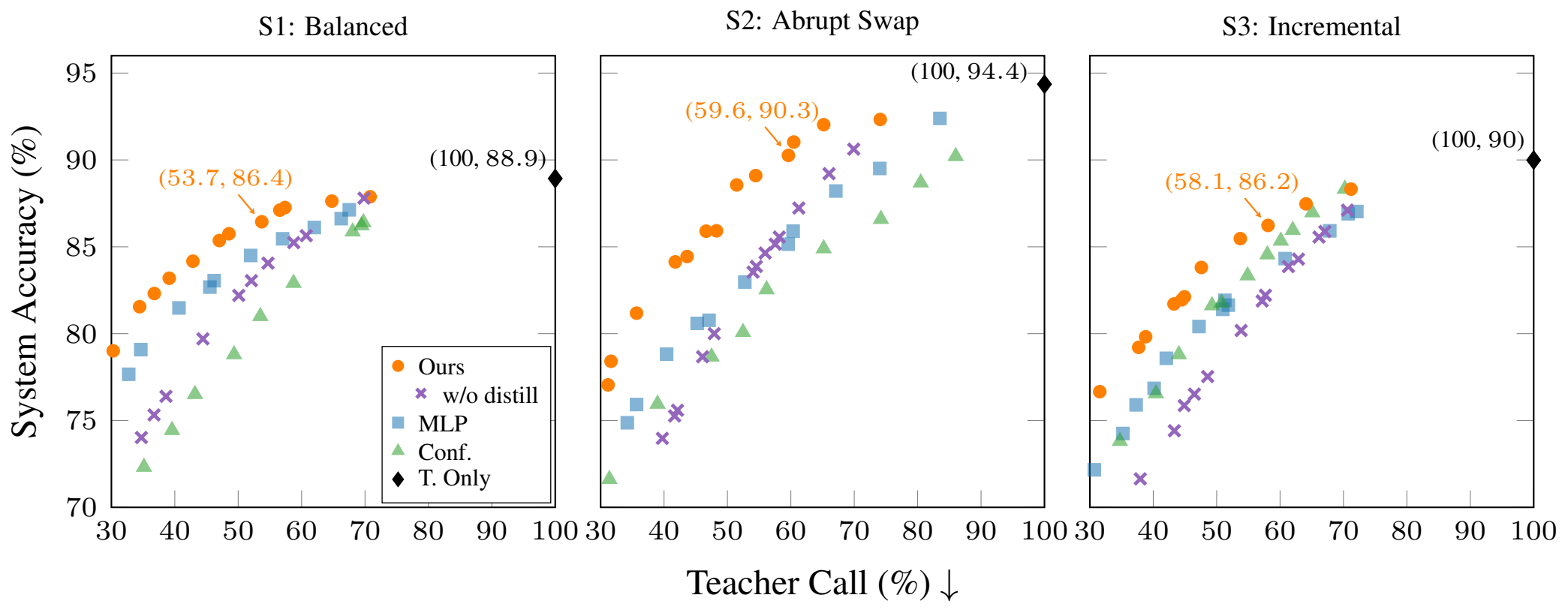
\begin{figure}[t]
    \centering
    \begin{tikzpicture}
        \begin{groupplot}[
            group style={
                group size=3 by 1,
                horizontal sep=\paretoHSep,
                yticklabels at=edge left,
            },
            width=\paretoPanelWidth,
            height=\paretoPanelHeight,
            scale only axis,
            tick align=inside,
            xtick pos=left,
            tick label style={font=\scriptsize},
            label style={font=\scriptsize},
            title style={font=\scriptsize, align=center, yshift=-1ex},
            scaled x ticks=false, scaled y ticks=false,
            xmin=30, xmax=100,
            ymin=70, ymax=96,
            xtick={30,40,50,60,70,80,90,100},
            ytick={70,75,80,85,90,95},
        ]
            \nextgroupplot[title={S1: Balanced}]
                \paretodots{balanced.csv}
                \paretocoordinatelabels{53.7}{86.4}{88.9}
            \nextgroupplot[title={S2: Abrupt Swap}]
                \paretodots{ehe_gsm.csv}
                \paretocoordinatelabels[yshift=-2pt,xshift=-2pt]{59.6}{90.3}{94.4}
            \nextgroupplot[title={S3: Incremental}]
                \paretodots{incremental_easy_first.csv}
                \paretocoordinatelabels{58.1}{86.2}{90.0}
        \end{groupplot}

        \node[rotate=90, anchor=south, font=\small]
            at ([xshift=-1.35em]group c1r1.west)
            {System Accuracy (\%)};
        \coordinate (paretoxmid) at ($(group c1r1.west)!0.5!(group c3r1.east)$);
        \node[anchor=north, font=\small]
            at ([yshift=-1.2em]paretoxmid |- group c1r1.south)
            {Teacher Call (\%) $\downarrow$};
        \node[anchor=south east, inner sep=2pt, fill=white, draw=black,
              line width=0.25pt]
            at ([xshift=-1pt,yshift=1pt]group c1r1.south east) {\paretoLegendInside};
    \end{tikzpicture}

    \caption{Performance--autonomy trade-off across the runs. S2 and S3 refer to the easy--hard--easy and easy-first variants of their respective families. \aautoref{sec:main_combined_appendix} shows the remaining data streams. Points marked with coordinates are discussed in \autoref{sec:results}. `T. Only' means always using the \bigLM. \aautoref{sec:main_combined_appendix} reports the small-model-only accuracies, which are much worse than the cascades'. As teacher calls approach 100\%, cascades converge to the teacher-only method with no autonomy.}
    \label{fig:pareto_accuracy}
\end{figure}

\makeatletter
\begin{table}[t]
\centering
\small
\captionsetup{justification=raggedright,singlelinecheck=false,skip=6pt}%
\caption{Comparison of autonomy at the same performance levels.
Entries are teacher call rates in percent (lower is better).
Each column represents runs with nearly the same \systemAgr rate (thus the same accuracy). 95, 90, and 80 denote agreement rates near 95\%, 90\%, and 80\%, respectively.
For these matched-performance comparisons, we ran additional experiments with different seeds that control factors such as data shuffling and LoRA initialization (\aautoref{sec:training_config}).
Each teacher call rate reported is the mean of four runs with different seeds, and the subscripts are standard deviations.
Tables~\ref{tab:main_combined_s1}, \ref{tab:main_combined_s2}, and~\ref{tab:main_combined_s3} in \aautoref{sec:main_combined_appendix} report the exact agreement rates and accuracies.
The baseline runs used for comparison have accuracies equal to or slightly worse than our method's, so the observed teacher call savings in this table do not come at the cost of accuracy.}%
\label{tab:main_combined}%
\label{tab:no_train_comparison}%
\label{tab:main_combined_performance_levels}%
\setlength{\tabcolsep}{2.5pt}
\renewcommand{\arraystretch}{1.08}
\begin{tabular}{@{}l@{\hspace{6pt}}ccccccccc@{}}
\toprule
\bfseries Method
& \multicolumn{3}{c}{\bfseries S1: Balanced}
& \multicolumn{3}{c}{\bfseries S2: Abrupt Swap}
& \multicolumn{3}{c}{\bfseries S3: Incremental} \\
\cmidrule(lr){2-4}\cmidrule(lr){5-7}\cmidrule(l){8-10}
\mbox{\bfseries Agree Rate ($\approx$)}
& \textbf{95} & \textbf{90} & \textbf{80}
& \textbf{95} & \textbf{90} & \textbf{80}
& \textbf{95} & \textbf{90} & \textbf{80} \\
\midrule
\MC@maintriplerowhighlight{\textbf{Ours}}{\MC@csv@iii}
\MC@maintriplerow{\hspace*{1em}\notrain}{\MC@csv@iv}
\MC@maintriplerow{\MC@disp@ii}{\MC@csv@ii}
\MC@maintriplerow{\MC@disp@i}{\MC@csv@i}
\bottomrule
\end{tabular}%
\end{table}
\makeatother

   \section{Results}\label{sec:results}

\ourSystem provides an avenue to trade off performance and autonomy. 
We conduct multiple runs varying the trade-off hyperparameter to obtain the Pareto frontiers of the different approaches (\autoref{fig:pareto_accuracy}). 
We also compare the teacher call rates these methods achieve at the same performance levels (same \systemAgr rates and accuracies) in \autoref{tab:main_combined}.
\subsection{Overall Findings}
\autoref{fig:pareto_accuracy} shows that our method can reach the same or better accuracy at a much lower teacher call rate than the baselines: its points lie closer to the top-left corner and form a Pareto frontier that dominates the baselines. Compared with always using the \bigLM (T. Only), our method saves up to 46.3\% of teacher calls while staying within 2.5 percentage points (pp) of the \bigLM's accuracy (the annotated S1 point at 86.4\% accuracy and 53.7\% teacher calls; averaged over four seeds, our method saves 46.2\% of teacher calls with a 2.2 pp accuracy gap, \autoref{tab:main_combined_s1}). On the other hand, using the frozen small model only (S. Only in \autoref{tab:main_combined_s1} of \aautoref{sec:main_combined_appendix}) makes no teacher calls but leads to much worse accuracy (e.g., 46.7\% on S1). At high teacher call rates, all methods converge to the teacher-only performance. The comparison there has less practical relevance because the cascades behave more similarly to a teacher-only system and grant little autonomy to the small model.

Compared with the baseline without \smallLM distillation (\notrain), our full system consistently saves more teacher calls (e.g., 38.4\% vs. 50.7\% on S1 and 45.7\% vs. 56.1\% on S2 in \autoref{tab:main_combined} at the 90\% agreement level).
Our system also consistently outperforms the baselines that have different routers. The bottom rows of \autoref{tab:main_combined} present baselines with different routers but the same student model and distillation procedure.
S1 mixes tasks evenly with no distribution shifts, making it a favorable setting for the baseline routers, which are not designed for shifts. Even there, our method uses fewer teacher calls.
At the 95\% agreement level, our method uses 53.8\% teacher calls, while \mlp and Conf. use 61.0\% and 67.5\%, respectively.
This advantage also holds on the two distribution-shift streams, where our method uses 5.1--11.6 pp fewer calls than \mlp and 4.5--26.1 pp fewer than Conf.

\subsection{Effects of Student Learning}
The gain over \notrain comes from the intended mechanism: as the \smallLM improves, it matches the teacher better, achieving a higher agreement rate with the teacher.\footnote{We focus on agreement rate for in-depth analysis because the cascade system directly optimizes agreement with the teacher and never receives any accuracy information. Accuracy also depends on the \bigLM's performance and therefore does not isolate the contribution of the cascade system.} The \router recognizes this improvement and reduces teacher calls accordingly. For example, on S1: Balanced (\autoref{fig:ehe_behavior_balanced}), our full system makes significantly fewer teacher calls at the same overall agreement rate (and accuracy).

\paragraph{Learning Under Distribution Shifts}
The benefits of \smallLM learning also persist across distribution shifts. When a learned task disappears for an extended period and reappears, the \smallLM retains its improvement, and the \router recognizes the task, avoiding excessive teacher calls. \autoref{fig:ehe_behavior_s2} shows S2 (abrupt swap), where Stages 1 and 3 contain only \gsm and Stage 2 only the harder Tablebench.

In Stage 1, the \smallLM in `ours' learns quickly and achieves a higher \studentAgr rate than the \notrain baseline. The \router reduces the teacher call rate partly because it sees the task more (lower \router exploration bonus) but more importantly because the \smallLM has improved. The baseline's teacher calls also decrease after seeing more instances, but are mostly higher than ours.
Our teacher call rate rises again in the second half of Stage 1, because the \studentAgr rate drops as the system encounters \gsm queries that are harder for the \smallLM.\footnote{The \smallLM's capability does not degrade during this period: its performance on the held-out \gsm eval set remains stable (\aautoref{append:held-out eval}). The drop in \studentAgr rate therefore reflects the difficulty of these queries for the \smallLM.}
In Stage 2, both methods' teacher call rates rise when the harder Tablebench queries arrive, but ours falls more substantially than the baseline's, as our \smallLM improves on this task. Finally, when \gsm returns in Stage 3, our system's call rate drops to a level similar to that at the end of Stage 1 because the \smallLM has retained its improved performance on this task and the \router recognizes the task as something the student already handles well.
The \notrain baseline, whose \smallLM does not improve, still incurs more teacher calls in Stage 3.
\aautoref{sec:no_train_appendix} gives more statistics and results on other streams.

\input{figures/results_ehe_behavior.tex}

\subsection{Analysis of Router Behavior}\label{sec:routing_analysis}

The analysis of our router shows several advantages, including timely adaptation and less frequent teacher calling.
\aautoref{sec:router_error_analysis} provides further analysis beyond this section.

\paragraph{Timely and Smooth Adaptation}
\autoref{fig:s2_combined} compares our method with \mlp on S2 as an example. In Stage 1, our method starts at about 70\% teacher calls but quickly reduces its call rate to 25--45\% within the first few hundred instances as the \smallLM improves on \gsm (improvement visualization in \aautoref{sec:router_error_analysis}).
\mlp over-corrects: it initially calls the teacher more often than ours, then sharply reduces its calls, missing many instances where a call would have helped (very low router true positive rate\footnote{\emph{Positives} refer to instances the student and the teacher disagree on, for which calling the teacher is desirable.} for most of Stage 1) and causing a lower system agreement rate.
Both methods increase teacher calls when the harder Tablebench queries arrive in Stage 2. However, our method then reduces its call rate substantially as the \smallLM improves on the task. \mlp's call rate stays close to 100\% in Stage 2, which gives it a higher system agreement rate than ours at the cost of a much higher router false positive rate. Finally, when \gsm reappears in Stage 3, \mlp fails to recognize it as a seen task the \smallLM has learned. Its teacher call rate fluctuates instead of settling, again wasting teacher calls on instances that the \smallLM can handle (spikes in router false positive rate).
These patterns make \mlp's use of teacher calls inefficient: it makes many more calls while reaching no better overall performance than ours.

\Needspace*{13\baselineskip}
\paragraph{Making Teacher Calls Only When Needed}
\providecommand{\routerBaselineOpacity}{\paretoBaselineOpacity}

\providecommand{\routerPctX}{3pt}
\providecommand{\routerPctY}{3pt}

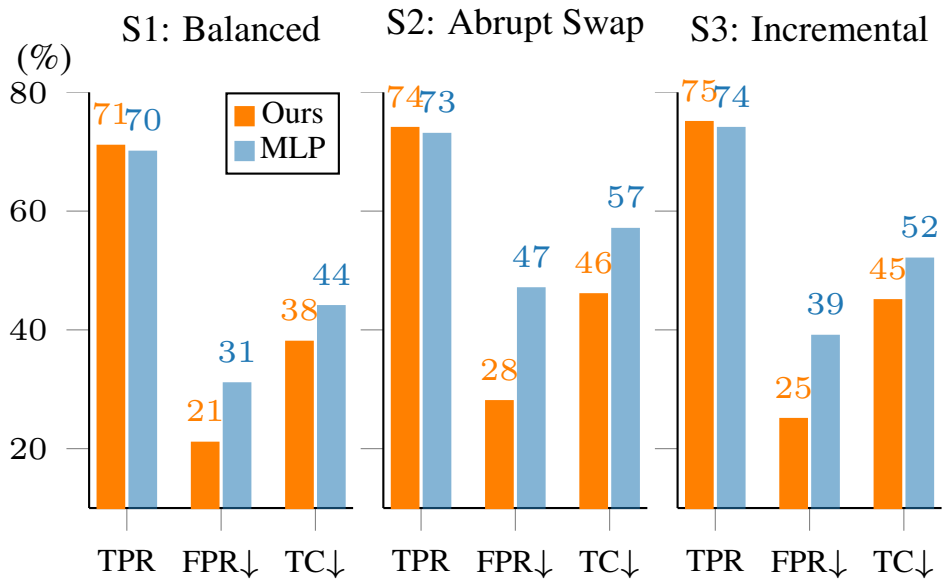
\begin{wrapfigure}[13]{r}{0.50\textwidth}
    \centering
    \vspace{-1.6\baselineskip}
    \pgfplotstableread[col sep=comma]{figures/router_histogram_d10.csv}\routerHistogramData

    \begin{tikzpicture}
        \begin{groupplot}[
            group style={group size=3 by 1, horizontal sep=0.20cm},
            width=0.125\textwidth,
            height=2.75cm,
            scale only axis,
            ybar=1.0pt,
            ymin=10,
            ymax=80,
            ytick={20,40,60,80},
            xtick={0,1,2},
            xticklabels={TPR,FPR$\downarrow$,TC$\downarrow$},
            enlarge x limits=0.20,
            axis lines*=left,
            tick align=outside,
            clip=false,
            tick label style={font=\tiny},
            label style={font=\scriptsize},
            title style={font=\scriptsize, align=center},
            nodes near coords,
            nodes near coords style={font=\tiny\bfseries, anchor=south, yshift=0.5pt},
            point meta={y},
            every node near coord/.append style={
                /pgf/number format/fixed,
                /pgf/number format/precision=0
            },
        ]

        \nextgroupplot[
            title={S1: Balanced},
            percent y={\routerPctX}{\routerPctY},
            legend style={
                at={(0.95,1.0)},
                anchor=north east,
                legend columns=1,
                row sep=-1pt,
                font=\tiny,
                draw=black,
                fill=white,
                inner xsep=1.5pt,
                inner ysep=0.5pt,
                nodes={inner sep=1pt},
                /tikz/every even column/.append style={column sep=0.10cm}
            },
            legend image code/.code={\draw[fill=#1,draw=#1] (0cm,-0.06cm) rectangle (0.12cm,0.06cm);},
        ]
            \addplot+[bar width=5.0pt, fill=\paretoColorOurs, draw=\paretoColorOurs,
                nodes near coords style={text=\paretoColorOurs}]
                table[x expr=\coordindex, y=s1_ours] {\routerHistogramData};
            \addlegendentry{Ours}
            \addplot+[bar width=5.0pt, fill=\paretoColorMLP, draw=\paretoColorMLP,
                opacity=\routerBaselineOpacity,
                nodes near coords style={text=\paretoColorMLP, opacity=1}]
                table[x expr=\coordindex, y=s1_mlp] {\routerHistogramData};
            \addlegendentry{MLP}

        \nextgroupplot[
            title={S2: Abrupt Swap},
            yticklabels=\empty,
        ]
            \addplot+[bar width=5.0pt, fill=\paretoColorOurs, draw=\paretoColorOurs,
                nodes near coords style={text=\paretoColorOurs}]
                table[x expr=\coordindex, y=s2_ours] {\routerHistogramData};
            \addplot+[bar width=5.0pt, fill=\paretoColorMLP, draw=\paretoColorMLP,
                opacity=\routerBaselineOpacity,
                nodes near coords style={text=\paretoColorMLP, opacity=1}]
                table[x expr=\coordindex, y=s2_mlp] {\routerHistogramData};

        \nextgroupplot[
            title={S3: Incremental},
            yticklabels=\empty,
        ]
            \addplot+[bar width=5.0pt, fill=\paretoColorOurs, draw=\paretoColorOurs,
                nodes near coords style={text=\paretoColorOurs}]
                table[x expr=\coordindex, y=s3_ours] {\routerHistogramData};
            \addplot+[bar width=5.0pt, fill=\paretoColorMLP, draw=\paretoColorMLP,
                opacity=\routerBaselineOpacity,
                nodes near coords style={text=\paretoColorMLP, opacity=1}]
                table[x expr=\coordindex, y=s3_mlp] {\routerHistogramData};

        \end{groupplot}
    \end{tikzpicture}

    \caption{Router metrics (mean of four seeds, \systemAgr $\approx 90\%$): true positive rate (TPR), false positive rate (FPR), and teacher call rate (TC).}
    \label{fig:router_histograms}
\end{wrapfigure}
Overall, our \router outperforms the baselines by more accurately identifying the instances that need teacher calls: it avoids calls when the two models would likely agree and makes calls when the \smallLM would likely fail to match the \bigLM.
\autoref{fig:router_histograms} compares the router true positive and false positive rates for runs that achieve the same system-level performance. Our method has a lower teacher call rate and false positive rate than \mlp on all three streams, while also attaining a higher true positive rate.
Thus, it avoids more unnecessary calls without missing more instances that need the teacher.

\FloatBarrier

   \section{Conclusion}\label{sec:conclusion}

We introduce \ourSystem, an LLM cascade in which the small model (student) improves continually by learning from the big model (teacher), and the router must also adapt online as the student's capacity expands.
Under this framework, a \bigLM call is no longer only an expense: it also supplies a training example, so the two components improve together and the \router grants the \smallLM more autonomy over time.
The deployed system therefore discovers on its own where the \smallLM suffices, and widens that region as it serves.
We make this practical with a novel combination of contextual bandit learning and self-distillation, with design choices that fit our evolving cascade setting.
We also introduce new evaluation scenarios, and use them to show that the advantages of our approach hold under distribution shifts and across multiple tasks. 
This provides an evaluation substrate for future work on self-evolving systems in general, beyond the cascade framework.
We hope our contributions will encourage future research on building local LLM deployments that sacrifice little performance and whose models continuously grow more capable and better fitted to the users they actually serve.

\subsection*{Acknowledgments}
This research used computational resources provided by the Cornell G3 AI computing cluster. Access to these resources was supported in part through the Cornell AI Initiative. 
We gratefully acknowledge use of the research computing resources of the Empire AI Consortium, Inc., with support from the State of New York, the Simons Foundation, and the Secunda Family Foundation~\citep{10.1145/3708035.3736070}.
We gratefully acknowledge use of DeltaAI at NCSA through allocation CIS260825 from the Advanced Cyberinfrastructure Coordination Ecosystem: Services \& Support (ACCESS) program, which is supported by U.S. National Science Foundation (NSF) grants \#2138259, \#2138286, \#2138307, \#2137603, and \#2138296~\citep{boerner2023access}.
This research was supported by the NSF under grant No.~2504533; a speculation grant from Survival \& Flourishing Corp; and Gemini credits grants from Google. 
Any opinions, findings and conclusions or recommendations expressed in this material are those of the author(s) and do not necessarily reflect the views of the NSF or other funders.

\subsection*{AI Use Statement}
We used Claude Code and Codex for paper copyediting, polishing the writing, formatting tables and figures, and building visual illustrations. We used Claude to identify additional related works. We used Cursor and Claude Code to implement functions from human-written specifications and to refactor manually written code. All AI-assisted work was manually reviewed, revised, and verified. We take responsibility for the final content of this work, including text, claims, or artifacts produced with the aid of generative AI.

\subsection*{Reproducibility Statement}
We describe the method in \autoref{sec:method}, the evaluation suite in \autoref{sec:evaluation}, and the experimental setup in \autoref{sec:exp_setup}. The appendix provides supplementary derivations in \aautoref{sec:proofs}, implementation and data stream details in \aautoref{sec:cascade_implementation} and \aautoref{sec:stream_details}, and experiment configurations in \aautoref{sec:training_config}.

\FloatBarrier
\bibliography{references}

\begin{thebibliography}{28}
\providecommand{\natexlab}[1]{#1}
\providecommand{\url}[1]{\texttt{#1}}
\expandafter\ifx\csname urlstyle\endcsname\relax
  \providecommand{\doi}[1]{doi: #1}\else
  \providecommand{\doi}{doi: \begingroup \urlstyle{rm}\Url}\fi

\bibitem[Belcak et~al.(2025)Belcak, Heinrich, Diao, Fu, Dong, Muralidharan, Lin, and Molchanov]{belcak2025smalllanguagemodelsfuture}
Peter Belcak, Greg Heinrich, Shizhe Diao, Yonggan Fu, Xin Dong, Saurav Muralidharan, Yingyan~Celine Lin, and Pavlo Molchanov.
\newblock Small language models are the future of agentic {AI}, 2025.
\newblock URL \url{https://arxiv.org/abs/2506.02153}.

\bibitem[Bloom et~al.(2025)Bloom, Brumberg, Fisk, Harrison, Hull, Ramasubramanian, Van~Vliet, and Wing]{10.1145/3708035.3736070}
Stacie Bloom, Joshua Brumberg, Ian Fisk, Robert Harrison, Robert Hull, Melur Ramasubramanian, Krystyn Van~Vliet, and Jeannette Wing.
\newblock {Empire AI}: A new model for provisioning {AI} and {HPC} for academic research in the public good.
\newblock In \emph{Practice and Experience in Advanced Research Computing 2025: The Power of Collaboration}, PEARC '25, New York, NY, USA, 2025. Association for Computing Machinery.
\newblock ISBN 9798400713989.
\newblock \doi{10.1145/3708035.3736070}.
\newblock URL \url{https://doi.org/10.1145/3708035.3736070}.

\bibitem[Boerner et~al.(2023)Boerner, Deems, Furlani, Knuth, and Towns]{boerner2023access}
Timothy~J. Boerner, Stephen Deems, Thomas~R. Furlani, Shelley~L. Knuth, and John Towns.
\newblock {ACCESS}: Advancing innovation: {NSF}'s advanced cyberinfrastructure coordination ecosystem: Services \& support.
\newblock In \emph{Practice and Experience in Advanced Research Computing 2023: Computing for the Common Good}, PEARC '23, New York, NY, USA, 2023. Association for Computing Machinery.
\newblock \doi{10.1145/3569951.3597559}.
\newblock URL \url{https://doi.org/10.1145/3569951.3597559}.

\bibitem[Casanueva et~al.(2020)Casanueva, Tem{\v{c}}inas, Gerz, Henderson, and Vuli{\'c}]{casanueva2020banking77}
I{\~n}igo Casanueva, Tadas Tem{\v{c}}inas, Daniela Gerz, Matthew Henderson, and Ivan Vuli{\'c}.
\newblock Efficient intent detection with dual sentence encoders.
\newblock In \emph{Proceedings of the 2nd Workshop on Natural Language Processing for Conversational AI}, pp.\  38--45, Online, July 2020. Association for Computational Linguistics.
\newblock \doi{10.18653/v1/2020.nlp4convai-1.5}.
\newblock URL \url{https://aclanthology.org/2020.nlp4convai-1.5/}.

\bibitem[Chaudhry et~al.(2019)Chaudhry, Rohrbach, Elhoseiny, Ajanthan, Dokania, Torr, and Ranzato]{chaudhry2019tinyepisodicmemoriescontinual}
Arslan Chaudhry, Marcus Rohrbach, Mohamed Elhoseiny, Thalaiyasingam Ajanthan, Puneet~K. Dokania, Philip H.~S. Torr, and Marc'Aurelio Ranzato.
\newblock On tiny episodic memories in continual learning, 2019.
\newblock URL \url{https://arxiv.org/abs/1902.10486}.

\bibitem[Chen et~al.(2024)Chen, Zaharia, and Zou]{chen2023frugalgpt}
Lingjiao Chen, Matei Zaharia, and James Zou.
\newblock {FrugalGPT}: How to use large language models while reducing cost and improving performance.
\newblock \emph{Transactions on Machine Learning Research}, 2024.
\newblock URL \url{https://openreview.net/forum?id=cSimKw5p6R}.

\bibitem[Chong et~al.(2025)Chong, Hou, Yao, and Talebi]{Chong_2025}
Chun~Jie Chong, Chenxi Hou, Zhihao Yao, and Seyed Mohammadjavad~Seyed Talebi.
\newblock Casper: Prompt sanitization for protecting user privacy in web-based large language models.
\newblock In \emph{2025 IEEE 12th International Conference on Cyber Security and Cloud Computing (CSCloud)}, pp.\  122–133. IEEE, November 2025.
\newblock \doi{10.1109/cscloud66326.2025.00027}.
\newblock URL \url{http://dx.doi.org/10.1109/CSCloud66326.2025.00027}.

\bibitem[Feng et~al.(2024)Feng, Shen, Wang, Zhuang, Tang, Zhang, and Ding]{feng2024sciknoweval}
Kehua Feng, Xinyi Shen, Weijie Wang, Xiang Zhuang, Yuqi Tang, Qiang Zhang, and Keyan Ding.
\newblock {SciKnowEval}: Evaluating multi-level scientific knowledge of large language models, 2024.
\newblock URL \url{https://arxiv.org/abs/2406.09098}.

\bibitem[Hovy et~al.(2001)Hovy, Gerber, Hermjakob, Lin, and Ravichandran]{hovy2001trec}
Eduard Hovy, Laurie Gerber, Ulf Hermjakob, Chin-Yew Lin, and Deepak Ravichandran.
\newblock Toward semantics-based answer pinpointing.
\newblock In \emph{Proceedings of the First International Conference on Human Language Technology Research}, 2001.
\newblock URL \url{https://aclanthology.org/H01-1069/}.

\bibitem[Huang et~al.(2024)Huang, Cui, Wang, Yang, Liao, Song, Yao, and Su]{huang2024selfsynthesizedrehearsal}
Jianheng Huang, Leyang Cui, Ante Wang, Chengyi Yang, Xinting Liao, Linfeng Song, Junfeng Yao, and Jinsong Su.
\newblock Mitigating catastrophic forgetting in large language models with self-synthesized rehearsal.
\newblock In \emph{Proceedings of the 62nd Annual Meeting of the Association for Computational Linguistics (Volume 1: Long Papers)}, pp.\  1416--1428. Association for Computational Linguistics, 2024.
\newblock \doi{10.18653/v1/2024.acl-long.77}.
\newblock URL \url{https://aclanthology.org/2024.acl-long.77/}.

\bibitem[Jung et~al.(2025)Jung, Brahman, and Choi]{jung2024trustescalatellmjudges}
Jaehun Jung, Faeze Brahman, and Yejin Choi.
\newblock Trust or escalate: {LLM} judges with provable guarantees for human agreement.
\newblock In \emph{The Thirteenth International Conference on Learning Representations}, 2025.
\newblock URL \url{https://proceedings.iclr.cc/paper_files/paper/2025/hash/08dabd5345b37fffcbe335bd578b15a0-Abstract-Conference.html}.

\bibitem[Kan et~al.(2023)Kan, Qiao, Yu, Peng, Gao, and Li]{kan2023protectinguserprivacyremote}
Zhigang Kan, Linbo Qiao, Hao Yu, Liwen Peng, Yifu Gao, and Dongsheng Li.
\newblock Protecting user privacy in remote conversational systems: A privacy-preserving framework based on text sanitization, 2023.
\newblock URL \url{https://arxiv.org/abs/2306.08223}.

\bibitem[Larson et~al.(2019)Larson, Mahendran, Peper, Clarke, Lee, Hill, Kummerfeld, Leach, Laurenzano, Tang, and Mars]{larson2019clinc150}
Stefan Larson, Anish Mahendran, Joseph~J. Peper, Christopher Clarke, Andrew Lee, Parker Hill, Jonathan~K. Kummerfeld, Kevin Leach, Michael~A. Laurenzano, Lingjia Tang, and Jason Mars.
\newblock An evaluation dataset for intent classification and out-of-scope prediction.
\newblock In \emph{Proceedings of the 2019 Conference on Empirical Methods in Natural Language Processing and the 9th International Joint Conference on Natural Language Processing (EMNLP-IJCNLP)}, pp.\  1311--1316, Hong Kong, China, November 2019. Association for Computational Linguistics.
\newblock \doi{10.18653/v1/D19-1131}.
\newblock URL \url{https://aclanthology.org/D19-1131/}.

\bibitem[Li et~al.(2010)Li, Chu, Langford, and Schapire]{Li2021contextualbanditapproach}
Lihong Li, Wei Chu, John Langford, and Robert~E. Schapire.
\newblock A contextual-bandit approach to personalized news article recommendation.
\newblock In \emph{Proceedings of the 19th International Conference on World Wide Web}, WWW '10, pp.\  661–670, New York, NY, USA, 2010. Association for Computing Machinery.
\newblock ISBN 9781605587998.
\newblock \doi{10.1145/1772690.1772758}.
\newblock URL \url{https://doi.org/10.1145/1772690.1772758}.

\bibitem[Li \& Roth(2002)Li and Roth]{li2002trec}
Xin Li and Dan Roth.
\newblock Learning question classifiers.
\newblock In \emph{{COLING} 2002: The 19th International Conference on Computational Linguistics}, 2002.
\newblock URL \url{https://aclanthology.org/C02-1150/}.

\bibitem[Lin et~al.(2025)Lin, Qu, Chen, Chen, Chen, and Huang]{lin2023pushing6gedge}
Zheng Lin, Guanqiao Qu, Qiyuan Chen, Xianhao Chen, Zhe Chen, and Kaibin Huang.
\newblock Pushing large language models to the {6G} edge: Vision, challenges, and opportunities.
\newblock \emph{IEEE Communications Magazine}, 63\penalty0 (9):\penalty0 52--59, 2025.
\newblock \doi{10.1109/MCOM.001.2400764}.
\newblock URL \url{https://ieeexplore.ieee.org/document/11152695}.

\bibitem[Mirzadeh et~al.(2025)Mirzadeh, Alizadeh, Shahrokhi, Tuzel, Bengio, and Farajtabar]{mirzadeh2024gsmsymbolic}
Seyed~Iman Mirzadeh, Keivan Alizadeh, Hooman Shahrokhi, Oncel Tuzel, Samy Bengio, and Mehrdad Farajtabar.
\newblock {GSM-Symbolic}: Understanding the limitations of mathematical reasoning in large language models.
\newblock In \emph{The Thirteenth International Conference on Learning Representations}, 2025.
\newblock URL \url{https://openreview.net/forum?id=AjXkRZIvjB}.

\bibitem[Nie et~al.(2024)Nie, Ding, Hu, Jermaine, and Chaudhuri]{nie2024onlinecascadelearningefficient}
Lunyiu Nie, Zhimin Ding, Erdong Hu, Christopher Jermaine, and Swarat Chaudhuri.
\newblock Online cascade learning for efficient inference over streams.
\newblock In \emph{Proceedings of the 41st International Conference on Machine Learning}, volume 235 of \emph{Proceedings of Machine Learning Research}, pp.\  38071--38090. PMLR, 2024.
\newblock URL \url{https://proceedings.mlr.press/v235/nie24a.html}.

\bibitem[Riemer et~al.(2019)Riemer, Cases, Ajemian, Liu, Rish, Tu, and Tesauro]{riemer2019learninglearnforgettingmaximizing}
Matthew Riemer, Ignacio Cases, Robert Ajemian, Miao Liu, Irina Rish, Yuhai Tu, and Gerald Tesauro.
\newblock Learning to learn without forgetting by maximizing transfer and minimizing interference.
\newblock In \emph{International Conference on Learning Representations}, 2019.
\newblock URL \url{https://openreview.net/forum?id=B1gTShAct7}.

\bibitem[Shenfeld et~al.(2026)Shenfeld, Damani, Hübotter, and Agrawal]{shenfeld2026selfdistillationenablescontinuallearning}
Idan Shenfeld, Mehul Damani, Jonas Hübotter, and Pulkit Agrawal.
\newblock Self-distillation enables continual learning, 2026.
\newblock URL \url{https://arxiv.org/abs/2601.19897}.

\bibitem[Tang et~al.(2024)Tang, Laban, and Durrett]{tang2024minicheck}
Liyan Tang, Philippe Laban, and Greg Durrett.
\newblock {M}ini{C}heck: Efficient fact-checking of {LLM}s on grounding documents.
\newblock In \emph{Proceedings of the 2024 Conference on Empirical Methods in Natural Language Processing}, pp.\  8818--8847, Miami, Florida, USA, November 2024. Association for Computational Linguistics.
\newblock \doi{10.18653/v1/2024.emnlp-main.499}.
\newblock URL \url{https://aclanthology.org/2024.emnlp-main.499/}.

\bibitem[Wang et~al.(2026)Wang, Bie, Li, Zhou, Shao, Wang, Liu, Wu, May, Yanamandra, Zhang, Dao, Liang, Athiwaratkun, Song, Xu, and Wu]{wang2026rlmeetsadaptivespeculative}
Junxiong Wang, Fengxiang Bie, Jisen Li, Zhongzhu Zhou, Zelei Shao, Yubo Wang, Yinghui Liu, Qingyang Wu, Avner May, Sri Yanamandra, Ce~Zhang, Tri Dao, Percy Liang, Ben Athiwaratkun, Shuaiwen~Leon Song, Chenfeng Xu, and Xiaoxia Wu.
\newblock When {RL} meets adaptive speculative training: A unified training-serving system, 2026.
\newblock URL \url{https://arxiv.org/abs/2602.06932}.

\bibitem[Wang et~al.(2024)Wang, Yang, Huang, Yang, Majumder, and Wei]{wang-etal-2024-improving-text}
Liang Wang, Nan Yang, Xiaolong Huang, Linjun Yang, Rangan Majumder, and Furu Wei.
\newblock Improving text embeddings with large language models.
\newblock In Lun-Wei Ku, Andre Martins, and Vivek Srikumar (eds.), \emph{Proceedings of the 62nd Annual Meeting of the Association for Computational Linguistics (Volume 1: Long Papers)}, pp.\  11897--11916, Bangkok, Thailand, August 2024. Association for Computational Linguistics.
\newblock \doi{10.18653/v1/2024.acl-long.642}.
\newblock URL \url{https://aclanthology.org/2024.acl-long.642/}.

\bibitem[Wei et~al.(2025)Wei, Yang, Chen, Zhao, Dernoncourt, Rossi, and Eldardiry]{wei2025learningroutellmsbandit}
Wang Wei, Tiankai Yang, Hongjie Chen, Yue Zhao, Franck Dernoncourt, Ryan~A. Rossi, and Hoda Eldardiry.
\newblock Learning to route {LLMs} from bandit feedback: One policy, many trade-offs, 2025.
\newblock URL \url{https://arxiv.org/abs/2510.07429}.

\bibitem[Wu et~al.(2025)Wu, Yang, Chai, Zhang, Liu, Du, Liang, Shu, Cheng, Sun, Li, Li, and Niu]{wu2025tablebench}
Xianjie Wu, Jian Yang, Linzheng Chai, Ge~Zhang, Jiaheng Liu, Xeron Du, Di~Liang, Daixin Shu, Xianfu Cheng, Tianzhen Sun, Tongliang Li, Zhoujun Li, and Guanglin Niu.
\newblock {TableBench}: A comprehensive and complex benchmark for table question answering.
\newblock In \emph{Proceedings of the AAAI Conference on Artificial Intelligence}, volume~39, pp.\  25497--25506. Association for the Advancement of Artificial Intelligence, 2025.
\newblock \doi{10.1609/aaai.v39i24.34739}.
\newblock URL \url{https://doi.org/10.1609/aaai.v39i24.34739}.

\bibitem[Wu et~al.(2026)Wu, Wu, Tao, Li, and Sarwate]{wu2026deferrallearningonlineincontext}
Yu~Wu, Shuo Wu, Ye~Tao, Yansong Li, and Anand~D. Sarwate.
\newblock From deferral to learning: Online in-context knowledge distillation for {LLM} cascades, 2026.
\newblock URL \url{https://arxiv.org/abs/2509.22984}.

\bibitem[Yang et~al.(2024)Yang, Pang, Feng, Wang, Chen, Zhu, and Liu]{yang2024selfdistillationbridges}
Zhaorui Yang, Tianyu Pang, Haozhe Feng, Han Wang, Wei Chen, Minfeng Zhu, and Qian Liu.
\newblock Self-distillation bridges distribution gap in language model fine-tuning.
\newblock In \emph{Proceedings of the 62nd Annual Meeting of the Association for Computational Linguistics (Volume 1: Long Papers)}, pp.\  1028--1043. Association for Computational Linguistics, 2024.
\newblock \doi{10.18653/v1/2024.acl-long.58}.
\newblock URL \url{https://aclanthology.org/2024.acl-long.58/}.

\bibitem[Zhang et~al.(2026)Zhang, Wang, Peng, Go, and Liu]{zhang2025privacypreservedcascade}
Kai Zhang, Congchao Wang, Liqian Peng, Alec Go, and Xiaozhong Liu.
\newblock Privacy-preserved {LLM} cascade via {CoT}-enhanced policy learning.
\newblock In \emph{Proceedings of the Nineteenth ACM International Conference on Web Search and Data Mining}, pp.\  955--964, 2026.
\newblock \doi{10.1145/3773966.3777920}.
\newblock URL \url{https://doi.org/10.1145/3773966.3777920}.

\end{thebibliography}
\bibliographystyle{iclr2027_conference}

\appendix
\section{Additional Discussions}
\subsection{Exploration Bonus for \NoCallBig}\label{sec:exploration_bonus}
Our routing algorithm assigns an exploration bonus of $0$ to \NoCallBig (\autoref{alg:linucb-cascade}).
Standard LinUCB, on the other hand, has the bonus active on both arms and controls them with the same weight $\alpha$. This configuration makes LinUCB over-select \NoCallBig in our setting.
Note that \NoCallBig carries a constant reward, so observing it never changes the \router's estimate of that arm. Yet its exploration bonus still inflates its UCB, driving the \router to select it more often than the expected reward would suggest, making useless explorations.
The obvious remedy, lowering $\alpha$ to suppress that useless exploration, would also suppress the useful exploration on \CallBig. When the system encounters new query types and thus has high uncertainty about them, it should pick the \bigLM arm more often. Lowering $\alpha$ reduces this exploration, thus hurting the \router's adaptation to new query types.
More generally, $\alpha$ does not offer a good control of the useful exploration. Raising $\alpha$ drives the exploration of both arms more with the effects canceling out, so we cannot adjust $\alpha$ to control how much useful exploration happens.
Assigning \NoCallBig no exploration bonus fixes this.
It makes $\alpha$ monotonically control the useful exploration: a larger $\alpha$ always means more exploration on \CallBig, and the effect is most pronounced when uncertainty is high (because the exploration bonus is $\alpha u_{t}$).

\autoref{fig:alpha_control} sweeps $\alpha$ on the TREC task we used for development~\citep{li2002trec,hovy2001trec} (not part of our evaluation streams). It presents the \bigLM call rate over the stream's first 100 instances, where the \router's estimates are still uncertain and exploration matters most.
We repeat the sweep under both formulations at nine values of the trade-off hyperparameter $\tau$. $\tau$ sets the overall performance--autonomy preference (\autoref{sec:method}). It should not be used to control exploration, because it governs the trade-off beyond exploration. Lowering $\tau$ to induce more calls would over-call the \bigLM throughout, even after the \router becomes confident about the \smallLM's correctness.

\autoref{fig:alpha_control} shows that under standard LinUCB, the call rate is flat or non-monotone in $\alpha$ at each $\tau$, so $\alpha$ does not control the exploration we care about.
With our routing rule, the same sweep gives a call rate that rises with $\alpha$ at every $\tau$ and saturates once $\alpha$ is large enough that the \router always calls the \bigLM.
Empirically, this monotonicity makes a reasonable $\alpha$ easy to find by search, and our routing rule improves system performance.

\providecommand{\acPanelOurs}{Our router}
\providecommand{\acPanelStd}{Standard LinUCB}
\providecommand{\acXLabel}{Exploration weight $\alpha$}
\providecommand{\acYLabel}{Teacher Call}

\providecommand{\acPctX}{3pt}
\providecommand{\acPctY}{3pt}

\definecolor{acTauA}{HTML}{1B3B99}
\definecolor{acTauB}{HTML}{2E86C1}
\definecolor{acTauC}{HTML}{17A398}
\definecolor{acTauD}{HTML}{3FA34D}
\definecolor{acTauE}{HTML}{8AB017}
\definecolor{acTauF}{HTML}{D9A404}
\definecolor{acTauG}{HTML}{E2711D}
\definecolor{acTauH}{HTML}{CC2936}
\definecolor{acTauI}{HTML}{8E44AD}

\providecommand{\acLineWidth}{0.9pt}
\providecommand{\acMarkSize}{1.1pt}
\providecommand{\acPanelWidth}{5.3cm}
\providecommand{\acPanelHeight}{3.5cm}
\providecommand{\acHSep}{1.0cm}

\begin{figure}[!t]
    \centering
    \pgfplotstableread[col sep=comma]{figures/alpha_tau_modified.csv}\acOurs
    \pgfplotstableread[col sep=comma]{figures/alpha_tau_standard.csv}\acStd

    \newcommand{\acSeries}[1]{%
        \addplot[solid, mark=*, mark size=\acMarkSize, line width=\acLineWidth,
                  color=acTauA] table[x=alpha, y=tau01] {#1};
        \addplot[solid, mark=*, mark size=\acMarkSize, line width=\acLineWidth,
                  color=acTauB] table[x=alpha, y=tau02] {#1};
        \addplot[solid, mark=*, mark size=\acMarkSize, line width=\acLineWidth,
                  color=acTauC] table[x=alpha, y=tau03] {#1};
        \addplot[solid, mark=*, mark size=\acMarkSize, line width=\acLineWidth,
                  color=acTauD] table[x=alpha, y=tau04] {#1};
        \addplot[solid, mark=*, mark size=\acMarkSize, line width=\acLineWidth,
                  color=acTauE] table[x=alpha, y=tau05] {#1};
        \addplot[solid, mark=*, mark size=\acMarkSize, line width=\acLineWidth,
                  color=acTauF] table[x=alpha, y=tau06] {#1};
        \addplot[solid, mark=*, mark size=\acMarkSize, line width=\acLineWidth,
                  color=acTauG] table[x=alpha, y=tau07] {#1};
        \addplot[solid, mark=*, mark size=\acMarkSize, line width=\acLineWidth,
                  color=acTauH] table[x=alpha, y=tau08] {#1};
        \addplot[solid, mark=*, mark size=\acMarkSize, line width=\acLineWidth,
                  color=acTauI] table[x=alpha, y=tau09] {#1};
    }

    \begin{tikzpicture}
        \begin{groupplot}[
            group style={
                group size=2 by 1,
                horizontal sep=\acHSep,
            },
            width=\acPanelWidth,
            height=\acPanelHeight,
            scale only axis,
            tick label style={font=\scriptsize},
            label style={font=\footnotesize},
            title style={font=\footnotesize, yshift=-0.4ex},
            xlabel=\acXLabel,
            xmin=0.1, xmax=2.1,
            xtick={0.5,1.0,1.5,2.0},
            xticklabels={0.5,1.0,1.5,2.0},
            minor xtick={0.25,0.75,1.25,1.75},
            ymin=0, ymax=105,
            ytick={0,20,40,60,80,100},
            scaled x ticks=false,
            scaled y ticks=false,
            tick pos=left,
        ]

        \nextgroupplot[title=\acPanelOurs, ylabel=\acYLabel, percent y={\acPctX}{\acPctY}]
            \acSeries{\acOurs}

        \nextgroupplot[title=\acPanelStd, yticklabel=\empty]
            \acSeries{\acStd}

        \end{groupplot}

        \node[anchor=north, yshift=-1.15cm]
            at ($(group c1r1.south)!0.5!(group c2r1.south)$) {%
            \begin{tikzpicture}[baseline]
                \foreach \c/\lab [count=\i from 0] in {%
                    acTauA/0.1, acTauB/0.2, acTauC/0.3, acTauD/0.4,
                    acTauE/0.5}{%
                    \draw[\c, line width=\acLineWidth]
                        (\i*2.1cm, 0) -- (\i*2.1cm + 0.42cm, 0);
                    \fill[\c] (\i*2.1cm + 0.21cm, 0) circle (\acMarkSize);
                    \node[anchor=west, font=\scriptsize]
                        at (\i*2.1cm + 0.48cm, 0) {$\tau=\lab$};
                }
                \foreach \c/\lab [count=\i from 0] in {%
                    acTauF/0.6, acTauG/0.7, acTauH/0.8, acTauI/0.9}{%
                    \draw[\c, line width=\acLineWidth]
                        (\i*2.1cm + 1.05cm, -0.34cm)
                     -- (\i*2.1cm + 1.47cm, -0.34cm);
                    \fill[\c] (\i*2.1cm + 1.26cm, -0.34cm) circle (\acMarkSize);
                    \node[anchor=west, font=\scriptsize]
                        at (\i*2.1cm + 1.53cm, -0.34cm) {$\tau=\lab$};
                }
            \end{tikzpicture}%
        };
    \end{tikzpicture}

    \caption{Teacher call rate as the exploration weight $\alpha$ is swept, measured over the first 100 instances of the stream. With our routing rule (left), which assigns no exploration bonus to \NoCallBig, the call rate rises with $\alpha$ at every $\tau$. With the standard LinUCB bonus for both actions (right), the curves are flat or non-monotone. Note that because $\tau$ also shifts the expected reward and thus the tendency to pick \CallBig, we compare exploration only within the same $\tau$.}
    \label{fig:alpha_control}
\end{figure}
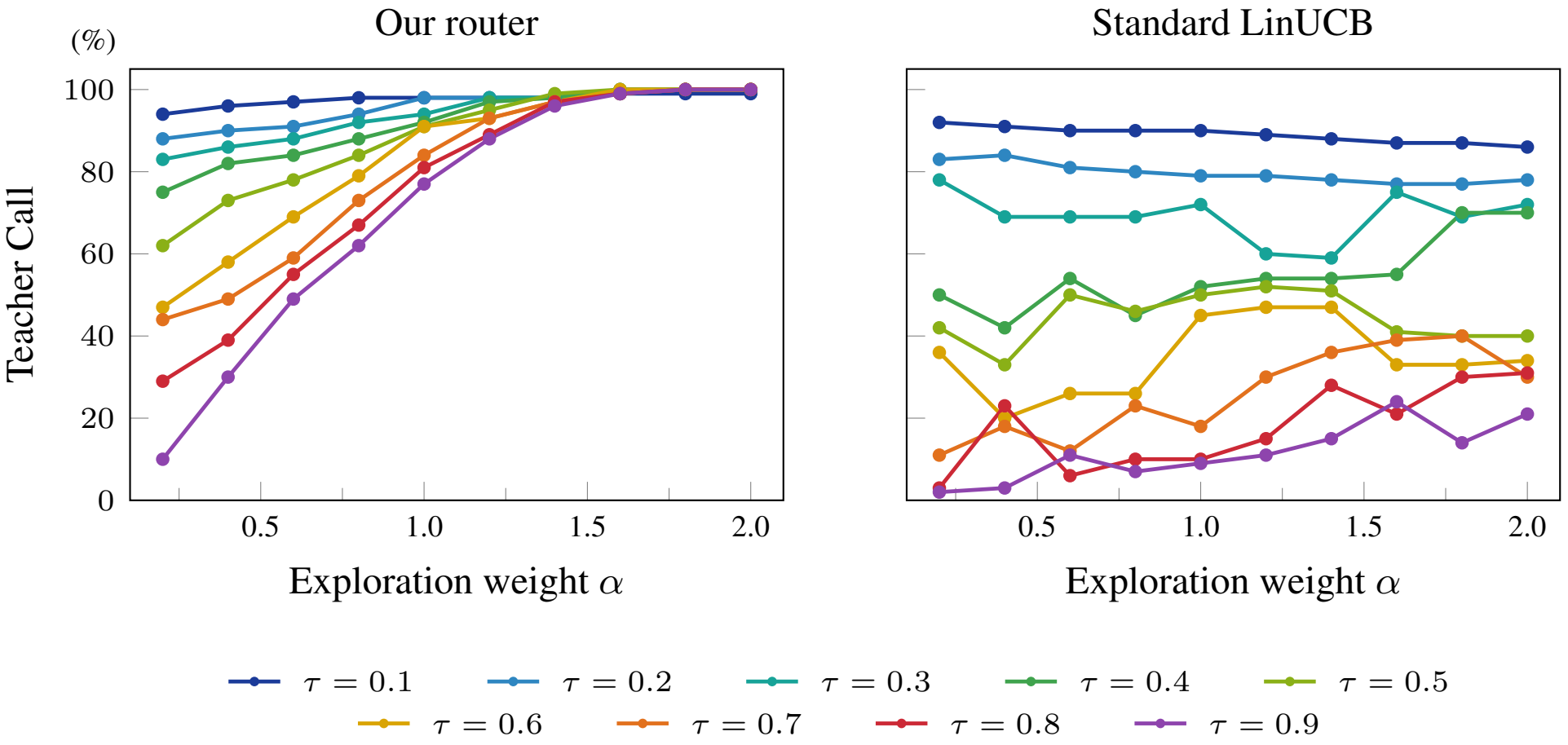

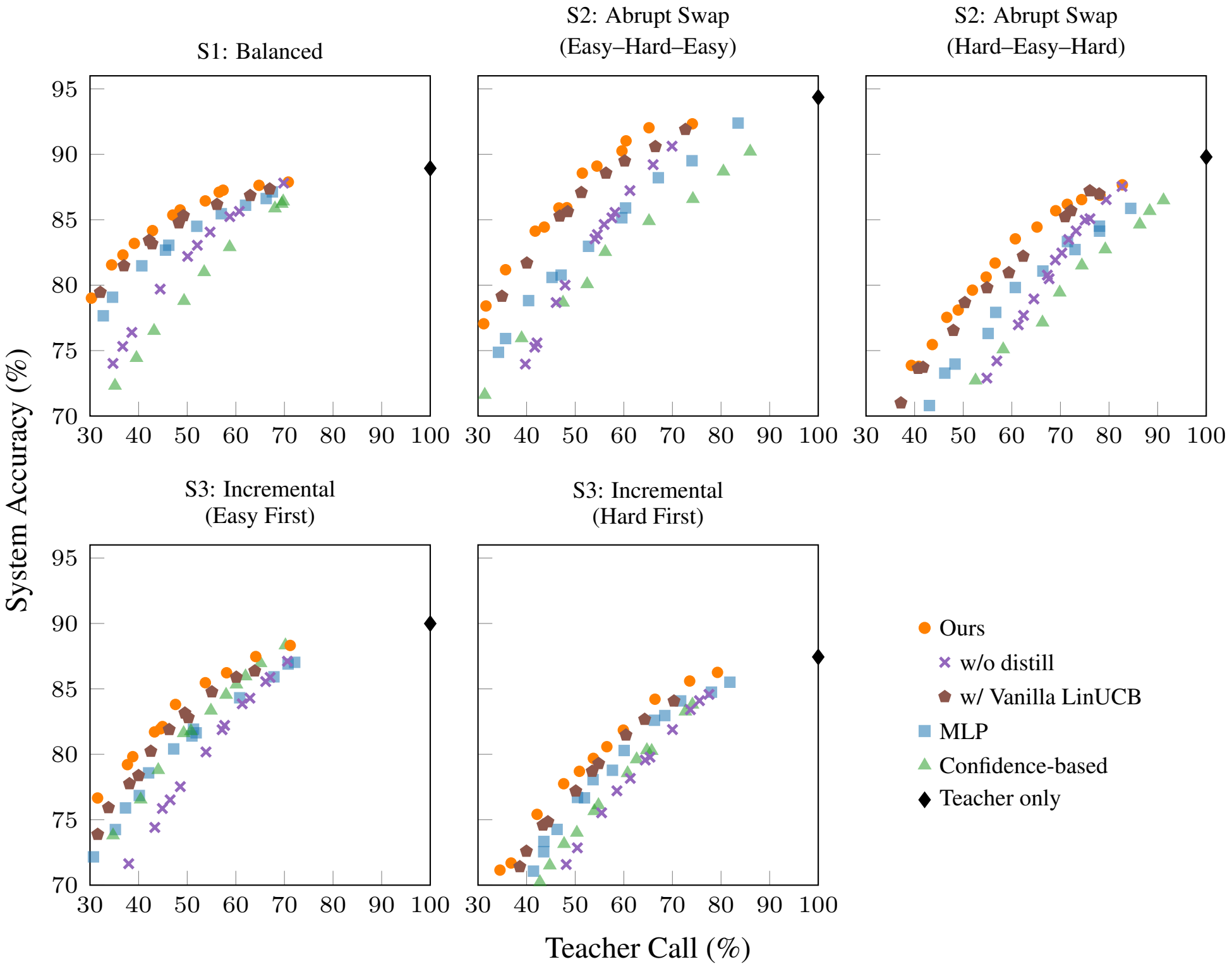
\begin{figure}[p]
    \centering
    \begin{tikzpicture}
        \begin{groupplot}[
            group style={
                group size=3 by 2,
                horizontal sep=0.50cm,
                vertical sep=1.35cm,
                yticklabels at=edge left,
            },
            width=0.255\linewidth,
            height=0.255\linewidth,
            scale only axis,
            tick align=inside,
            tick pos=left,
            tick label style={font=\scriptsize},
            label style={font=\scriptsize},
            title style={font=\scriptsize, align=center, yshift=-1ex},
            scaled x ticks=false, scaled y ticks=false,
            xmin=30, xmax=100,
            ymin=70, ymax=96,
            xtick={30,40,50,60,70,80,90,100},
            ytick={70,75,80,85,90,95},
        ]
            \nextgroupplot[title={S1: Balanced}]
                \paretoablationdots{balanced.csv}
            \nextgroupplot[title={\shortstack{S2: Abrupt Swap\\(Easy--Hard--Easy)}}]
                \paretoablationdots{ehe_gsm.csv}
            \nextgroupplot[title={\shortstack{S2: Abrupt Swap\\(Hard--Easy--Hard)}}]
                \paretoablationdots{heh_gsm.csv}
            \nextgroupplot[title={\shortstack{S3: Incremental\\(Easy First)}}]
                \paretoablationdots{incremental_easy_first.csv}
            \nextgroupplot[title={\shortstack{S3: Incremental\\(Hard First)}}]
                \paretoablationdots{incremental_hard_first.csv}
            \nextgroupplot[group/empty plot, ymin=0, ymax=1]
        \end{groupplot}

        \node[rotate=90, anchor=south, font=\small]
            at ([xshift=-1.35em]$(group c1r1.north west)!0.5!(group c1r2.south west)$)
            {System Accuracy (\%)};
        \coordinate (paretoxmidlineablation) at ($(group c1r1.west)!0.5!(group c3r1.east)$);
        \node[anchor=north, font=\small]
            at ([yshift=-1.2em]paretoxmidlineablation |- group c1r2.south)
            {Teacher Call (\%)};
        \node[anchor=center, inner sep=0pt]
            at (group c3r2.center) {\paretoAblationLegend};
    \end{tikzpicture}

    \caption{Ablation of the \NoCallBig exploration bonus across all five data streams. \vanillaLinUCB retains our reward but uses the standard LinUCB exploration bonus for \NoCallBig. Higher accuracy and fewer teacher calls are better, so the preferred frontier is towards the top-left corner.}
    \label{fig:pareto_line2_ablation}
\end{figure}

\paragraph{Results on Evaluation Data Streams}
\autoref{fig:pareto_line2_ablation} compares our method with `\vanillaLinUCB', which retains our reward but uses the standard LinUCB exploration bonus for \NoCallBig. Results from the other methods are shown for reference.
As the figure shows, zeroing out the exploration bonus of \NoCallBig achieves a slightly better Pareto frontier in most of the evaluation streams, and when it does not, the difference between the methods is small.
At the same performance levels, our method uses fewer teacher calls than \vanillaLinUCB in most settings and comparable teacher calls in the rest (\autoref{tab:vanilla_linucb_matched}).

\input{tables/vanilla_linucb_matched}

\section{Supplementary Derivations}\label{sec:proofs}
\subsection{Reward Formulation}\label{sec:reward_formulation_details}
Let $R_{+}$ denote the reward for calling the teacher when the student and teacher disagree, and let $R_{-}$ denote the reward when they agree.

\paragraph{Reward for \NoCallBig}
Calling the \bigLM to override the student when the student disagrees with the \bigLM should always earn a higher reward than choosing \NoCallBig.
This property is necessary for building a cascade system.
When the \router chooses \NoCallBig, the \bigLM output and thus the agreement label are unobserved.
The reward cannot distinguish a \NoCallBig action when the \smallLM agrees with the \bigLM from one when they disagree, so we must assign every \NoCallBig action the same constant reward $R_{0}$.
If $R_{+}<R_{0}$ and $R_{-}<R_{0}$, both possible rewards for \CallBig are lower than the reward for \NoCallBig, biasing the \router to always choose \NoCallBig, making the system useless.
To reward useful calls without encouraging unnecessary ones, we therefore require $R_{+}>R_{0}>R_{-}$.
Our construction sets $R_{0}=0$, $R_{-}=-1$, and $R_{+}=(1-\tau)/\tau>0$ for every $\tau\in(0,1)$, satisfying this requirement.

\paragraph{Reward Scaling}
Multiplying $R_{+}$ and $R_{-}$ by the same $c>0$ scales every observed reward by $c$.
This effect can be absorbed into the exploration weight by setting $\widetilde{\alpha}=c\alpha$, leaving every routing decision unchanged.
Consider two runs with the same initialization and input stream.
At timestep $t$, the first uses reward $r_t$ and exploration weight $\alpha$.
The second uses $\widetilde{r}_t=cr_t$ and $\widetilde{\alpha}=c\alpha$.
Suppose the two runs have made the same routing decisions before timestep $t$.
These decisions produce the same teacher calls and \smallLM updates, so the runs observe the same context vector at timestep $t$ and have updated $\mathbf{A}_t$ with the same past context vectors.
Hence, $\widetilde{\mathbf{A}}_t=\mathbf{A}_t$.
The \CallBig parameter estimate is a linear combination of all rewards previously observed for that arm: $\hat{\boldsymbol{\theta}}_t=\mathbf{A}_t^{-1}\mathbf{b}_t$, where $\mathbf{b}_t=\sum_{s<t:a_s=\CallBig}r_s\mathbf{x}_s$.
Therefore, $\widetilde{\mathbf{b}}_t=c\mathbf{b}_t$, $\widetilde{\hat{\boldsymbol{\theta}}}_t=c\hat{\boldsymbol{\theta}}_t$, and the uncertainty $u_{t,\CallBig}$ is unchanged.
It follows that
\begin{align}
    \widetilde{\operatorname{UCB}}_{t,\CallBig}
    &= \widetilde{\hat{r}}_{t,\CallBig}+\widetilde{\alpha}u_{t,\CallBig} \nonumber \\
    &= c\hat{r}_{t,\CallBig}+c\alpha u_{t,\CallBig}
     = c\operatorname{UCB}_{t,\CallBig}.
\end{align}
The UCB of \NoCallBig remains $0$ in both runs.
Because $c>0$, the two runs choose the same arm at timestep $t$.
The two runs start from the same state, so, by induction, they make the same routing decision at every timestep.
These decisions produce the same teacher calls and \smallLM updates, leaving the full system trajectory unchanged.
Thus, as long as $\alpha$ is tuned, scaling $R_{+}$ and $R_{-}$ by the same factor has no effect and only the ratio $R_{+}/|R_{-}|$ matters.

\subsection{Asymptotic Interpretation of $\tau$}\label{append:tau_interpretation}
At convergence, we assume that the \router has seen similar queries enough times that the uncertainty is low and the reward estimator recovers the true expected reward.

Let $p(\mathbf{x})$ denote the probability that the \smallLM and the \bigLM disagree on a query with context vector $\mathbf{x}$, and let $\mathbb{E}[r \mid a, \mathbf{x}]$ denote the expected reward of arm $a$ under that context, where $r$ is the reward defined in \autoref{alg:linucb-cascade}.
For \CallBig,

\begin{align}
    \mathbb{E}[r \mid \CallBig, \mathbf{x}]
    &= p(\mathbf{x})\, R_{+} + \big(1 - p(\mathbf{x})\big)\, R_{-} \nonumber \\
    &= p(\mathbf{x}) \cdot \frac{1-\tau}{\tau} - \big(1 - p(\mathbf{x})\big) \nonumber \\
    &= \frac{p(\mathbf{x})(1-\tau)}{\tau} - 1 + p(\mathbf{x}) \nonumber \\
    &= \frac{p(\mathbf{x})(1-\tau) + p(\mathbf{x})\,\tau}{\tau} - 1 \nonumber \\
    &= \frac{p(\mathbf{x})}{\tau} - 1.
\end{align}
Since \NoCallBig carries a constant reward of $0$, the \router chooses \NoCallBig if and only if
\begin{align}
    \mathbb{E}[r \mid \CallBig, \mathbf{x}] &\leq \mathbb{E}[r \mid \NoCallBig, \mathbf{x}] = 0 \nonumber \\
    &\iff \frac{p(\mathbf{x})}{\tau} - 1 \leq 0 \nonumber \\
    &\iff p(\mathbf{x}) \leq \tau .
\end{align}

Thus, whenever the \router chooses \NoCallBig, the conditional probability that the system disagrees with the \bigLM is $p(\mathbf{x})$, which is at most $\tau$.
Consequently, $\tau$ is also an upper bound on the overall probability $q(\mathbf{x})$ that the system disagrees with the \bigLM on a given query: when the \router chooses \CallBig the system agrees with the \bigLM by construction, so $q(\mathbf{x})$ is no greater than $p(\mathbf{x})$.

The derivation above also shows that $\tau$ is similar to the risk tolerance hyperparameter in the existing LLM cascade literature~\citep{jung2024trustescalatellmjudges}. We note that \citet{jung2024trustescalatellmjudges} obtain a provable guarantee for their risk tolerance hyperparameter by calibrating on a held-out set drawn from the evaluation distribution.
Our setting is more realistic and thus does not allow for such a guarantee: queries arrive in a stream with no held-out calibration set and the distribution shifts within it, so we can only say the bound above holds asymptotically, when the \router's uncertainty on a query type is low, but cannot guarantee that this condition is reached within the lengths of the data streams we tested. Therefore, this derivation is mainly to provide an interpretation, and we use empirical results to show our method's strengths (\autoref{sec:results}).

\section{Additional Cascade Results}\label{sec:additional_results}%
\label{sec:main_combined_appendix}

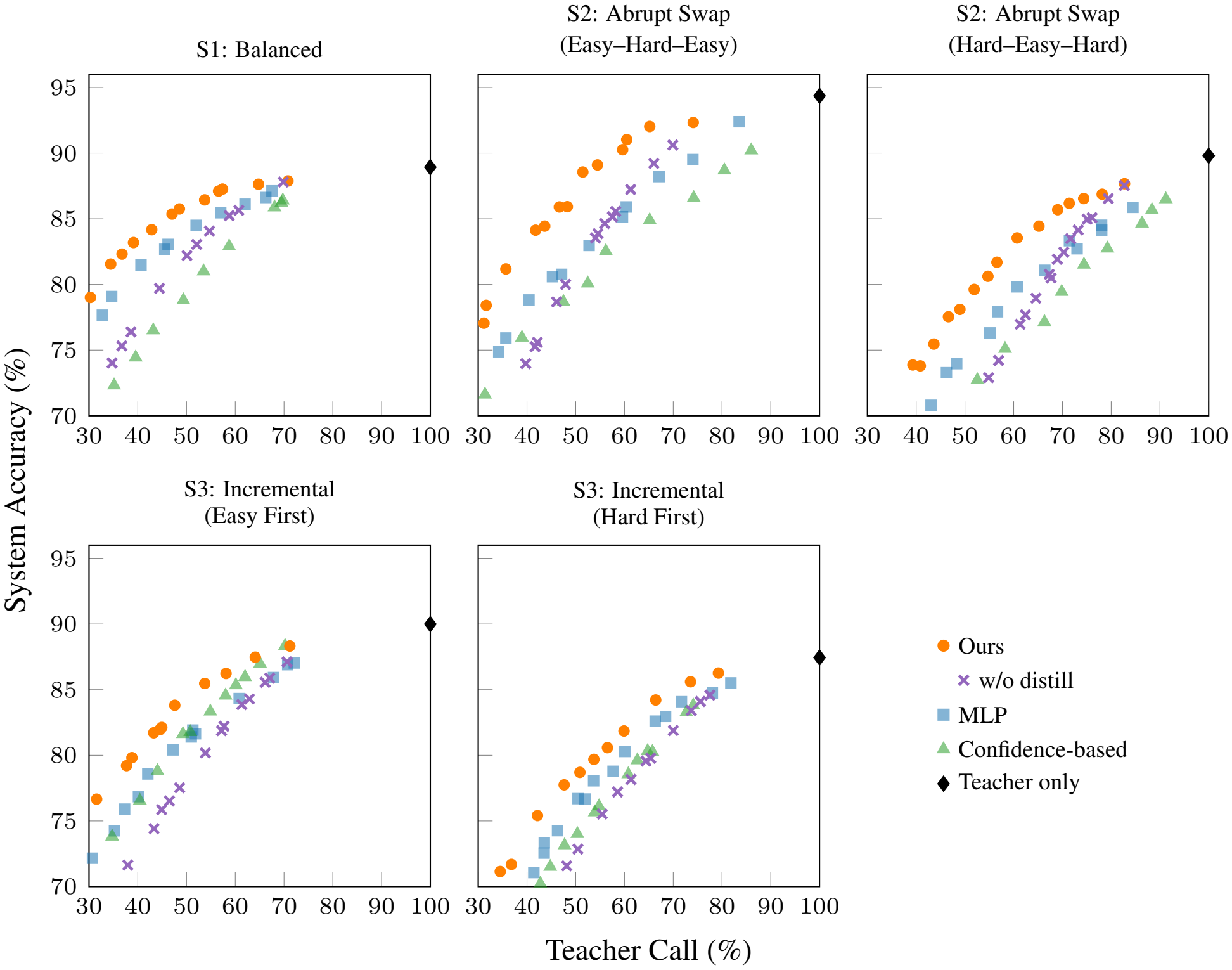
\begin{figure}[!t]
    \centering
    \begin{tikzpicture}
        \begin{groupplot}[
            group style={
                group size=3 by 2,
                horizontal sep=0.50cm,
                vertical sep=1.35cm,
                yticklabels at=edge left,
            },
            width=0.255\linewidth,
            height=0.255\linewidth,
            scale only axis,
            tick align=inside,
            tick pos=left,
            tick label style={font=\scriptsize},
            label style={font=\scriptsize},
            title style={font=\scriptsize, align=center, yshift=-1ex},
            scaled x ticks=false, scaled y ticks=false,
            xmin=30, xmax=100,
            ymin=70, ymax=96,
            xtick={30,40,50,60,70,80,90,100},
            ytick={70,75,80,85,90,95},
        ]
            \nextgroupplot[title={S1: Balanced}]
                \paretoaccuracydots{balanced.csv}
            \nextgroupplot[title={\shortstack{S2: Abrupt Swap\\(Easy--Hard--Easy)}}]
                \paretoaccuracydots{ehe_gsm.csv}
            \nextgroupplot[title={\shortstack{S2: Abrupt Swap\\(Hard--Easy--Hard)}}]
                \paretoaccuracydots{heh_gsm.csv}
            \nextgroupplot[title={\shortstack{S3: Incremental\\(Easy First)}}]
                \paretoaccuracydots{incremental_easy_first.csv}
            \nextgroupplot[title={\shortstack{S3: Incremental\\(Hard First)}}]
                \paretoaccuracydots{incremental_hard_first.csv}
            \nextgroupplot[group/empty plot, ymin=0, ymax=1]
        \end{groupplot}

        \node[rotate=90, anchor=south, font=\small]
            at ([xshift=-1.35em]$(group c1r1.north west)!0.5!(group c1r2.south west)$)
            {System Accuracy (\%)};
        \coordinate (paretoxmidappendix) at ($(group c1r1.west)!0.5!(group c3r1.east)$);
        \node[anchor=north, font=\small]
            at ([yshift=-1.2em]paretoxmidappendix |- group c1r2.south)
            {Teacher Call (\%)};
        \node[anchor=center, inner sep=0pt]
            at (group c3r2.center) {\paretoSweepLegend};
    \end{tikzpicture}

    \caption{Performance--autonomy trade-off across all five data streams. Higher accuracy and fewer teacher calls are better, so the preferred frontier is towards the top-left corner.}
    \label{fig:pareto_accuracy_all}
\end{figure}

The results in this section extend the main evaluation in two ways. \autoref{fig:pareto_accuracy_all} extends the comparison of Pareto frontiers to all five data streams. Tables~\ref{tab:main_combined_s1}, \ref{tab:main_combined_s2}, and~\ref{tab:main_combined_s3} report the exact agreement rates, accuracies, and teacher call rates for S1, S2, and S3, respectively.
For these matched-performance comparisons, we ran additional experiments with different seeds for data shuffling, LoRA initialization, and replay sampling, and report the mean and standard deviation over four seeds.

\autoref{fig:pareto_accuracy_all} and Tables~\ref{tab:main_combined_s1}, \ref{tab:main_combined_s2}, and~\ref{tab:main_combined_s3} arrive at the same conclusion as \autoref{sec:results}: at matched performance levels (same \systemAgr and accuracy), our full system consistently requires fewer teacher calls than the baselines.
The magnitude of teacher call savings varies across streams.
This is because the distribution-shift streams are designed mainly to stress-test our system under dynamic conditions, especially to probe the robustness of the \router.
We therefore allowed some data streams to have much shorter horizons (fewer instances) and/or skewed distributions weighted towards harder tasks.
These conditions can constrain the performance improvements the \smallLM achieves within the experiment's horizon, but we still see sizable margins over the baselines in all settings.

\input{tables/main_combined_table_appendix}

\FloatBarrier

\subsection{Thinking Model Results}\label{thinking_results}
\autoref{fig:pareto_qwen3} shows the results with Qwen~3 (1.7B) as the \smallLM. Because thinking-model inference requires more computational resources and time, we ran fewer runs per method while still covering a range of performance levels. Across the five streams, we observe the same trend as with the Qwen~2.5 model. Our method requires substantially fewer teacher calls than every baseline at the same or better accuracy, yielding the dominant Pareto frontier for the performance--autonomy trade-off.

\providecommand{\paretoQwenPanelWidth}{0.270\linewidth}
\providecommand{\paretoQwenHSep}{0.40cm}

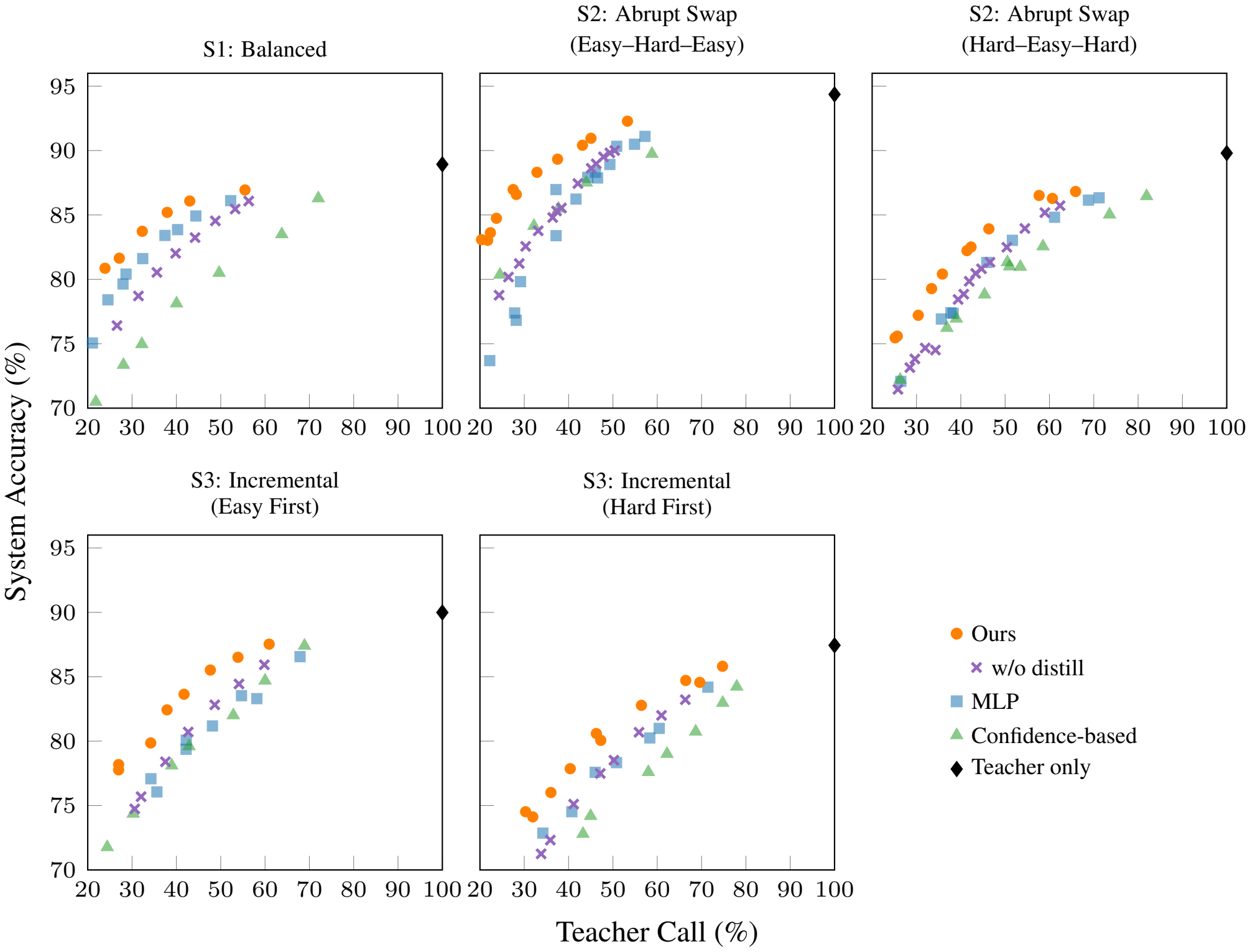
\begin{figure}[!t]
    \centering
    \begin{tikzpicture}
        \begin{groupplot}[
            group style={
                group size=3 by 2,
                horizontal sep=\paretoQwenHSep,
                vertical sep=1.35cm,
                yticklabels at=edge left,
            },
            width=\paretoQwenPanelWidth,
            height=0.255\linewidth,
            scale only axis,
            tick align=inside,
            tick pos=left,
            tick label style={font=\scriptsize},
            label style={font=\scriptsize},
            title style={font=\scriptsize, align=center, yshift=-1ex},
            scaled x ticks=false, scaled y ticks=false,
            xmin=20, xmax=100,
            ymin=70, ymax=96,
            xtick={20,30,40,50,60,70,80,90,100},
            ytick={70,75,80,85,90,95},
        ]
            \nextgroupplot[title={S1: Balanced}]
                \paretoqwenaccuracydots{balanced.csv}
            \nextgroupplot[title={\shortstack{S2: Abrupt Swap\\(Easy--Hard--Easy)}}]
                \paretoqwenaccuracydots{ehe_gsm.csv}
            \nextgroupplot[title={\shortstack{S2: Abrupt Swap\\(Hard--Easy--Hard)}}]
                \paretoqwenaccuracydots{heh_gsm.csv}
            \nextgroupplot[title={\shortstack{S3: Incremental\\(Easy First)}}]
                \paretoqwenaccuracydots{incremental_easy_first.csv}
            \nextgroupplot[title={\shortstack{S3: Incremental\\(Hard First)}}]
                \paretoqwenaccuracydots{incremental_hard_first.csv}
            \nextgroupplot[group/empty plot, ymin=0, ymax=1]
        \end{groupplot}

        \node[rotate=90, anchor=south, font=\small]
            at ([xshift=-1.35em]$(group c1r1.north west)!0.5!(group c1r2.south west)$)
            {System Accuracy (\%)};
        \coordinate (paretoxmidqwen) at ($(group c1r1.west)!0.5!(group c3r1.east)$);
        \node[anchor=north, font=\small]
            at ([yshift=-1.2em]paretoxmidqwen |- group c1r2.south)
            {Teacher Call (\%)};
        \node[anchor=center, inner sep=0pt]
            at (group c3r2.center) {\paretoSweepLegend};
    \end{tikzpicture}

    \caption{Performance--autonomy trade-off with Qwen~3 (1.7B) as the \smallLM. Higher accuracy and fewer teacher calls are better.}
    \label{fig:pareto_qwen3}
\end{figure}

\FloatBarrier

\providecommand{\asvLineWidth}{0.8pt}
\providecommand{\asvBaselineOpacity}{\paretoBaselineOpacity}
\providecommand{\asvPanelWidth}{0.205\linewidth}
\providecommand{\asvRouterPanelWidth}{0.265\linewidth}
\providecommand{\asvPanelHeight}{2.15cm}
\providecommand{\asvRowSep}{0pt}
\providecommand{\asvNoTrainStageLegendX}{2.60}

\providecommand{\asvPctX}{3pt}
\providecommand{\asvPctY}{3pt}

\pgfplotsset{
    asv axis/.style={
        width=\asvPanelWidth,
        height=\asvPanelHeight,
        scale only axis,
        unbounded coords=jump,
        tick label style={font=\scriptsize},
        title style={font=\scriptsize, align=center, yshift=-1.5ex},
        scaled x ticks=false,
        scaled y ticks=false,
        tick pos=left,
        ymin=0,
        ymax=1,
        ytick={0.2,0.4,0.6,0.8,1.0},
        yticklabels={20,40,60,80,100},
    },
}

\newcommand{\asvstageboundaries}[1]{%
    \def\asvBoundaryList{#1}%
    \def\asvNoBoundaries{-1}%
    \ifx\asvBoundaryList\asvNoBoundaries\else
        \pgfplotsinvokeforeach{#1}{%
            \draw[densely dotted, line width=0.8pt, color=black!65]
                ({axis cs:##1,0}|-{rel axis cs:0,0}) --
                ({axis cs:##1,0}|-{rel axis cs:0,1});
        }%
    \fi
}

\newcommand{\asvstagelegend}[2]{%
    \def\asvBoundaryList{#1}%
    \def\asvNoBoundaries{-1}%
    \ifx\asvBoundaryList\asvNoBoundaries\else
        \draw[densely dotted, line width=0.8pt, color=black!65]
            (#2,0) -- ++(0.30,0);
        \pgfmathsetmacro{\asvStageLegendTextX}{#2+0.34}
        \node[anchor=west, font=\tiny, inner sep=1pt]
            at (\asvStageLegendTextX,0) {Stage boundary};
    \fi
}

\newcommand{\AppendixNoTrainFigure}[8]{%
\begin{figure}[!htbp]
    \centering
    \pgfplotstableread[col sep=comma]{#1}\asvData
    \begin{tikzpicture}[baseline]
        \draw[line width=\asvLineWidth, color=\paretoColorOurs]
            (0,0) -- (0.30,0);
        \node[anchor=west, font=\tiny, inner sep=1pt] at (0.30,0) {Ours};
        \draw[line width=\asvLineWidth, color=\paretoColorNoTrain]
            (1.15,0) -- (1.45,0);
        \node[anchor=west, font=\tiny, inner sep=1pt] at (1.45,0) {\notrain};
        \asvstagelegend{#7}{\asvNoTrainStageLegendX}
    \end{tikzpicture}\par\vspace{-1pt}
    \begin{tikzpicture}
        \begin{groupplot}[
            group style={group size=4 by 1, horizontal sep=0.40cm,
                         yticklabels at=edge left},
            asv axis,
            xmin=0, xmax=#4,
            xtick={#5}, xticklabels={#6},
        ]
        \nextgroupplot[title={Teacher Call}, percent y={\asvPctX}{\asvPctY}]
            \addplot[const plot, mark=none, line width=\asvLineWidth,
                     color=\paretoColorOurs]
                table[x=x,y=ours_teacher_call_rate] {\asvData};
            \addplot[const plot, mark=none, line width=\asvLineWidth,
                     color=\paretoColorNoTrain]
                table[x=x,y=no_train_teacher_call_rate] {\asvData};
            \asvstageboundaries{#7}

        \nextgroupplot[title={\StudentAgr}]
            \addplot[const plot, mark=none, line width=\asvLineWidth,
                     color=\paretoColorOurs]
                table[x=x,y=ours_student_agreement_rate] {\asvData};
            \addplot[const plot, mark=none, line width=\asvLineWidth,
                     color=\paretoColorNoTrain]
                table[x=x,y=no_train_student_agreement_rate] {\asvData};
            \asvstageboundaries{#7}

        \nextgroupplot[title={\SystemAgr}]
            \addplot[const plot, mark=none, line width=\asvLineWidth,
                     color=\paretoColorOurs]
                table[x=x,y=ours_system_agreement_rate] {\asvData};
            \addplot[const plot, mark=none, line width=\asvLineWidth,
                     color=\paretoColorNoTrain]
                table[x=x,y=no_train_system_agreement_rate] {\asvData};
            \asvstageboundaries{#7}

        \nextgroupplot[title={System Accuracy}]
            \addplot[const plot, mark=none, line width=\asvLineWidth,
                     color=\paretoColorOurs]
                table[x=x,y=ours_system_accuracy] {\asvData};
            \addplot[const plot, mark=none, line width=\asvLineWidth,
                     color=\paretoColorNoTrain]
                table[x=x,y=no_train_system_accuracy] {\asvData};
            \asvstageboundaries{#7}
        \end{groupplot}
    \end{tikzpicture}
    \par\vspace{-1pt}{\footnotesize Time steps ($t$)}
    \if\relax\detokenize{#8}\relax
        \caption{Ours and \notrain{} on #2, using the runs selected for the
        90\% system-agreement target. Each panel reports a statistic computed
        within consecutive, disjoint intervals. The agreement rates compare the
        system output with the teacher's; system accuracy is the fraction of
        system outputs that are correct. Dotted lines mark distribution shifts
        when present.}
    \else
        \caption{#2. Reported are average statistics over consecutive
        windows of #8. Both runs achieve the same system agreement
        ($\approx 90\%$).}
    \fi
    \label{fig:appendix-notrain-#3}
\end{figure}
}

\newcommand{\AppendixRouterFigure}[8]{%
\begin{figure}[!htbp]
    \centering
    \pgfplotstableread[col sep=comma]{#1}\asvData
    \begin{tikzpicture}[baseline]
        \draw[line width=\asvLineWidth, color=\paretoColorOurs]
            (0,0) -- (0.30,0);
        \node[anchor=west, font=\tiny, inner sep=1pt] at (0.30,0) {Ours};
        \draw[line width=\asvLineWidth, color=\paretoColorMLP,
              opacity=\asvBaselineOpacity]
            (1.05,0) -- (1.35,0);
        \node[anchor=west, font=\tiny, inner sep=1pt] at (1.35,0) {\mlp};
        \draw[line width=\asvLineWidth, color=\paretoColorConf,
              opacity=\asvBaselineOpacity]
            (2.10,0) -- (2.40,0);
        \node[anchor=west, font=\tiny, inner sep=1pt] at (2.40,0)
            {Confidence};
        \asvstagelegend{#7}{3.75}
    \end{tikzpicture}\par\vspace{-1pt}
    \begin{tikzpicture}
        \begin{groupplot}[
            group style={group size=3 by 2, horizontal sep=0.52cm,
                         vertical sep=0.95cm, yticklabels at=edge left},
            asv axis,
            width=\asvRouterPanelWidth,
            xmin=0, xmax=#4,
            xtick={#5}, xticklabels={#6},
        ]
        \nextgroupplot[title={\SystemAgr}, percent y={\asvPctX}{\asvPctY}]
            \addplot[const plot, mark=none, line width=\asvLineWidth,
                     color=\paretoColorMLP, opacity=\asvBaselineOpacity]
                table[x=x,y=mlp_system_agreement_rate] {\asvData};
            \addplot[const plot, mark=none, line width=\asvLineWidth,
                     color=\paretoColorConf, opacity=\asvBaselineOpacity]
                table[x=x,y=conf_system_agreement_rate] {\asvData};
            \addplot[const plot, mark=none, line width=\asvLineWidth,
                     color=\paretoColorOurs]
                table[x=x,y=ours_system_agreement_rate] {\asvData};
            \asvstageboundaries{#7}

        \nextgroupplot[title={\StudentAgr}]
            \addplot[const plot, mark=none, line width=\asvLineWidth,
                     color=\paretoColorMLP, opacity=\asvBaselineOpacity]
                table[x=x,y=mlp_student_agreement_rate] {\asvData};
            \addplot[const plot, mark=none, line width=\asvLineWidth,
                     color=\paretoColorConf, opacity=\asvBaselineOpacity]
                table[x=x,y=conf_student_agreement_rate] {\asvData};
            \addplot[const plot, mark=none, line width=\asvLineWidth,
                     color=\paretoColorOurs]
                table[x=x,y=ours_student_agreement_rate] {\asvData};
            \asvstageboundaries{#7}

        \nextgroupplot[title={System Accuracy}]
            \addplot[const plot, mark=none, line width=\asvLineWidth,
                     color=\paretoColorMLP, opacity=\asvBaselineOpacity]
                table[x=x,y=mlp_system_accuracy] {\asvData};
            \addplot[const plot, mark=none, line width=\asvLineWidth,
                     color=\paretoColorConf, opacity=\asvBaselineOpacity]
                table[x=x,y=conf_system_accuracy] {\asvData};
            \addplot[const plot, mark=none, line width=\asvLineWidth,
                     color=\paretoColorOurs]
                table[x=x,y=ours_system_accuracy] {\asvData};
            \asvstageboundaries{#7}

        \nextgroupplot[title={Teacher Call}, percent y={\asvPctX}{\asvPctY}]
            \addplot[const plot, mark=none, line width=\asvLineWidth,
                     color=\paretoColorMLP, opacity=\asvBaselineOpacity]
                table[x=x,y=mlp_teacher_call_rate] {\asvData};
            \addplot[const plot, mark=none, line width=\asvLineWidth,
                     color=\paretoColorConf, opacity=\asvBaselineOpacity]
                table[x=x,y=conf_teacher_call_rate] {\asvData};
            \addplot[const plot, mark=none, line width=\asvLineWidth,
                     color=\paretoColorOurs]
                table[x=x,y=ours_teacher_call_rate] {\asvData};
            \asvstageboundaries{#7}

        \nextgroupplot[title={True Positive Rate}]
            \addplot[const plot, mark=none, line width=\asvLineWidth,
                     color=\paretoColorMLP, opacity=\asvBaselineOpacity]
                table[x=x,y=mlp_tpr] {\asvData};
            \addplot[const plot, mark=none, line width=\asvLineWidth,
                     color=\paretoColorConf, opacity=\asvBaselineOpacity]
                table[x=x,y=conf_tpr] {\asvData};
            \addplot[const plot, mark=none, line width=\asvLineWidth,
                     color=\paretoColorOurs]
                table[x=x,y=ours_tpr] {\asvData};
            \asvstageboundaries{#7}

        \nextgroupplot[title={False Positive Rate}]
            \addplot[const plot, mark=none, line width=\asvLineWidth,
                     color=\paretoColorMLP, opacity=\asvBaselineOpacity]
                table[x=x,y=mlp_fpr] {\asvData};
            \addplot[const plot, mark=none, line width=\asvLineWidth,
                     color=\paretoColorConf, opacity=\asvBaselineOpacity]
                table[x=x,y=conf_fpr] {\asvData};
            \addplot[const plot, mark=none, line width=\asvLineWidth,
                     color=\paretoColorOurs]
                table[x=x,y=ours_fpr] {\asvData};
            \asvstageboundaries{#7}
        \end{groupplot}
    \end{tikzpicture}
    \par\vspace{-1pt}{\footnotesize Time steps ($t$)}
    \if\relax\detokenize{#8}\relax
        \caption{Ours, \mlp, and the confidence router on #2, using the runs
        selected for the 90\% system-agreement target. Each panel reports a
        statistic computed within consecutive, disjoint intervals. The agreement
        rates compare the system output with the teacher's; system accuracy is the
        fraction of system outputs that are correct. A positive routing decision
        calls the teacher, and a call is needed when the student and teacher
        disagree. Dotted lines mark distribution shifts when present.}
    \else
        \caption{#2. Reported are average statistics over consecutive
        windows of #8.}
    \fi
    \label{fig:appendix-router-#3}
\end{figure}
}

\subsection{Effects of Student Learning on the Cascade}\label{sec:no_train_appendix}

The figures below extend the analysis in \autoref{sec:results} by comparing our system's behavior with the \notrain baseline across all five data streams (using the runs with a \systemAgr rate of about 90\% as examples). Across these streams, the teacher call rate decreases as the \smallLM's agreement with the teacher increases. This learning allows our system to reach the same overall performance as \notrain with fewer teacher calls.

\AppendixNoTrainFigure
    {figures/appendix_curves/balanced.csv}
    {S1: Balanced}{balanced}
    {16627}{0,8000,16000}{0,8k,16k}{-1}{500 instances}
\AppendixNoTrainFigure
    {figures/appendix_curves/ehe_gsm.csv}
    {S2: Easy--Hard--Easy (\gsm)}{ehe-gsm}
    {3900}{0,1300,2600,3900}{0,1.3k,2.6k,3.9k}{1300,2600}{130 instances (one-tenth of a stage)}
\AppendixNoTrainFigure
    {figures/appendix_curves/heh_gsm.csv}
    {S2: Hard--Easy--Hard (\gsm)}{heh-gsm}
    {3900}{0,1300,2600,3900}{0,1.3k,2.6k,3.9k}{1300,2600}{130 instances (one-tenth of a stage)}
\AppendixNoTrainFigure
    {figures/appendix_curves/incremental_easy_first.csv}
    {S3: Incremental, Easy First}{incremental-easy-first}
    {7300}{0,1825,3650,5475,7300}{0,1.8k,3.7k,5.5k,7.3k}{1825,3650,5475}{183 instances (one-tenth of a stage)}
\AppendixNoTrainFigure
    {figures/appendix_curves/incremental_hard_first.csv}
    {S3: Incremental, Hard First}{incremental-hard-first}
    {7300}{0,1825,3650,5475,7300}{0,1.8k,3.7k,5.5k,7.3k}{1825,3650,5475}{183 instances (one-tenth of a stage)}

\FloatBarrier

\paragraph{Student Performance on Held-out Eval Set}\label{append:held-out eval}
\autoref{fig:ehe_behavior} in \autoref{sec:results} studied the \smallLM's forgetting by presenting online evaluation statistics on our Easy--Hard--Easy stream. That evaluation reflects the online performance in deployment, where the \router and the \smallLM are constantly updated.

An alternative evaluation is to save checkpoints of the \smallLM at different timesteps along the same data stream and evaluate each checkpoint on a held-out eval set for every task (disjoint from the data stream). This is less reflective of the deployment scenario. In a real online deployment, solving one query influences the model for the next query. In this alternative evaluation, each \smallLM checkpoint is static, so every query is treated independently. A checkpoint may perform worse on a task that has disappeared from the stream, but the \smallLM may quickly recover once the task reappears. The speed of this recovery affects the consequence of forgetting and the overall performance in an online deployment, which is only captured by our main statistics in \autoref{sec:results}. Thus, we do not rely on this held-out evaluation in our main analysis.

\autoref{fig:heldout-all-streams} presents the held-out evaluation for all five data streams. Before the system sees a task, the \smallLM's performance on that task mostly stays the same or improves. This improvement is likely a result of the relatedness of the tasks. For example, learning to solve one classification task can improve the model's performance on another, and transferable abilities likely exist between reasoning tasks. Across the streams, we see substantial learning in 4 of the 6 tasks. MiniCheck is a control task where the \smallLM already achieves the same performance as the \bigLM, so no learning is expected. The Chemistry task also shows a limited amount of learning, potentially due to its requirement for factual knowledge and the small dataset size.\footnote{Distillation with a couple of thousand instances is more suitable for the small model to learn general skills than to gain comprehensive factual knowledge for this type of task.} Overall, we expect the amount of learning the \smallLM can achieve on a task to depend on the nature of the task (e.g., difficulty and knowledge requirements) along with the \smallLM's architecture, pretraining, and post-training before being used for the cascade. This further contributes to the \router's importance in a cascade, where it should continually adapt while identifying what is still hard for the \smallLM.

Once the \smallLM improves on a task in the online stream, its performance on that task tends to persist. It shows small fluctuations when it sees only another task for an extended period (Stage 2 of S2: Easy--Hard--Easy), but the decrease in performance is small and not catastrophic. The only performance degradation on the held-out eval set occurs at the beginning of S2: Hard--Easy--Hard, but it does not hurt the overall system performance. The \smallLM initially sees and learns only Tablebench, which causes a brief performance drop on \gsm. However, no \gsm queries are served in that stage, and its \gsm performance recovers before those queries arrive. The \smallLM then improves quickly on \gsm in Stage 2. Even if its performance had not recovered, the \router's exploration on an unfamiliar task would use enough teacher calls when seeing \gsm initially, quickly identify the gap, and improve the \smallLM while maintaining system performance.

\providecommand{\heLineWidth}{0.9pt}
\providecommand{\hePanelWidth}{0.265\linewidth}
\providecommand{\hePanelHeight}{2.35cm}
\providecommand{\heSeenMarkSize}{1.1pt}
\providecommand{\heUnseenMarkSize}{1.7pt}

\definecolor{heBank}{HTML}{0072B2}
\definecolor{heClinc}{HTML}{E69F00}
\definecolor{heGsm}{HTML}{009E73}
\definecolor{heTable}{HTML}{D55E00}
\definecolor{heChem}{HTML}{CC79A7}
\definecolor{heMini}{HTML}{666666}

\pgfplotsset{
    heldout axis/.style={
        width=\hePanelWidth,
        height=\hePanelHeight,
        scale only axis,
        tick label style={font=\scriptsize},
        title style={font=\scriptsize, align=center, yshift=-1.5ex},
        scaled x ticks=false,
        scaled y ticks=false,
        tick pos=left,
        ymin=0,
        ymax=100,
        ytick={20,40,60,80,100},
        ylabel={Agreement (\%)},
        ylabel style={font=\scriptsize},
    },
}

\newcommand{\heldoutstageboundaries}[1]{%
    \def\heldoutBoundaryList{#1}%
    \def\heldoutNoBoundaries{-1}%
    \ifx\heldoutBoundaryList\heldoutNoBoundaries\else
        \pgfplotsinvokeforeach{#1}{%
            \draw[densely dotted, line width=0.8pt, color=black!65,
                  xshift=2pt]
                ({axis cs:##1,0}|-{rel axis cs:0,0}) --
                ({axis cs:##1,0}|-{rel axis cs:0,1});
        }%
    \fi
}

\newcommand{\heldouttaskcurve}[4]{%
    \addplot[no marks, line width=\heLineWidth, color=#2]
        table[x=global_step,y=#1] {#3};
    \addplot[only marks, mark=x, mark size=\heUnseenMarkSize,
             mark options={draw=#2, line width=0.7pt},
             color=#2, restrict x to domain=0:#4]
        table[x=global_step,y=#1] {#3};
    \addplot[only marks, mark=*, mark size=\heSeenMarkSize,
             mark options={fill=#2, draw=#2}, color=#2,
             restrict x to domain=#4.001:20000]
        table[x=global_step,y=#1] {#3};
}

\newcommand{\heldoutlegenditem}[3]{%
    \draw[line width=\heLineWidth, color=#2] (#1,0) -- ++(0.30,0);
    \pgfmathsetmacro{\heldoutLegendTextX}{#1+0.34}
    \node[anchor=west, font=\scriptsize, inner sep=1pt]
        at (\heldoutLegendTextX,0) {#3};
}

\begin{figure}[!t]
    \centering
    \pgfplotstableread[col sep=comma]
        {figures/heldout_eval/balanced.csv}\heldoutBalancedData
    \pgfplotstableread[col sep=comma]
        {figures/heldout_eval/ehe_gsm.csv}\heldoutEheData
    \pgfplotstableread[col sep=comma]
        {figures/heldout_eval/heh_gsm.csv}\heldoutHehData
    \pgfplotstableread[col sep=comma]
        {figures/heldout_eval/incremental_easy_first.csv}\heldoutIncrementalEasyData
    \pgfplotstableread[col sep=comma]
        {figures/heldout_eval/incremental_hard_first.csv}\heldoutIncrementalHardData
    \begin{tikzpicture}[baseline]
        \heldoutlegenditem{0.0}{heBank}{Banking77}
        \heldoutlegenditem{2.0}{heClinc}{CLINC150}
        \heldoutlegenditem{4.1}{heGsm}{\gsm}
        \heldoutlegenditem{6.4}{heTable}{Tablebench}
        \heldoutlegenditem{8.7}{heChem}{Chemistry}
        \heldoutlegenditem{10.9}{heMini}{MiniCheck}
        \draw[densely dotted, line width=0.8pt, color=black!65]
            (0.0,-0.35) -- ++(0.30,0);
        \node[anchor=west, font=\scriptsize, inner sep=1pt]
            at (0.34,-0.35) {Stage boundary};
        \draw[mark=x, mark size=\heUnseenMarkSize, mark options={draw=black!65,
              line width=0.7pt}, color=black!65]
            plot coordinates {(2.15,-0.35)};
        \node[anchor=west, font=\scriptsize, inner sep=1pt]
            at (2.33,-0.35) {Evaluation before the task first appears in the data stream};
    \end{tikzpicture}\par\vspace{-1pt}
    \begin{tikzpicture}
        \begin{groupplot}[
            group style={group size=3 by 2, horizontal sep=0.52cm,
                         vertical sep=0.95cm, yticklabels at=edge left,
                         ylabels at=edge left},
            heldout axis,
        ]

        \nextgroupplot[
            title={S1: Balanced},
            xmin=0, xmax=16627,
            xtick={0,8000,16000},
            xticklabels={0,8k,16k},
        ]
            \heldouttaskcurve{banking77}{heBank}{\heldoutBalancedData}{0}
            \heldouttaskcurve{clinic150}{heClinc}{\heldoutBalancedData}{0}
            \heldouttaskcurve{gsm_symb}{heGsm}{\heldoutBalancedData}{0}
            \heldouttaskcurve{tablebench}{heTable}{\heldoutBalancedData}{0}
            \heldouttaskcurve{chemistry_l3}{heChem}{\heldoutBalancedData}{0}
            \heldouttaskcurve{minicheck}{heMini}{\heldoutBalancedData}{0}

        \nextgroupplot[
            title={\shortstack{S2: Easy--Hard--Easy\\(\gsm)}},
            xmin=0, xmax=3900,
            xtick={0,1300,2600,3900},
            xticklabels={0,1.3k,2.6k,3.9k},
        ]
            \heldouttaskcurve{gsm_symb}{heGsm}{\heldoutEheData}{0}
            \heldouttaskcurve{tablebench}{heTable}{\heldoutEheData}{1300}
            \heldoutstageboundaries{1300,2600}

        \nextgroupplot[
            title={\shortstack{S2: Hard--Easy--Hard\\(\gsm)}},
            xmin=0, xmax=3900,
            xtick={0,1300,2600,3900},
            xticklabels={0,1.3k,2.6k,3.9k},
        ]
            \heldouttaskcurve{gsm_symb}{heGsm}{\heldoutHehData}{1300}
            \heldouttaskcurve{tablebench}{heTable}{\heldoutHehData}{0}
            \heldoutstageboundaries{1300,2600}

        \nextgroupplot[
            title={\shortstack{S3: Incremental\\Easy First}},
            xmin=0, xmax=7300,
            xtick={0,1825,3650,5475,7300},
            xticklabels={0,1.8k,3.7k,5.5k,7.3k},
        ]
            \heldouttaskcurve{banking77}{heBank}{\heldoutIncrementalEasyData}{0}
            \heldouttaskcurve{clinic150}{heClinc}{\heldoutIncrementalEasyData}{1825}
            \heldouttaskcurve{gsm_symb}{heGsm}{\heldoutIncrementalEasyData}{0}
            \heldouttaskcurve{tablebench}{heTable}{\heldoutIncrementalEasyData}{3650}
            \heldouttaskcurve{chemistry_l3}{heChem}{\heldoutIncrementalEasyData}{5475}
            \heldoutstageboundaries{1825,3650,5475}

        \nextgroupplot[
            title={\shortstack{S3: Incremental\\Hard First}},
            xmin=0, xmax=7300,
            xtick={0,1825,3650,5475,7300},
            xticklabels={0,1.8k,3.7k,5.5k,7.3k},
        ]
            \heldouttaskcurve{banking77}{heBank}{\heldoutIncrementalHardData}{1825}
            \heldouttaskcurve{clinic150}{heClinc}{\heldoutIncrementalHardData}{5475}
            \heldouttaskcurve{gsm_symb}{heGsm}{\heldoutIncrementalHardData}{3650}
            \heldouttaskcurve{tablebench}{heTable}{\heldoutIncrementalHardData}{0}
            \heldouttaskcurve{chemistry_l3}{heChem}{\heldoutIncrementalHardData}{0}
            \heldoutstageboundaries{1825,3650,5475}

        \end{groupplot}
    \end{tikzpicture}
    \par\vspace{-1pt}{\footnotesize Time steps ($t$)}
    \caption{Held-out student--teacher agreement for our method across the five
    main streams. Data points marked with $\times$ mean that the \smallLM is being evaluated before
    the corresponding task first appears in the data stream. \aautoref{sec:stream_details} provides details on when each task first appears in a data stream. For example, the $\times$ on the Tablebench curve in Stage 1 of S2: Easy--Hard--Easy means that the system has not yet seen Tablebench instances in that stage.}
    \label{fig:heldout-all-streams}
\end{figure}
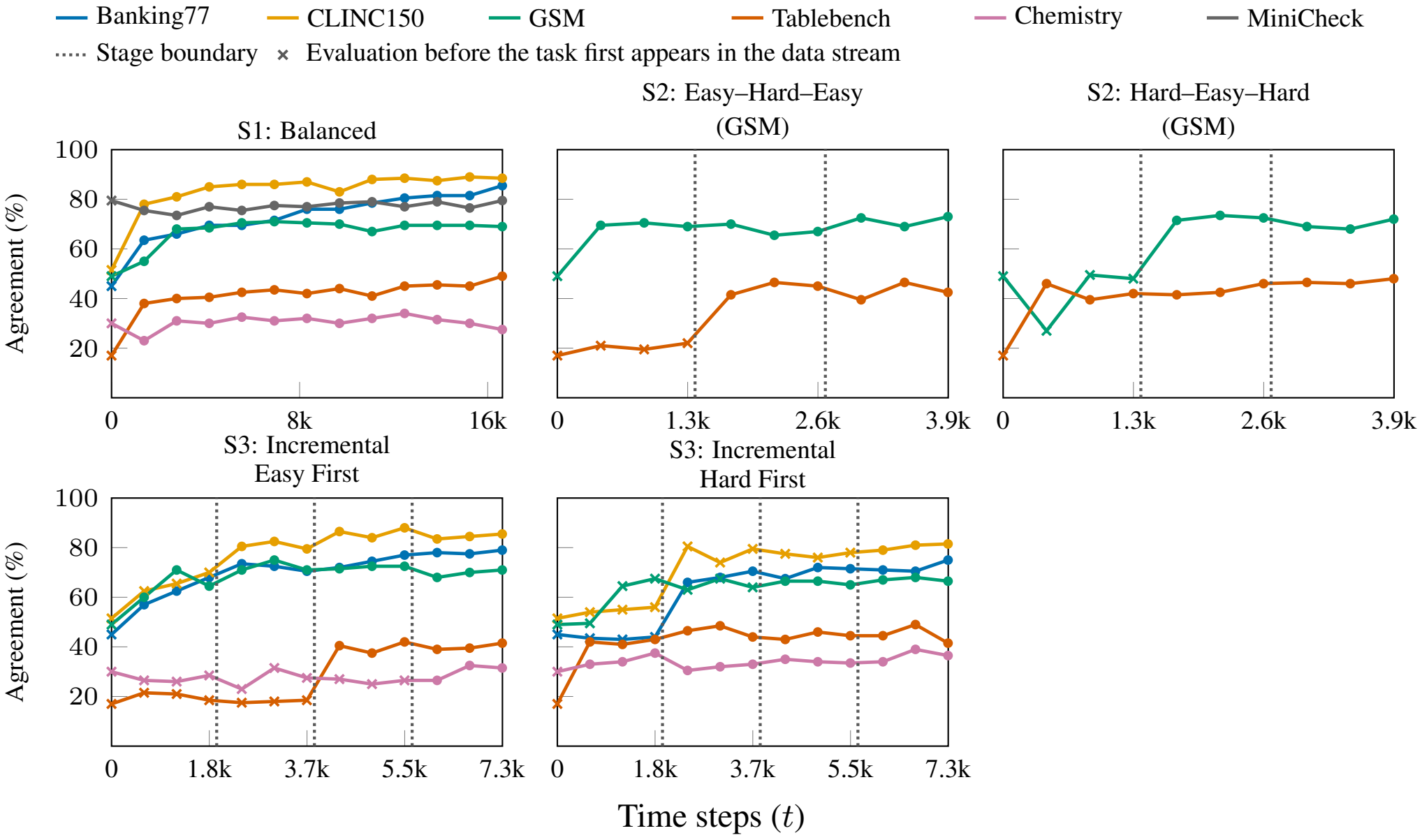

\FloatBarrier

\subsection{Comparison with Routing Baselines}\label{sec:router_error_analysis}
The following figures compare our \router with \mlp and the confidence router
across the five streams. We report the system agreement rate, the
\smallLM's agreement rate with the teacher, the system accuracy, the teacher
call rate, and the router's true positive and false positive rates. Positives are instances where the
student and teacher disagree, so a true positive is a useful teacher call and
a false positive is an unnecessary teacher call. For each stream, all three
runs achieve the same system agreement ($\approx 90\%$).

Across these streams, our \router adapts more than the confidence router and more smoothly than \mlp. In S1 and S2: Easy--Hard--Easy, the confidence router reduces its teacher call rate less than our method. In contrast, \mlp's teacher call rate fluctuates, especially around distribution shifts. These fluctuations cause it to miss useful teacher calls (low true positive rate) and to make unnecessary calls (high false positive rate). Our \router avoids these extremes while adjusting its teacher call rate as the \smallLM improves and the query distribution changes.

\AppendixRouterFigure
    {figures/appendix_curves/balanced.csv}
    {S1: Balanced}{balanced}
    {16627}{0,8000,16000}{0,8k,16k}{-1}{500 instances}
\AppendixRouterFigure
    {figures/appendix_curves/ehe_gsm.csv}
    {S2: Easy--Hard--Easy (\gsm)}{ehe-gsm}
    {3900}{0,1300,2600,3900}{0,1.3k,2.6k,3.9k}{1300,2600}{130 instances (one-tenth of a stage)}
\AppendixRouterFigure
    {figures/appendix_curves/heh_gsm.csv}
    {S2: Hard--Easy--Hard (\gsm)}{heh-gsm}
    {3900}{0,1300,2600,3900}{0,1.3k,2.6k,3.9k}{1300,2600}{130 instances (one-tenth of a stage)}
\AppendixRouterFigure
    {figures/appendix_curves/incremental_easy_first.csv}
    {S3: Incremental, Easy First}{incremental-easy-first}
    {7300}{0,1825,3650,5475,7300}{0,1.8k,3.7k,5.5k,7.3k}{1825,3650,5475}{183 instances (one-tenth of a stage)}
\AppendixRouterFigure
    {figures/appendix_curves/incremental_hard_first.csv}
    {S3: Incremental, Hard First}{incremental-hard-first}
    {7300}{0,1825,3650,5475,7300}{0,1.8k,3.7k,5.5k,7.3k}{1825,3650,5475}{183 instances (one-tenth of a stage)}

\FloatBarrier

\subsection{Banking77 Streams}\label{sec:banking_visualizations}
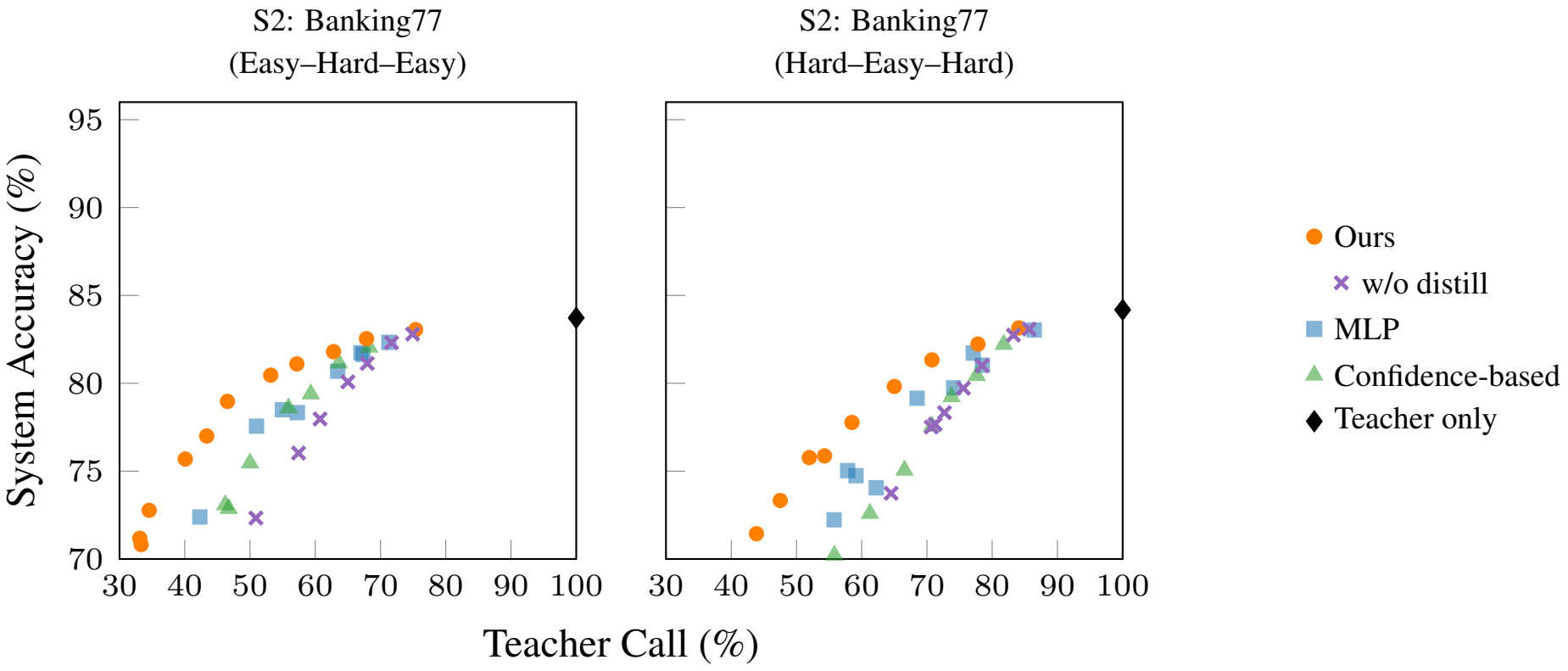
\begin{figure}[H]
    \centering
    \begin{tikzpicture}
        \begin{groupplot}[
            group style={
                group size=3 by 1,
                horizontal sep=0.70cm,
                yticklabels at=edge left,
            },
            width=0.255\linewidth,
            height=0.255\linewidth,
            scale only axis,
            tick align=inside,
            tick pos=left,
            tick label style={font=\scriptsize},
            label style={font=\scriptsize},
            title style={font=\scriptsize, align=center, yshift=-1ex},
            scaled x ticks=false, scaled y ticks=false,
            xmin=30, xmax=100,
            ymin=70, ymax=96,
            xtick={30,40,50,60,70,80,90,100},
            ytick={70,75,80,85,90,95},
        ]
            \nextgroupplot[title={\shortstack{S2: Banking77\\(Easy--Hard--Easy)}}]
                \paretodots{ehe_banking.csv}
            \nextgroupplot[title={\shortstack{S2: Banking77\\(Hard--Easy--Hard)}}]
                \paretodots{heh_banking.csv}
            \nextgroupplot[group/empty plot, ymin=0, ymax=1]
        \end{groupplot}

        \node[rotate=90, anchor=south, font=\small]
            at ([xshift=-1.35em]group c1r1.west)
            {System Accuracy (\%)};
        \coordinate (paretoxmidbanking) at ($(group c1r1.west)!0.5!(group c2r1.east)$);
        \node[anchor=north, font=\small]
            at ([yshift=-1.2em]paretoxmidbanking |- group c1r1.south)
            {Teacher Call (\%)};
        \node[anchor=center, inner sep=0pt]
            at (group c3r1.center) {\paretoLegendStrip};
    \end{tikzpicture}

    \caption{Performance--autonomy trade-off on the two Banking77 variants of S2. Higher accuracy and fewer teacher calls are better, so the preferred frontier is towards the top-left corner.}
    \label{fig:pareto_accuracy_banking}
\end{figure}

The two S2 variants with Banking77 are not part of our five-stream evaluation suite.
They use the same abrupt swap construction as the S2 streams in the suite, replacing \gsm with Banking77 as the easy task.
We include them as supplementary results to test whether the conclusions depend on the choice of easy task.
They lead to the same conclusion: our method reaches the same performance as the baselines with fewer teacher calls.
\autoref{fig:pareto_accuracy_banking} compares their Pareto frontiers. The figures that follow show the methods' behavior over time at approximately 90\% agreement.

\FloatBarrier

\AppendixNoTrainFigure
    {figures/appendix_curves/ehe_banking.csv}
    {S2: Easy--Hard--Easy (Banking77)}{ehe-banking}
    {3900}{0,1300,2600,3900}{0,1.3k,2.6k,3.9k}{1300,2600}{}
\AppendixRouterFigure
    {figures/appendix_curves/ehe_banking.csv}
    {S2: Easy--Hard--Easy (Banking77)}{ehe-banking}
    {3900}{0,1300,2600,3900}{0,1.3k,2.6k,3.9k}{1300,2600}{}

\FloatBarrier

\AppendixNoTrainFigure
    {figures/appendix_curves/heh_banking.csv}
    {S2: Hard--Easy--Hard (Banking77)}{heh-banking}
    {3900}{0,1300,2600,3900}{0,1.3k,2.6k,3.9k}{1300,2600}{}
\AppendixRouterFigure
    {figures/appendix_curves/heh_banking.csv}
    {S2: Hard--Easy--Hard (Banking77)}{heh-banking}
    {3900}{0,1300,2600,3900}{0,1.3k,2.6k,3.9k}{1300,2600}{}

\FloatBarrier

\paragraph{Occasional Drop in Teacher Calls on Hard--Easy--Hard (Banking77)}
Although the Banking77 streams lead to the same conclusion, the \router on Hard--Easy--Hard (Banking77) occasionally shows a large drop in teacher calls at the start of Stage 2, when Banking77 queries first arrive (\autoref{fig:appendix-router-heh-banking} shows an example). We repeated the run that achieved near 90\% agreement rate ($\tau=0.5$) 10 times with the same configuration and seed; the runs differ only through nondeterministic GPU arithmetic during training. The drop occurs in 3 of the 10 runs. The \router recovers within Stage 2 and resumes regular teacher calls after 125--160 queries. The effect on the final result is small: on average, the affected runs end with 0.6 percentage points fewer teacher calls and 0.7 percentage points lower accuracy than the runs without the drop, and they remain close to the Pareto frontier (\autoref{fig:pareto_banking_repeats}), above all baselines at similar teacher call rates. They therefore do not change our overall conclusion.

This occasional and recoverable drop comes from a limitation of the context representation we implement. The context is the \smallLM's hidden state at the last generated token (\aautoref{sec:context_vector}), which reflects not only the task but also stylistic elements of both the query and the answer. Banking77 answers are short lowercase phrases copied from a list given in the prompt (e.g., \texttt{card about to expire}, one of the 77 listed labels). Stylistically, they resemble a subset of Tablebench instances: lookup questions of the form ``Which [entity] has [a given value / the highest value] \ldots?'', whose answer is a lowercase name copied from the table (e.g., ``Which team won in week 4?'' $\rightarrow$ \texttt{chez and brenton}). A nearest-neighbor analysis based on the context vector shows that among the 20 nearest Tablebench instances of each Banking77 query, 81\% follow this ``Which [entity] \ldots'' form, 94\% have a lowercase textual rather than numeric answer. On these nearest Tablebench instances, the \smallLM agrees with the \bigLM 86\% of the time, whereas its agreement rate over all Tablebench instances is 41\%. The \router therefore often predicts a strongly negative reward for calling the teacher on Banking77 queries, influenced by the nearest Tablebench instances on which the \smallLM already does well. For the same reason, Banking77 queries look only partly new to the \router, and the exploration bonus is sometimes not large enough to offset the negative estimate (whether this happens also depends on the nondeterministic GPU arithmetic during training). The \mlp baseline, which uses the same context vector, shows a similar drop on this stream. We expect that a better method for extracting the context vector from the \smallLM (less sensitive to the surface format of the prompt and answer), or a minimum exploration rate maintained throughout the stream, would address this. We leave this to future work.

\providecommand{\paretoRepeatsTint}{45}

\providecommand{\paretoRepeatsLegend}{%
    \begin{tikzpicture}[baseline]
        \draw[color=\paretoColorOurs] (0,0) node[mark size=1.6pt]{\pgfuseplotmark{*}};
        \node[anchor=west, font=\scriptsize, inner sep=2pt] at (0.08,0) {Ours};
        \draw[color=\paretoColorOurs!\paretoRepeatsTint!white] (0.3,-0.36) node[mark size=1.6pt]{\pgfuseplotmark{*}};
        \node[anchor=west, font=\scriptsize, inner sep=2pt] at (0.38,-0.36) {Additional runs for teacher call study (no drop)};
        \draw[color=\paretoColorOurs, line width=0.45pt] (0.3,-0.72) node[mark size=2.0pt]{\pgfsetfillcolor{white}\pgfuseplotmark{otimes*}};
        \node[anchor=west, font=\scriptsize, inner sep=2pt] at (0.38,-0.72) {Additional runs for teacher call study (with drop)};
        \draw[color=\paretoColorNoTrain, line width=\paretoNoTrainLineWidth] (0.3,-1.08) node[mark size=2.0pt]{\pgfuseplotmark{x}};
        \node[anchor=west, font=\scriptsize, inner sep=2pt] at (0.38,-1.08) {\notrain};
        \draw[color=\paretoColorMLP, opacity=\paretoBaselineOpacity] (0,-1.44) node[mark size=1.6pt]{\pgfuseplotmark{square*}};
        \node[anchor=west, font=\scriptsize, inner sep=2pt] at (0.08,-1.44) {MLP};
        \draw[color=\paretoColorConf, opacity=\paretoBaselineOpacity] (0,-1.80) node[mark size=2.0pt]{\pgfuseplotmark{triangle*}};
        \node[anchor=west, font=\scriptsize, inner sep=2pt] at (0.08,-1.80) {Confidence-based};
        \draw[color=black] (0,-2.16) node[mark size=2.2pt]{\pgfuseplotmark{diamond*}};
        \node[anchor=west, font=\scriptsize, inner sep=2pt] at (0.08,-2.16) {Teacher only};
    \end{tikzpicture}%
}

\begin{figure}[H]
    \centering
    \begin{tikzpicture}
        \begin{axis}[
            name=repeats,
            width=0.32\linewidth,
            height=0.32\linewidth,
            scale only axis,
            tick align=inside,
            tick pos=left,
            tick label style={font=\scriptsize},
            label style={font=\small},
            title style={font=\scriptsize, align=center, yshift=-1ex},
            title={\shortstack{S2: Banking77\\(Hard--Easy--Hard)}},
            scaled x ticks=false, scaled y ticks=false,
            xmin=30, xmax=100,
            ymin=70, ymax=96,
            xtick={30,40,50,60,70,80,90,100},
            ytick={70,75,80,85,90,95},
            xlabel={Teacher Call (\%)},
            ylabel={System Accuracy (\%)},
        ]
            \paretodots{heh_banking.csv}
            \pgfplotstableread[col sep=comma, columns/drop/.style={string type}]
                {figures/pareto_dots/heh_banking_repeats.csv}\paretotbl
            \addplot[only marks, mark=*, mark size=1.6pt, color=\paretoColorOurs!\paretoRepeatsTint!white,
                     discard if not={drop}{no}]
                table[x=cost_pct, y=system_acc_pct] {\paretotbl};
            \addplot[only marks, mark=otimes*, mark size=2.0pt, color=\paretoColorOurs,
                     mark options={line width=0.45pt, fill=white},
                     discard if not={drop}{yes}]
                table[x=cost_pct, y=system_acc_pct] {\paretotbl};
        \end{axis}
        \node[anchor=west, inner sep=0pt]
            at ([xshift=1.2em]repeats.east) {\paretoRepeatsLegend};
    \end{tikzpicture}

    \caption{S2: Banking77 (Hard--Easy--Hard) additional runs to study the teacher call drop in Stage 2, drawn over the Pareto frontiers of \autoref{fig:pareto_accuracy_banking}. The runs differ only through nondeterministic GPU arithmetic during training. Three of them show the drop in teacher calls at the start of Stage 2.}
    \label{fig:pareto_banking_repeats}
\end{figure}
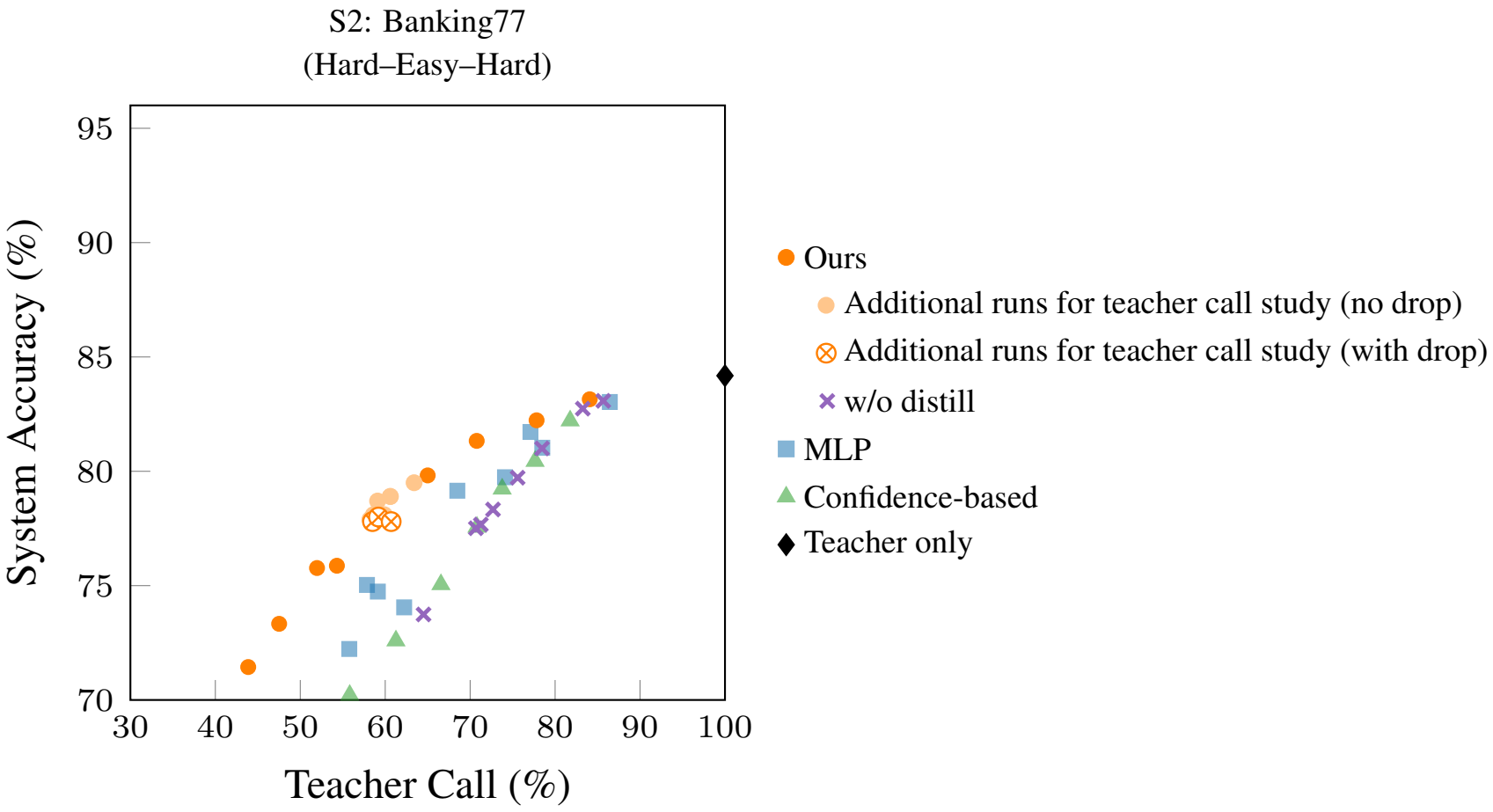

\FloatBarrier

\section{Implementation Details}\label{sec:implementation_details}
\subsection{Cascade Implementation}
\label{sec:context_vector}
\label{sec:cascade_implementation}
The \router decides based on a context vector whether to invoke the teacher model after the student model gives its answer.
We set the context vector $\mathbf{x}$ to the \smallLM's hidden state at its last generated token, analogous to prior work on LLMs for text embeddings~\citep{wang-etal-2024-improving-text}.

\subsection{Query Types and Data Stream Details}\label{sec:stream_details}
\begin{itemize}
    \item \textbf{Banking77} is customer-query classification in the banking domain with 77 fine-grained intent labels~\citep{casanueva2020banking77}. The off-the-shelf \smallLM performs much worse than the \bigLM, but the gap closes quickly when learning from the teacher.
    \item \textbf{CLINC150} is intent classification for customer-service queries across 150 intents~\citep{larson2019clinc150}. As with Banking77, the off-the-shelf \smallLM is weak but adapts quickly.
    \item \textbf{\gsm} contains math questions from GSM-symbolic, an augmented
    version of GSM8K~\citep{mirzadeh2024gsmsymbolic}. It contains groups of questions that require the same skill
    to solve, exhibiting the similarity phenomenon (\autoref{sec:relatedwork}), which resembles the application scenarios where an adaptive small model is most useful. It is hard for the off-the-shelf \smallLM but the student adapts relatively quickly when learning from the teacher.
    \item \textbf{MiniCheck} is document-grounded fact-checking~\citep{tang2024minicheck}. The off-the-shelf
    \smallLM already matches the \bigLM, so we include this as a control task: an
    efficient routing policy should quickly identify these queries as the ones the small model already does well on and stop calling
    the \bigLM.
    \item \textbf{Tablebench} is table understanding and analysis~\citep{wu2025tablebench}. The \smallLM improves
    slowly, and its final performance remains significantly below the \bigLM within
    the time horizon we experiment with ($<$3000 instances).
    \item \textbf{Chemistry} contains chemistry reasoning questions from the Chemistry L-3 subset of SciKnowEval~\citep{feng2024sciknoweval}, similar to Tablebench in being hard to learn to match the \bigLM's performance.
\end{itemize}

Tables~\ref{tab:stream_balanced}--\ref{tab:stream_incremental} give the exact task composition of the five data streams and the two additional Banking77 variants.
S1 uses up to 3{,}000 instances from each task and includes every available instance when a dataset contains fewer than 3{,}000.

\begin{table}[tb]
\centering
\captionsetup{justification=raggedright,singlelinecheck=false}
\caption{Task composition of S1: Balanced. The stream randomly shuffles all included instances. We use 3{,}000 instances per task unless fewer are available.}
\label{tab:stream_balanced}
\setlength{\tabcolsep}{9pt}
\begin{tabular}{@{}lr@{}}
\toprule
\textbf{Task} & \textbf{Total} \\
\midrule
Banking77 & 3{,}000 \\
CLINC150 & 3{,}000 \\
\gsm & 3{,}000 \\
MiniCheck & 3{,}000 \\
Tablebench & 2{,}727 \\
Chemistry & 1{,}900 \\
\midrule
\textbf{Total} & \textbf{16{,}627} \\
\bottomrule
\end{tabular}
\end{table}

\begin{table}[tb]
\centering
\captionsetup{justification=raggedright,singlelinecheck=false}
\caption{Task composition of the two S2: Abrupt Task Swap streams in our evaluation suite and the two additional Banking77 variants. Each stream has three stages of 1{,}300 instances. Tablebench is the hard task, and Banking77 or \gsm is the easy task.}
\label{tab:stream_abrupt}
\setlength{\tabcolsep}{2.5pt}
\begin{minipage}[t]{0.49\linewidth}
\centering
\textbf{(a) Easy--Hard--Easy (Banking77)}\\[3pt]
\begin{tabular}{@{}lrrrr@{}}
\toprule
\textbf{Task} & \textbf{Stage 1} & \textbf{Stage 2} & \textbf{Stage 3} & \textbf{Total} \\
\midrule
Banking77 & 1{,}300 & 0 & 1{,}300 & 2{,}600 \\
Tablebench & 0 & 1{,}300 & 0 & 1{,}300 \\
\midrule
\textbf{Total} & \textbf{1{,}300} & \textbf{1{,}300} & \textbf{1{,}300} & \textbf{3{,}900} \\
\bottomrule
\end{tabular}
\end{minipage}\hfill
\begin{minipage}[t]{0.49\linewidth}
\centering
\textbf{(b) Hard--Easy--Hard (Banking77)}\\[3pt]
\begin{tabular}{@{}lrrrr@{}}
\toprule
\textbf{Task} & \textbf{Stage 1} & \textbf{Stage 2} & \textbf{Stage 3} & \textbf{Total} \\
\midrule
Banking77 & 0 & 1{,}300 & 0 & 1{,}300 \\
Tablebench & 1{,}300 & 0 & 1{,}300 & 2{,}600 \\
\midrule
\textbf{Total} & \textbf{1{,}300} & \textbf{1{,}300} & \textbf{1{,}300} & \textbf{3{,}900} \\
\bottomrule
\end{tabular}
\end{minipage}

\vspace{9pt}
\begin{minipage}[t]{0.49\linewidth}
\centering
\textbf{(c) Easy--Hard--Easy (\gsm)}\\[3pt]
\begin{tabular}{@{}lrrrr@{}}
\toprule
\textbf{Task} & \textbf{Stage 1} & \textbf{Stage 2} & \textbf{Stage 3} & \textbf{Total} \\
\midrule
\gsm & 1{,}300 & 0 & 1{,}300 & 2{,}600 \\
Tablebench & 0 & 1{,}300 & 0 & 1{,}300 \\
\midrule
\textbf{Total} & \textbf{1{,}300} & \textbf{1{,}300} & \textbf{1{,}300} & \textbf{3{,}900} \\
\bottomrule
\end{tabular}
\end{minipage}\hfill
\begin{minipage}[t]{0.49\linewidth}
\centering
\textbf{(d) Hard--Easy--Hard (\gsm)}\\[3pt]
\begin{tabular}{@{}lrrrr@{}}
\toprule
\textbf{Task} & \textbf{Stage 1} & \textbf{Stage 2} & \textbf{Stage 3} & \textbf{Total} \\
\midrule
\gsm & 0 & 1{,}300 & 0 & 1{,}300 \\
Tablebench & 1{,}300 & 0 & 1{,}300 & 2{,}600 \\
\midrule
\textbf{Total} & \textbf{1{,}300} & \textbf{1{,}300} & \textbf{1{,}300} & \textbf{3{,}900} \\
\bottomrule
\end{tabular}
\end{minipage}

\end{table}

\begin{table}[tb]
\centering
\captionsetup{justification=raggedright,singlelinecheck=false}
\caption{Stage composition of the two S3: Incremental Task Introduction streams. Each stream has four stages of 1{,}825 instances, for 7{,}300 instances in total.}
\label{tab:stream_incremental}
\setlength{\tabcolsep}{10pt}
\renewcommand{\arraystretch}{1.08}
\textbf{(a) Easy-first}\\[3pt]
\begin{tabular}{@{}lrrrrr@{}}
\toprule
\textbf{Task} & \textbf{Stage 1} & \textbf{Stage 2} & \textbf{Stage 3} & \textbf{Stage 4} & \textbf{Total} \\
\midrule
Banking77 & 913 & 457 & 305 & 229 & 1{,}904 \\
\gsm & 912 & 456 & 304 & 228 & 1{,}900 \\
CLINC150 & 0 & 912 & 304 & 228 & 1{,}444 \\
Tablebench & 0 & 0 & 912 & 228 & 1{,}140 \\
Chemistry & 0 & 0 & 0 & 912 & 912 \\
\midrule
\textbf{Total} & \textbf{1{,}825} & \textbf{1{,}825} & \textbf{1{,}825} & \textbf{1{,}825} & \textbf{7{,}300} \\
\bottomrule
\end{tabular}

\vspace{8pt}
\textbf{(b) Hard-first}\\[3pt]
\begin{tabular}{@{}lrrrrr@{}}
\toprule
\textbf{Task} & \textbf{Stage 1} & \textbf{Stage 2} & \textbf{Stage 3} & \textbf{Stage 4} & \textbf{Total} \\
\midrule
Tablebench & 913 & 457 & 305 & 229 & 1{,}904 \\
Chemistry & 912 & 456 & 304 & 228 & 1{,}900 \\
Banking77 & 0 & 912 & 304 & 228 & 1{,}444 \\
\gsm & 0 & 0 & 912 & 228 & 1{,}140 \\
CLINC150 & 0 & 0 & 0 & 912 & 912 \\
\midrule
\textbf{Total} & \textbf{1{,}825} & \textbf{1{,}825} & \textbf{1{,}825} & \textbf{1{,}825} & \textbf{7{,}300} \\
\bottomrule
\end{tabular}
\end{table}

\FloatBarrier

\subsection{Experiment Configurations}\label{sec:training_config}
\paragraph{Training}
We update the \smallLM using LoRA, with rank $r=16$ and $\alpha_{\mathrm{LoRA}}=32$ for Qwen~2.5, and $r=64$ and $\alpha_{\mathrm{LoRA}}=128$ for the Qwen~3 thinking model.
We use a batch size of $16$ for distillation updates.
We search over learning rates $\{1\times10^{-5},\,5\times10^{-5},\,1\times10^{-4}\}$ and use $5\times10^{-5}$ for Qwen~2.5 and $1\times10^{-4}$ for Qwen~3.
For the exploration weight $\alpha$ (\autoref{sec:method}), we search over $\{0.2,\,0.5,\,1.0,\,1.5,\,2.0\}$ and use $0.5$.
For the ridge regression regularization $\lambda$ (\autoref{sec:method}), we search over $\{0.01,\,0.1,\,1.0\}$ and use $0.01$. We fix these values for all experiments and vary the trade-off parameter $\tau$ to obtain runs at different performance levels.
We conduct these hyperparameter searches on TREC~\citep{li2002trec,hovy2001trec}, a classification task that we use for development and do not include in our evaluation streams.

For the confidence-based router, we followed \citet{jung2024trustescalatellmjudges} and varied its risk tolerance $\alpha$ to obtain runs at different trade-off levels. We use a cold-start stage of 500 instances, meaning that for the first 500 instances, the router always calls the teacher to collect data for confidence calibration.

For the MLP router, we used a two-layer MLP with hidden layers of size 256 and 128, and followed \citet{nie2024onlinecascadelearningefficient} for implementation. We searched the MLP learning rate over $\{1\times10^{-6},\,5\times10^{-6},\,1\times10^{-5},\,1\times10^{-4},\,5\times10^{-4},\,1\times10^{-3}\}$ and used $1\times10^{-5}$. \citet{nie2024onlinecascadelearningefficient}'s router learning also includes a decay factor, which we searched over $\{0.8, 0.85, 0.9,\,0.95,\,0.99\}$ and used $0.9$.

For all experiments involving student learning (ours and the baselines alike), we used instance replay with reservoir sampling, a standard choice in online continual learning to reduce the model's forgetting of learned capabilities~\citep{riemer2019learninglearnforgettingmaximizing, chaudhry2019tinyepisodicmemoriescontinual}. Before we have 1{,}000 teacher examples, a minibatch consists only of new instances. After we have accumulated 1{,}000 teacher examples, each minibatch update uses 8 new instances and 8 drawn from the past instances with reservoir sampling.

\paragraph{Inference}
We use a max output token limit of 2048 tokens for Qwen~2.5 and a limit of 10240 tokens for Qwen~3 (thinking budget 8192 tokens). Qwen~2.5 uses greedy decoding and Qwen~3 uses sampling with its default temperature, as recommended by its official documentation.

\paragraph{Seeds}
For the matched-performance comparisons (Tables~\ref{tab:main_combined}--\ref{tab:main_combined_s3}), we ran additional experiments with different seeds for data shuffling, LoRA initialization, and replay sampling.
The seeds change the query order within each stage of a data stream, the LoRA weight initialization, and the past instances drawn by reservoir sampling.
These tables report the mean over four seeds along with the standard deviation.
For each seed, we find the matched runs as in \aautoref{sec:performance_levels}.

\subsection{Pareto Frontier and Matched-Performance Runs}\label{sec:performance_levels}
\makeatletter\setlength{\@fptop}{0pt}\makeatother

\autoref{tab:pareto_run_counts} presents the number of trade-off values (number of runs) behind the main Pareto frontier plots (Figures~\ref{fig:pareto_accuracy}, \ref{fig:pareto_line2_ablation}, and~\ref{fig:pareto_accuracy_all}). Not all methods have the same number of runs. Each method's runs cover about the same range of performance levels roughly evenly, and we used additional runs where a baseline's frontier was close to Ours to help distinguish them.

To study the performance--autonomy trade-off across various performance levels, we first vary the hyperparameter that controls the trade-off for each method (e.g., $\tau$ for our method), trying to cover a wide region of performance levels.
These initial runs reflect the Pareto frontier of the performance--autonomy trade-off for each method.
For a more fine-grained comparison at a specific agreement level, such as \agreeRate $\approx$95\%, we need runs that land near that level.
If a method's initial runs do not include a run close enough to the \agreeRate for head-to-head comparison, we try additional values for its trade-off hyperparameter to find one that is near the target \agreeRate.

\autoref{tab:additional_run_counts} reports the counts of additional runs used to reach matched performance levels. For each seed,\footnote{A seed controls the LoRA initialization, data shuffling, and replay sampling, as explained in \aautoref{sec:training_config}.} we try additional values for a method's trade-off hyperparameter until a run is near the target \agreeRate. The initial Pareto frontier runs use the first seed. For the first seed, we need additional runs only when the initial runs do not include a run near the target \agreeRate; for the other three seeds, all matched-performance runs are additional runs. Therefore, each entry in the table reports the number of additional runs to find four matched-performance data points (for four seeds). \autoref{fig:pareto_accuracy_all_seeds} adds all additional runs of the four seeds to the first-seed runs shown in the Pareto frontier figures. These additional runs align closely with the Pareto frontiers of their respective methods, so they do not affect our conclusions.

\begin{table}[!htb]
\caption{Number of runs behind the Pareto frontier plots (Figures~\ref{fig:pareto_accuracy}, \ref{fig:pareto_line2_ablation}, and~\ref{fig:pareto_accuracy_all}).}
\label{tab:pareto_run_counts}
\centering
\small
\begin{tabular}{@{}lccccc@{}}
\toprule
\textbf{Stream} & \textbf{Ours} & \textbf{\notrain} & \textbf{\vanillaLinUCB} & \textbf{MLP} & \textbf{Conf.} \\
\midrule
S1: Balanced & 14 & 10 & 11 & 12 & 9 \\
S2: Easy--Hard--Easy & 14 & 13 & 10 & 11 & 9 \\
S2: Hard--Easy--Hard & 15 & 15 & 12 & 12 & 9 \\
S3: Incremental, Easy First & 12 & 13 & 11 & 14 & 12 \\
S3: Incremental, Hard First & 11 & 11 & 10 & 15 & 12 \\
\bottomrule
\end{tabular}
\end{table}

\begin{table}[!htb]
\caption{Number of additional runs used for matched-performance comparisons (at 95\%, 90\%, and 80\% agreement rates), summed over four seeds. An entry can be below four because the first seed needs no additional run when its initial runs already include a run near the target agreement rate.}
\label{tab:additional_run_counts}
\centering
\small
\setlength{\tabcolsep}{5pt}
\begin{tabular}{@{}>{\centering\arraybackslash}m{7em}|lccccc@{}}
\toprule
\textbf{Performance level} & \textbf{Stream} & \textbf{Ours} & \textbf{\notrain} & \textbf{\vanillaLinUCB} & \textbf{MLP} & \textbf{Conf.} \\
\midrule
\multirow{5}{*}{\textbf{\agrAbbr}\,$\approx$\,95\%}
& S1: Balanced & 11 & 7 & 4 & 8 & 4 \\
& S2: Easy--Hard--Easy & 9 & 9 & 8 & 4 & 6 \\
& S2: Hard--Easy--Hard & 14 & 7 & 6 & 6 & 4 \\
& S3: Incremental, Easy First & 6 & 13 & 11 & 4 & 5 \\
& S3: Incremental, Hard First & 15 & 13 & 7 & 7 & 3 \\
\midrule
\multirow{5}{*}{\textbf{\agrAbbr}\,$\approx$\,90\%}
& S1: Balanced & 4 & 5 & 10 & 7 & 7 \\
& S2: Easy--Hard--Easy & 13 & 4 & 3 & 6 & 3 \\
& S2: Hard--Easy--Hard & 18 & 14 & 29 & 5 & 11 \\
& S3: Incremental, Easy First & 8 & 14 & 7 & 18 & 4 \\
& S3: Incremental, Hard First & 7 & 9 & 8 & 8 & 5 \\
\midrule
\multirow{5}{*}{\textbf{\agrAbbr}\,$\approx$\,80\%}
& S1: Balanced & 6 & 6 & 8 & 7 & 10 \\
& S2: Easy--Hard--Easy & 4 & 9 & 23 & 8 & 4 \\
& S2: Hard--Easy--Hard & 9 & 8 & 4 & 11 & 4 \\
& S3: Incremental, Easy First & 15 & 16 & 10 & 5 & 4 \\
& S3: Incremental, Hard First & 6 & 8 & 12 & 10 & 7 \\
\bottomrule
\end{tabular}
\end{table}

\pgfdeclareplotmark{hollowx}{%
    \pgftransformrotate{45}%
    \pgfpathmoveto{\pgfqpoint{0.32\pgfplotmarksize}{0.32\pgfplotmarksize}}%
    \pgfpathlineto{\pgfqpoint{1.414\pgfplotmarksize}{0.32\pgfplotmarksize}}%
    \pgfpathlineto{\pgfqpoint{1.414\pgfplotmarksize}{-0.32\pgfplotmarksize}}%
    \pgfpathlineto{\pgfqpoint{0.32\pgfplotmarksize}{-0.32\pgfplotmarksize}}%
    \pgfpathlineto{\pgfqpoint{0.32\pgfplotmarksize}{-1.414\pgfplotmarksize}}%
    \pgfpathlineto{\pgfqpoint{-0.32\pgfplotmarksize}{-1.414\pgfplotmarksize}}%
    \pgfpathlineto{\pgfqpoint{-0.32\pgfplotmarksize}{-0.32\pgfplotmarksize}}%
    \pgfpathlineto{\pgfqpoint{-1.414\pgfplotmarksize}{-0.32\pgfplotmarksize}}%
    \pgfpathlineto{\pgfqpoint{-1.414\pgfplotmarksize}{0.32\pgfplotmarksize}}%
    \pgfpathlineto{\pgfqpoint{-0.32\pgfplotmarksize}{0.32\pgfplotmarksize}}%
    \pgfpathlineto{\pgfqpoint{-0.32\pgfplotmarksize}{1.414\pgfplotmarksize}}%
    \pgfpathlineto{\pgfqpoint{0.32\pgfplotmarksize}{1.414\pgfplotmarksize}}%
    \pgfpathclose
    \pgfusepathqstroke
}

\pgfplotsset{
    add ours/.style={only marks, mark=o, mark size=1.5pt,
        color=\paretoColorOurs, mark options={line width=0.45pt}},
    add mlp/.style={only marks, mark=square, mark size=1.4pt,
        color=\paretoColorMLP, opacity=\paretoBaselineOpacity,
        mark options={line width=0.45pt}},
    add conf/.style={only marks, mark=triangle, mark size=1.9pt,
        color=\paretoColorConf, opacity=\paretoBaselineOpacity,
        mark options={line width=0.45pt}},
    add notrain/.style={only marks, mark=hollowx, mark size=2.0pt,
        color=\paretoColorNoTrain,
        mark options={line width=0.4pt, line join=round}},
}

\providecommand{\paretoAllSeedsAddScale}{0.85}
\providecommand{\paretoAllSeedsAddOpacity}{0.75}

\pgfplotsset{
    all seeds add/.style={mark options={scale=\paretoAllSeedsAddScale},
        opacity=\paretoAllSeedsAddOpacity},
    add vanilla/.style={only marks, mark=pentagon, mark size=1.8pt,
        color=\paretoColorVanilla, mark options={line width=0.45pt}},
}

\newcommand{\paretoallseedsdots}[1]{%
    \pgfplotstableread[col sep=comma,
        columns/method_prefix/.style={string type}]
        {figures/pareto_dots_all_seeds/#1}\paretotbl
    \addplot[add mlp, all seeds add, discard if not={method_prefix}{mlp_new_add}]
        table[x=cost_pct, y=system_acc_pct] {\paretotbl};
    \addplot[add conf, all seeds add, discard if not={method_prefix}{conf_add}]
        table[x=cost_pct, y=system_acc_pct] {\paretotbl};
    \addplot[add notrain, all seeds add, discard if not={method_prefix}{ours_no_train_add}]
        table[x=cost_pct, y=system_acc_pct] {\paretotbl};
    \addplot[add vanilla, all seeds add, discard if not={method_prefix}{vanilla_linucb_add}]
        table[x=cost_pct, y=system_acc_pct] {\paretotbl};
    \addplot[add ours, all seeds add, discard if not={method_prefix}{linucb_new_add}]
        table[x=cost_pct, y=system_acc_pct] {\paretotbl};
    \addplot[only marks, mark=square*, mark size=1.5pt, color=\paretoColorMLP,
             opacity=\paretoBaselineOpacity,
             discard if not={method_prefix}{mlp_new}]
        table[x=cost_pct, y=system_acc_pct] {\paretotbl};
    \addplot[only marks, mark=triangle*, mark size=2.0pt, color=\paretoColorConf,
             opacity=\paretoBaselineOpacity,
             discard if not={method_prefix}{conf}]
        table[x=cost_pct, y=system_acc_pct] {\paretotbl};
    \addplot[only marks, mark=x, mark size=2.0pt, color=\paretoColorNoTrain,
             mark options={line width=\paretoNoTrainLineWidth},
             discard if not={method_prefix}{ours_no_train}]
        table[x=cost_pct, y=system_acc_pct] {\paretotbl};
    \addplot[only marks, mark=pentagon*, mark size=1.8pt, color=\paretoColorVanilla,
             discard if not={method_prefix}{vanilla_linucb}]
        table[x=cost_pct, y=system_acc_pct] {\paretotbl};
    \addplot[only marks, mark=*, mark size=1.5pt, color=\paretoColorOurs,
             discard if not={method_prefix}{linucb_new}]
        table[x=cost_pct, y=system_acc_pct] {\paretotbl};
    \addplot[only marks, mark=diamond*, mark size=2.2pt, color=black,
             discard if not={method_prefix}{teacher_only}]
        table[x=cost_pct, y=system_acc_pct] {\paretotbl};
}

\newcommand{\paretoAllSeedsLegend}{%
    \begin{tikzpicture}[baseline]
        \def\cA{0}\def\cB{0.80}\def\cL{0.98}
        \node[font=\tiny, anchor=south] at (\cA,0.13) {Initial};
        \node[font=\tiny, anchor=south] at (\cB,0.13) {Additional};
        \draw[color=\paretoColorOurs] (\cA,0) node[mark size=1.6pt]{\pgfuseplotmark{*}};
        \draw[color=\paretoColorOurs, line width=0.45pt] (\cB,0) node[mark size=1.6pt]{\pgfuseplotmark{o}};
        \node[anchor=west, font=\scriptsize, inner sep=2pt] at (\cL,0) {Ours};
        \draw[color=\paretoColorNoTrain, line width=\paretoNoTrainLineWidth] (\cA,-0.36) node[mark size=2.0pt]{\pgfuseplotmark{x}};
        \draw[color=\paretoColorNoTrain, line width=0.4pt, line join=round] (\cB,-0.36) node[mark size=2.0pt]{\pgfuseplotmark{hollowx}};
        \node[anchor=west, font=\scriptsize, inner sep=2pt] at (\cL,-0.36) {\notrain};
        \draw[color=\paretoColorVanilla] (\cA,-0.72) node[mark size=1.8pt]{\pgfuseplotmark{pentagon*}};
        \draw[color=\paretoColorVanilla, line width=0.45pt] (\cB,-0.72) node[mark size=1.8pt]{\pgfuseplotmark{pentagon}};
        \node[anchor=west, font=\scriptsize, inner sep=2pt] at (\cL,-0.72) {\vanillaLinUCB};
        \draw[color=\paretoColorMLP, opacity=\paretoBaselineOpacity] (\cA,-1.08) node[mark size=1.6pt]{\pgfuseplotmark{square*}};
        \draw[color=\paretoColorMLP, opacity=\paretoBaselineOpacity, line width=0.45pt] (\cB,-1.08) node[mark size=1.5pt]{\pgfuseplotmark{square}};
        \node[anchor=west, font=\scriptsize, inner sep=2pt] at (\cL,-1.08) {MLP};
        \draw[color=\paretoColorConf, opacity=\paretoBaselineOpacity] (\cA,-1.44) node[mark size=2.0pt]{\pgfuseplotmark{triangle*}};
        \draw[color=\paretoColorConf, opacity=\paretoBaselineOpacity, line width=0.45pt] (\cB,-1.44) node[mark size=1.9pt]{\pgfuseplotmark{triangle}};
        \node[anchor=west, font=\scriptsize, inner sep=2pt] at (\cL,-1.44) {Confidence-based};
        \draw[color=black] (\cA,-1.80) node[mark size=2.2pt]{\pgfuseplotmark{diamond*}};
        \node[anchor=west, font=\scriptsize, inner sep=2pt] at (\cA+0.08,-1.80) {Teacher only};
    \end{tikzpicture}%
}

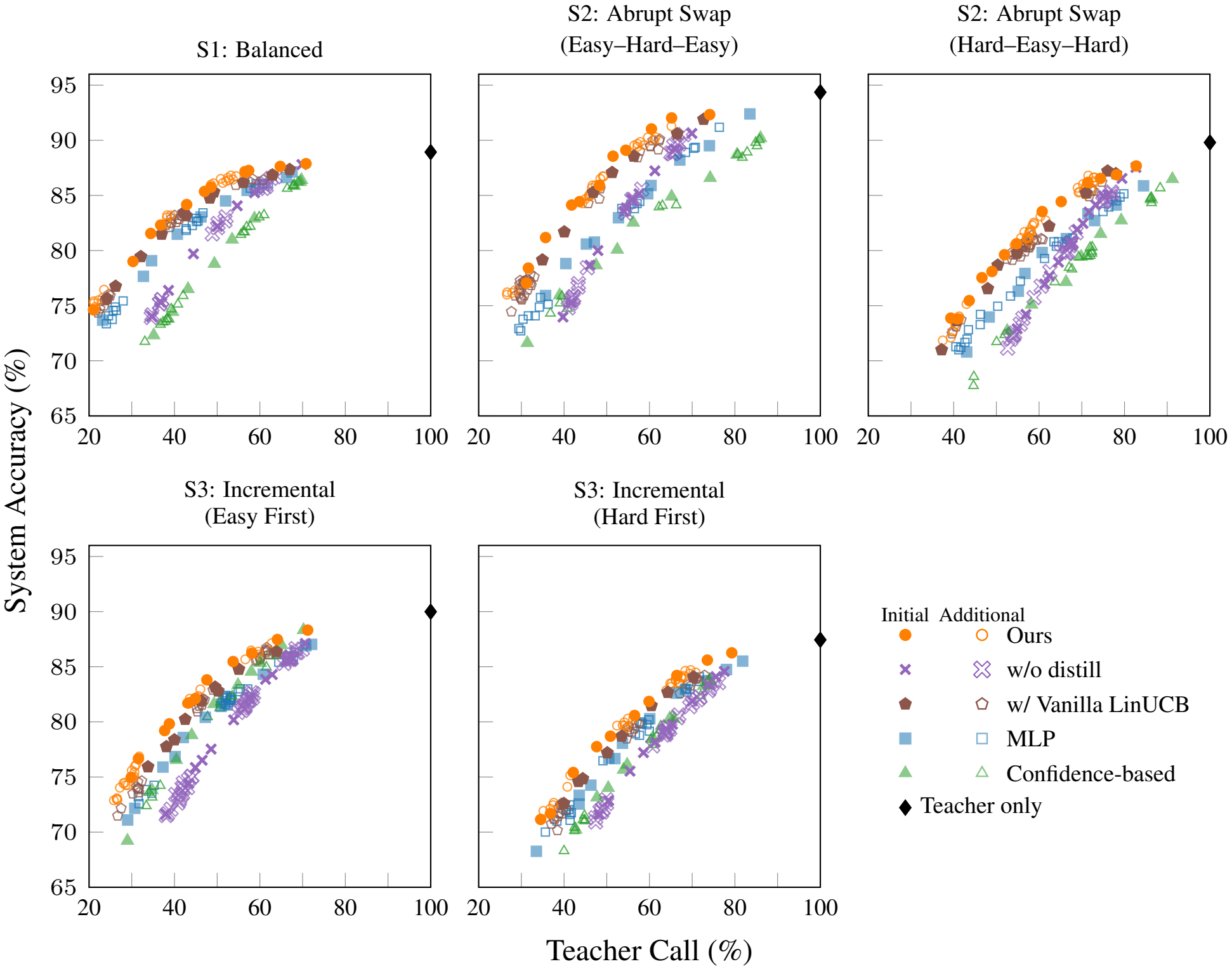
\begin{figure}[!htb]
    \centering
    \begin{tikzpicture}
        \begin{groupplot}[
            group style={
                group size=3 by 2,
                horizontal sep=0.50cm,
                vertical sep=1.35cm,
                yticklabels at=edge left,
            },
            width=0.255\linewidth,
            height=0.255\linewidth,
            scale only axis,
            tick align=inside,
            tick pos=left,
            tick label style={font=\scriptsize},
            label style={font=\scriptsize},
            title style={font=\scriptsize, align=center, yshift=-1ex},
            scaled x ticks=false, scaled y ticks=false,
            xmin=20, xmax=100,
            ymin=65, ymax=96,
            xtick={20,30,40,50,60,70,80,90,100},
            xticklabels={20,,40,,60,,80,,100},
            ytick={65,70,75,80,85,90,95},
        ]
            \nextgroupplot[title={S1: Balanced}]
                \paretoallseedsdots{balanced.csv}
            \nextgroupplot[title={\shortstack{S2: Abrupt Swap\\(Easy--Hard--Easy)}}]
                \paretoallseedsdots{ehe_gsm.csv}
            \nextgroupplot[title={\shortstack{S2: Abrupt Swap\\(Hard--Easy--Hard)}}]
                \paretoallseedsdots{heh_gsm.csv}
            \nextgroupplot[title={\shortstack{S3: Incremental\\(Easy First)}}]
                \paretoallseedsdots{incremental_easy_first.csv}
            \nextgroupplot[title={\shortstack{S3: Incremental\\(Hard First)}}]
                \paretoallseedsdots{incremental_hard_first.csv}
            \nextgroupplot[group/empty plot, ymin=0, ymax=1]
        \end{groupplot}

        \node[rotate=90, anchor=south, font=\small]
            at ([xshift=-1.35em]$(group c1r1.north west)!0.5!(group c1r2.south west)$)
            {System Accuracy (\%)};
        \coordinate (paretoxmidallseeds) at ($(group c1r1.west)!0.5!(group c3r1.east)$);
        \node[anchor=north, font=\small]
            at ([yshift=-1.2em]paretoxmidallseeds |- group c1r2.south)
            {Teacher Call (\%)};
        \node[anchor=center, inner sep=0pt]
            at (group c3r2.center) {\paretoAllSeedsLegend};
    \end{tikzpicture}

    \caption{Pareto frontiers with the additional runs of all four seeds. The first seed's initial runs (Initial) have solid markers, and all additional runs counted in \autoref{tab:additional_run_counts} (Additional), including those of the first seed, have hollow markers. We ran the additional runs to find data points near the target \agreeRate for comparisons at matched performance levels (\aautoref{sec:performance_levels}). To keep the main result figures legible and avoid many overlapping data points, Figures~\ref{fig:pareto_accuracy} and~\ref{fig:pareto_accuracy_all} show only the first seed's runs. The axes extend further than in those figures so that every additional run is shown. The additional runs align closely with the Pareto frontier of their method, so they do not affect our conclusions in \autoref{sec:results}.}
    \label{fig:pareto_accuracy_all_seeds}
\end{figure}

\end{document}